\pdfoutput=1
\documentclass[10pt,twocolumn,letterpaper]{article}

\usepackage[pagenumbers]{cvpr}

\makeatletter
\def\abstract{%
   \iftoggle{cvprpagenumbers}{}{\thispagestyle{empty}}%
   \centerline{\large\bf Abstract}%
   \vspace*{6pt}\noindent%
   \it\ignorespaces%
}

\makeatother

\usepackage{siunitx}
\definecolor{cvprblue}{rgb}{0.21,0.49,0.74}
\usepackage[pagebackref,breaklinks,colorlinks,allcolors=cvprblue]{hyperref}
\usepackage{multirow}

\newcommand{\methodname}{MOD-ISP}
\definecolor{suppColor}{rgb}{0.659, 0, 0.652}

\newcommand{\numaccuracydngs}{897}
\newcommand{\modispminpsnr}{102.9}   %

\newcommand{\maxfailurerate}{25.0\%}   %
\newcommand{\minbaselinefailrate}{0.4\%}
\newcommand{\numthroughputdngs}{500}
\newcommand{\modispgputhroughput}{182.4}
\newcommand{\modispcputhroughput}{16.7}
\newcommand{\sdkcputhroughput}{40.9}  %

\newcommand{\speedupvssdk}{4.5$\times$}        %
\newcommand{\linuxhw}{a Linux server with 48 CPU cores and four NVIDIA Quadro RTX 6000 GPUs}

\newcommand{\lossgainmin}{0.24}   %
\newcommand{\lossgainmax}{0.62}   %
\newcommand{\erirnetparams}{0.2M}
\newcommand{\restormerparams}{26.1M}
\newcommand{\nafnetparams}{29.2M}

\newcommand{\us}{\kern0.05em\rule[-0.15ex]{0.5em}{0.45pt}\kern0.05em}

\usepackage{graphicx}
\DeclareRobustCommand{\sunemoji}{\raisebox{-0.15em}{\includegraphics[height=1em]{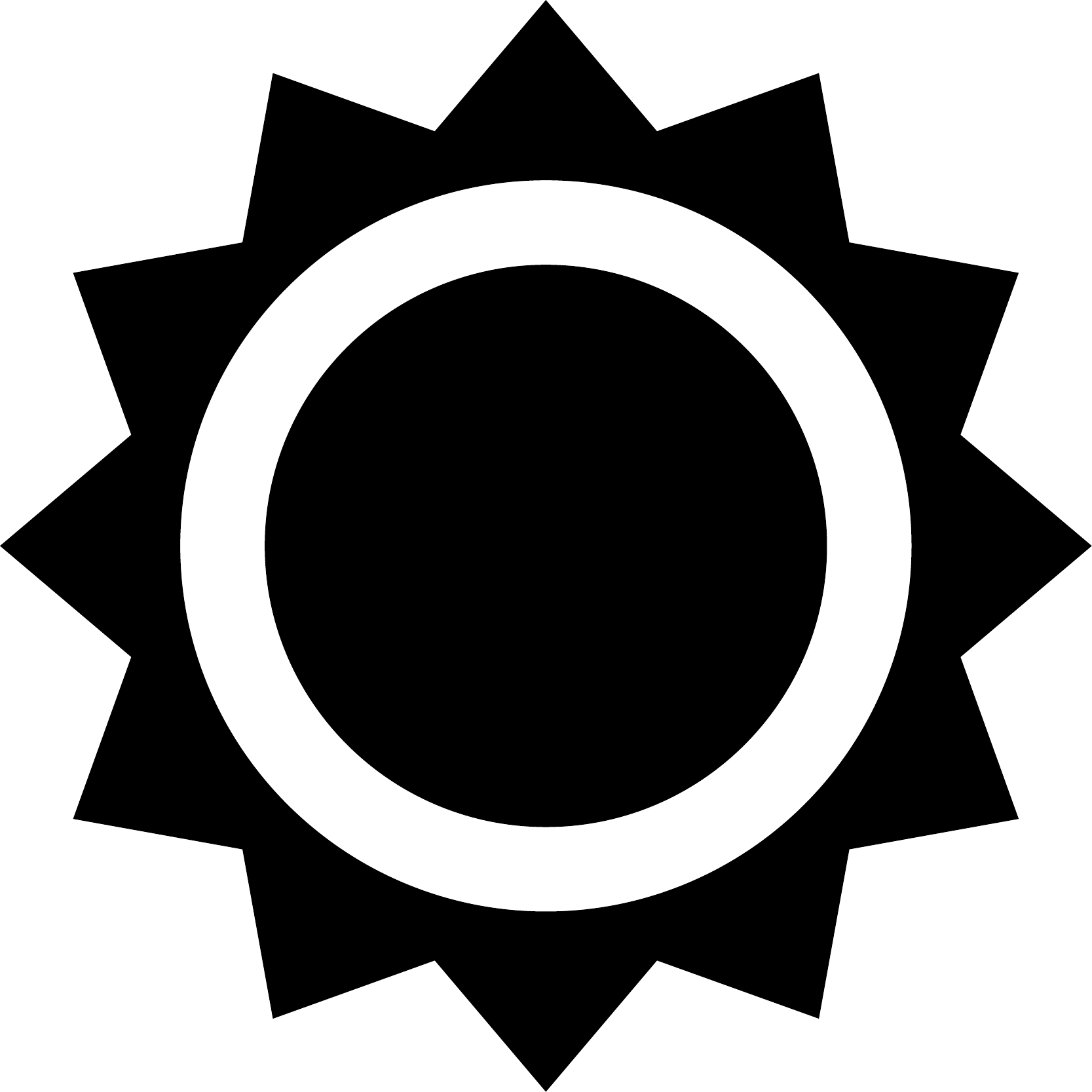}}}

\title{\methodname{}: A Modular, Open, and Differentiable Image Signal Processor}

\author{
Karanpreet Raja$^{1,*}$ \quad
SaiKiran Tedla$^{2,*}$ \quad
Michael S. Brown$^{1}$ \\[4pt]
$^{1}$York University \qquad $^{2}$University of Toronto
}

\begin{document}

\twocolumn[{%
\renewcommand\twocolumn[1][]{#1}%
\maketitle
\begin{center}
\vspace{-1.2em}
\includegraphics[width=\textwidth]{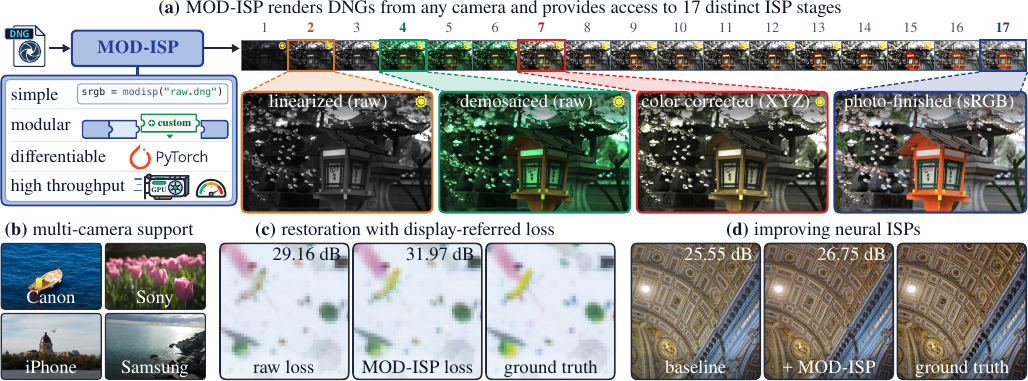}
\vspace{-6mm}
\captionof{figure}{\methodname{} is a DNG-compliant~\cite{dng_spec} ISP in PyTorch that is simple-to-use, modular, open-source, differentiable, and high-throughput.
\textbf{(a)} \methodname{} renders raw DNGs while exposing 17 interpretable, stage-level outputs.
\textbf{(b)} \methodname{} supports raw images from diverse cameras with varying metadata.
\textbf{(c)} \methodname{} is end-to-end differentiable, so raw restoration networks (we visualize ERIRNet~\cite{erirnet-t} on demosaicing) can be trained with a display-referred loss instead of a raw-space loss (\cref{sec:loss-functions}).
\textbf{(d)} \methodname{} improves the renderings of neural ISPs (we visualize MNISP~\cite{afifi2025modularneuralimagesignal}, \cref{sec:photofinishing}). \sunemoji\ means brightened for visualization.}
\label{fig:teaser}
\end{center}%

}]
\begingroup\renewcommand\thefootnote{$^*$}\footnotetext{Equal contribution.}\endgroup
\begin{abstract}
Image signal processors (ISPs) convert raw sensor data into images for display.
AI-driven workflows require a software ISP that complies with the Digital Negative (DNG) specification and is modular, open-source, differentiable, and high-throughput. However, existing software ISPs provide only a subset of these properties.
We present \methodname{}, a 17-stage DNG-compliant ISP in PyTorch that is modular, open-source, differentiable, and high-throughput on GPU.
\methodname{} functions as both a standalone renderer and a differentiable module within training loops.
Since \methodname{} is end-to-end differentiable, raw restoration networks can be supervised directly in the target display space, improving the rendered quality.
\methodname{} can be used to improve state-of-the-art neural ISPs. Additionally, the high GPU throughput of \methodname{} enables efficient online data augmentation.
\methodname{} can be installed via \texttt{pip install modisp}, with demos and code available on the project webpage at \url{https://modisp.github.io/}.
\end{abstract}

\begin{table*}[t]
\centering
\small
\caption{We compare \methodname{} with classical and neural ISPs on pipeline properties, DNG compliance, and throughput.
An ISP is \emph{modular} if the stages and metadata can be inspected and modified through the programming interface, and \emph{differentiable} if gradients propagate through all stages. We report the number of stage outputs (\emph{\# stages}) accessible through the programming interface of each ISP, not counting the raw input.
An ISP is \emph{compliant} if the ISP applies image metadata as the DNG specification~\cite{dng_spec} mandates (\cref{sec:dng_spec_compliance}, \cref{tab:dng-compliance}). We evaluate each ISP on \numaccuracydngs{} DNGs across different camera models and report the percentage of files that trigger an \emph{error}.
We measure the \emph{throughput} of each ISP on \numthroughputdngs{} images from the FiveK dataset~\cite{fivek} on \linuxhw{}. We report throughput for CPU-only execution and with GPU acceleration ($\times$ denotes no GPU support).
}
\label{tab:isp-comparison}
\vspace{-5pt}

\providecommand{\gpux}{{\hphantom{000.0}\llap{$\times$}}} %
\setlength{\tabcolsep}{2pt}
\begin{tabular*}{\linewidth}{@{\extracolsep{\fill}}l
  S[table-format=2.0{0}] c c
  c S[table-format=2.1{0}]
  S[table-format=1.1, table-space-text-pre={$<$\,}] S[table-format=3.1]@{}}
\toprule
& \multicolumn{3}{c}{pipeline properties (\cref{sec:relatedworks})}
& \multicolumn{2}{c}{DNG compliance (\cref{sec:dng_spec_compliance})}
& \multicolumn{2}{c}{throughput (\cref{sec:throughput})} \\
\cmidrule(lr){2-4} \cmidrule(lr){5-6} \cmidrule(lr){7-8}
method
& {\# stages $\uparrow$}
& modular
& differentiable
& compliant
& {error (\%) $\downarrow$}
& {CPU [img/s] $\uparrow$}
& {GPU [img/s] $\uparrow$} \\
\midrule
DNG SDK~\cite{dng_sdk}                         & 4            & --         & --         & \checkmark & \bfseries 0.0 & \bfseries 40.9 & \gpux           \\
RawPy~\cite{rawpy}                             & 1            & --         & --         & --         & 0.4           & 23.4           & \gpux            \\
SCP~\cite{scp}                                 & 8            & \checkmark & --         & --         & 18.6          & 2.1            & \gpux            \\
Darktable~\cite{darktable}                     & 10            & \checkmark & --         & --         & 4.8           & 1.7           & 2.7              \\
DualDn~\cite{dualdn}                           & 1            & --         & \checkmark & --         & 4.1           & {$<$\,}0.1   & 0.2              \\
MNISP~\cite{afifi2025modularneuralimagesignal} & 8            & \checkmark & \checkmark & --         & 10.4           & 0.3            & 1.1              \\
ParamISP~\cite{paramisp}                       & 1            & --         & \checkmark & --         & 19.2          & 0.1            & 0.4              \\
NPF~\cite{neural_photo_finishing}              & 5            & \checkmark & \checkmark & --         & 25.0           & {$<$\,}0.1   & 1.5              \\
\methodname{} (Ours)                           & \bfseries 17 & \checkmark & \checkmark & \checkmark & \bfseries 0.0 & 16.7           & \bfseries 182.4  \\
\bottomrule
\end{tabular*}

\end{table*}

\section{Introduction}
\label{sec:intro}

The image signal processor (ISP) converts raw sensor data into display-referred\footnote{Display-referred images are encoded in a display color space, such as sRGB (the default) or Display P3 (used by modern smartphones).} images through a sequence of stages, including sensor corrections, color mappings, and tone operations. The vision community employs a wide range of software ISPs~\cite{cameraraw, karaimer_brown_ECCV_2016, scp, rawpy, libraw, hasinoff2016burst, dng_sdk} across diverse workflows, including generating training data~\cite{sidd, peng2024unveilinghiddendetailsraw, berdan2025rerawrgbtorawimagereconstruction, morawski2022genispneuralisplowlight, Seo_2023_ICCV, mildenhall2022_nerf_in_the_dark}, rendering intermediate and post-processed images~\cite{hasinoff2016burst, tedla2025multispectral, Seo_2023_ICCV, Conde_2024_CVPR, sidd}, and extracting metadata~\cite{afifi2025time, tedla2026planckianlocususing2d}.

Existing ISPs limit AI-driven workflows, which require an ISP with four properties.
First, the ISP must be \emph{DNG-compliant}, rendering raw images according to the embedded camera metadata as the Digital Negative (DNG) specification~\cite{dng_spec} mandates. The DNG format\footnote{Other raw formats (e.g., NEF, CR2) can be converted to DNG via the Adobe DNG Converter~\cite{dng_converter}.} is the de facto standard for raw image datasets~\cite{hasinoff2016burst, sidd, fivek, afifi2025time, Tedla2025Refocus, tedla2023examining, wang2020, flepp2024real, Monakhova_2022_CVPR, mildenhall2022_nerf_in_the_dark, ignatov2020replacing, Seo_2023_ICCV}, and the DNG rendering pipeline is widely adopted as a reference ISP~\cite{afifi2021learning,kee2025reflectionremoval, tedla2026planckianlocususing2d, guo2026dark3r, karaimer_brown_ECCV_2016, Seo_2023_ICCV, rendered_cube, mildenhall2022_nerf_in_the_dark, editawarerawreconstruction}. Non-compliant ISPs fail on valid DNGs or ignore metadata.
Second, the ISP must be \emph{modular}, exposing intermediate stages for data synthesis~\cite{kee2025reflectionremoval, sidd, sidd-cc, day_to_night_punnappurath_2022_cvpr}, allowing individual modules to be replaced or ablated~\cite{buckler2017reconfiguring, hansen2021isp4ml}, and enabling new datasets to be rendered with modified metadata~\cite{rendered_cube, afifi2021learning}.
Third, the ISP must be \emph{differentiable}, enabling applications such as supervising raw-domain networks on rendered images~\cite{dualdn, brooks2019unprocessing, editawarerawreconstruction} and tuning ISP parameters for downstream tasks~\cite{tseng2019hyperparameter, reconfigisp}.
Finally, the ISP must deliver \emph{high throughput} on the GPU to render large raw datasets quickly and to make rendering inside a training loop practical~\cite{editawarerawreconstruction}.

Existing software ISPs offer only a subset of these properties (\cref{tab:isp-comparison}, \cref{sec:dng_spec_compliance}).
Many works instead provide simplified ISPs that omit many stages to meet the needs of their specific task~\cite{sidd, brooks2019unprocessing, dualdn, editawarerawreconstruction}.
Open-source ISPs used in research, such as RawPy~\cite{rawpy}, Simple Camera Pipeline (SCP)~\cite{scp}, and Darktable~\cite{darktable}, are not differentiable and do not comply with the DNG specification.
Neural ISPs~\cite{cycleisp, ignatov2020replacing, invertible, lan, microisp, lite-isp, fourier, ispdiffuser, paramisp, afifi2025modularneuralimagesignal, neural_photo_finishing} are differentiable by construction but not DNG-compliant, because they learn the rendering of specific cameras from training images rather than applying each image's metadata as the DNG specification mandates.
Adobe's open-source DNG SDK~\cite{dng_sdk} follows the DNG specification but does not leverage GPU acceleration and is neither modular nor differentiable. Meanwhile, Adobe's commercial raw editors~\cite{lightroom, cameraraw} are proprietary.
\textit{The lack of an open-source ISP that is DNG-compliant, modular, differentiable, and high-throughput is the impetus for our work.}

\noindent\textbf{Contribution.}
To address this gap, (1) we present \methodname{}, a DNG-compliant ISP in PyTorch that is modular, open-source, differentiable, and high-throughput.
\methodname{} is usable either as a standalone renderer or as a differentiable component inside modern learning workflows.
(2) We show that training raw restoration networks with a loss through \methodname{} in a display-referred space improves the rendered output (\cref{sec:loss-functions}).
(3) We show that \methodname{} can be used to improve the renderings of neural ISPs (\cref{sec:photofinishing}).
(4) We show that \methodname{} makes online augmentation of raw datasets practical, re-rendering each raw image with new metadata at every training step (\cref{sec:data-augmentation}).

Prior efforts in computational photography have opened up parts of the camera and ISP stack through programmable camera platforms~\cite{adams_frankencamera_SIGGRAPH2010,levoy_camera20_2010}, software pipelines that expose ISP stages~\cite{karaimer_brown_ECCV_2016}, and open-source ISP libraries~\cite{rawpy,pysp}. Our work modernizes this line of contributions for AI-driven workflows, bringing a complete, DNG-compliant processing pipeline directly into learning-based training and evaluation workflows.
To lower adoption barriers and support reproducible research, \methodname{} is released as an open-source, pip-installable Python package accompanied by extensive documentation and examples.

\section{Related Work}
\label{sec:relatedworks}

\noindent\textbf{{Traditional ISPs.}} Traditional ISPs~\cite{dng_sdk, karaimer_brown_ECCV_2016, rawpy, libraw, scp} consist of a series of hand-crafted stages that render the raw sensor measurements into display-referred images. Current ISPs commonly used in vision research include RawPy~\cite{rawpy}, a Python wrapper for LibRaw~\cite{libraw}, and SCP~\cite{scp}, a reconfigurable Python ISP with intermediate output access to a limited number of stages. As shown in~\cref{tab:isp-comparison}, neither RawPy nor SCP is DNG-compliant, and both lack differentiability and GPU acceleration. Additionally, RawPy exposes no intermediate stage outputs and lacks modularity. Broader open-source raw editors such as Darktable~\cite{darktable} and RawTherapee~\cite{rawtherapee} share similar limitations for learning workflows, as they are non-differentiable, not DNG-compliant, and operate as standalone applications without a native PyTorch interface. In contrast, \methodname{} is modular, differentiable, GPU-accelerated, and exposes all intermediate stages.

Adobe's raw editors, Lightroom and Camera Raw~\cite{lightroom, cameraraw}, render raw images per the DNG specification~\cite{dng_spec} but are closed-source. The Adobe DNG SDK~\cite{dng_sdk} is Adobe's open-source implementation of the DNG specification and has three limitations for learning workflows. First, the SDK is written in C++ for CPU execution and has no Python interface, so the SDK cannot run inside PyTorch workflows or use GPU acceleration. Second, the SDK exposes few intermediate outputs, does not let users override metadata, and does not allow stages to be replaced or removed. Third, the SDK is not differentiable. \methodname{} follows the same specification while removing all three limitations.

Karaimer and Brown~\cite{karaimer_brown_ECCV_2016} developed an early open-source software ISP based on the DNG SDK, with a MATLAB wrapper that exposes a limited set of intermediate outputs and controllable parameters. However, their platform is not differentiable, lacks GPU acceleration, and does not run inside PyTorch. More recent works, DualDn~\cite{dualdn} and EditRAW~\cite{editawarerawreconstruction}, propose differentiable task-specific ISPs for denoising and raw reconstruction. These pipelines are designed for their target task and not as general-purpose renderers. Both omit stages such as camera-specific photofinishing steps, spatial gain maps, and geometric transformations. In contrast, \methodname{} provides a DNG-compliant pipeline with a modular PyTorch interface, enabling diverse applications that require a differentiable ISP.

\noindent\textbf{{Neural ISPs.}} Recently, deep-learning methods have aimed to replace traditional ISPs with single-model end-to-end networks~\cite{cycleisp, ignatov2020replacing, invertible, lan, microisp, lite-isp, fourier, ispdiffuser} or modular architectures~\cite{flexisp, neural_photo_finishing, pixtalk, Ratnasingam_2019_ICCV, paramisp, CameraNet, afifi2025modularneuralimagesignal}.
However, these approaches rely on sensor-specific training data, resulting in poor generalization across unseen camera models~\cite{afifi2021raw2raw}. Moreover, existing neural ISPs do not leverage all per-camera DNG metadata, such as spatial gain maps and photofinishing curves. In contrast, \methodname{} requires no camera-specific training, rendering any valid DNG out of the box by algorithmically executing the DNG specification using embedded metadata (\cref{sec:dng_spec_compliance}).
In addition, we find \methodname{} can improve neural ISP renderings (\cref{sec:photofinishing}).

Other methods use proxy neural networks to replace every ISP stage~\cite{neural_photo_finishing} or to imitate non-differentiable algorithms~\cite{reconfigisp}. However, training these proxies requires extracting paired intermediate outputs before and after each target stage from a reference implementation. \methodname{} avoids learned approximations by implementing all stages with algorithmic differentiable operations, while still allowing custom proxy modules to be integrated through the modular interface.

\noindent\textbf{{Learning individual ISP stages.}} A large body of work replaces traditional hand-crafted ISP algorithms with deep learning modules for tasks such as denoising~\cite{zhang2017learning, zhang2017beyond, ma2023restoration}, demosaicing~\cite{ma2023restoration, syu2018learning, tedla2025examining}, super-resolution~\cite{sajjadi2017enhancenet, Wang_2018_ECCV_Workshops, dong2015image}, white balance~\cite{cardei2002estimating, farghaly2023two, lou2015color}, color space transform~\cite{karargyris2015color}, tone mapping~\cite{lireal, hu2022joint}, and exposure correction~\cite{afifi2021learning, huang2023learning}. In practice, resource-constrained ISPs such as those on smartphones often combine traditional and learned stages due to the high computational cost of deep learning~\cite{paramisp, afifi2025modularneuralimagesignal}. Training these deep-learning methods is still highly dependent on traditional ISPs for two reasons. First, training data is commonly generated using a traditional ISP. For example, sRGB denoising methods use a traditional ISP to generate noisy and clean image pairs~\cite{sidd}. Second, it is common to compare the outputs of early-stage ISP methods, both quantitatively and qualitatively, in a display-referred color space (e.g., sRGB) by processing them with a traditional ISP~\cite{tedla2025multispectral, Seo_2023_ICCV, Conde_2024_CVPR}. \methodname{} renders the outputs of learned early-stage ISP networks to a display-referred space, and \cref{sec:loss-functions} shows that \methodname{} also enables supervising these networks directly in that space, penalizing errors magnified by the ISP.

\begin{figure*}[t]
\centering
\includegraphics[width=\linewidth]{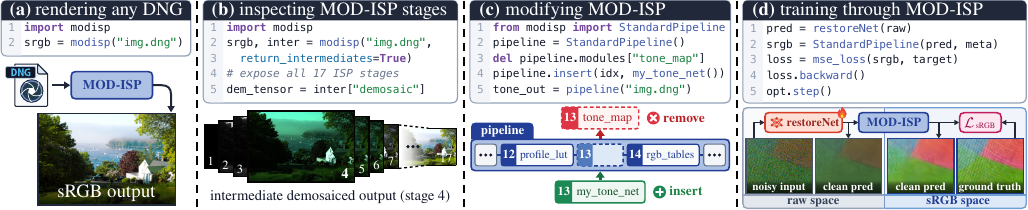}

\caption{\methodname{} runs common workflows in a few lines of Python. \textbf{(a)}~The pipeline renders a raw DNG to display-referred sRGB. \textbf{(b)}~\methodname{} exposes all intermediate-stage outputs, illustrated by extracting the demosaiced image before any color processing. \textbf{(c)}~Stages can be removed, added, or replaced, and the metadata of each stage can be set. We visualize replacing the tone mapping stage with a custom network (my\us tone\us net). \textbf{(d)}~\methodname{} is differentiable, so raw restoration models can be supervised in display-referred space (\cref{sec:loss-functions}).}

\label{fig:usage}
\end{figure*}

\section{\methodname{}}
\label{sec:method}

We first describe the design of \methodname{} (\cref{sec:method-implementation}), then detail the 17 stages of its pipeline (\cref{sec:method-pipeline}), and finally present example use cases typical of ISP usage in computer vision (\cref{sec:method-usage}).

\subsection{Implementation}
\label{sec:method-implementation}
\methodname{} is designed around four \textbf{core properties}:

\begin{enumerate}[wide=0pt, label=\textbf{\arabic*)}, itemsep=0.6em, topsep=0.4em, parsep=0pt]
\item \emph{DNG Specification Compliance --} \methodname{} applies the metadata of each image as defined by the DNG specification~\cite{dng_spec}. We verify compliance with tests derived from the specification and by comparing the output with the DNG SDK~\cite{dng_sdk} (\cref{sec:dng_spec_compliance}).
\item \emph{Modularity --} All stages in \methodname{} share the same interface, allowing users to inspect the output of any stage, modify the per-stage metadata, and remove or replace any stage with a classical algorithm or a neural network (\cref{fig:usage}).
Modularity enables applications such as inserting learned modules (\cref{sec:loss-functions}) and leveraging intermediate stage outputs for downstream tasks (\cref{sec:photofinishing}).
\item \emph{Differentiability --} \methodname{} passes gradients from any stage to earlier stages, the raw input, and the metadata. This enables applications such as training raw restoration networks with a loss in a display-referred space (\cref{sec:loss-functions}).
\item \emph{High Throughput --} \methodname{} runs on GPU, so large raw datasets render quickly (\cref{sec:throughput}) and rendering inside a training loop is practical (\cref{sec:loss-functions,sec:data-augmentation}).
\end{enumerate}

\noindent For research workflows, \methodname{} provides four \textbf{extended capabilities} largely absent in existing ISPs:

\begin{enumerate}[wide=0pt, label=\textbf{\arabic*)}, start=5, itemsep=0.6em, topsep=0.4em, parsep=0pt]
\item \emph{Mixed-Camera Batches --} \methodname{} supports rendering raw images from different cameras with different sizes and metadata in a single forward pass.
\item \emph{Patch Processing --} \methodname{} renders arbitrary crops identically to corresponding regions of full-frame renderings, preserving spatially varying operations to enable fast, memory-efficient, and computationally efficient training.
\item \emph{Soft-Differentiable Mode --} The default rendering of \methodname{} is differentiable for most regions, but pixels that fall into hard-clipped boundaries and flat tone-curve regions receive zero or near-zero gradients. For optimization workflows that require non-zero gradients at all pixels, we provide a soft-differentiable version of \methodname{}.
\item \emph{Output Color Space Control --} Beyond sRGB, \methodname{} natively renders to wide-gamut color spaces (Display P3 and ProPhoto RGB) and to perceptually uniform CIELAB.
\end{enumerate}

\noindent See Supp.~\cref{sec:supp-modisp-implementation-details} for additional implementation details.

\subsection{Pipeline Architecture}
\label{sec:method-pipeline}

\methodname{} renders raw images to their final display-referred outputs through $17$ sequential, metadata-driven stages following the DNG SDK~\cite{dng_sdk}. We summarize each stage:

\begin{enumerate}[wide=0pt, label=\textbf{\arabic*)}, itemsep=0.6em, topsep=0.4em, parsep=0pt]
\item \emph{Pre-Linearization Operations --} Applies corrections to the raw sensor values (e.g., dead-pixel correction).
\item \emph{Linearization --} Maps raw values to the range $[0,1]$ using the black and white levels and linearization tables.
\item \emph{Post-Linearization Operations --} Applies corrections to the linear mosaic (e.g., lens shading gain maps).
\item \emph{Demosaicing --} Reconstructs a full-color image by interpolating missing values in the sensor mosaic. We use bilinear interpolation in our experiments to match the DNG SDK, while the released package defaults to AHD~\cite{ahd_demosaicing}.
\item \emph{Post-Demosaicing Operations --} Applies corrections to the RGB image (e.g., lens distortion correction).
\item \emph{Default Crop --} Crops the image to the final size.
\item \emph{White Balance and Color Correction --} Removes the illuminant's color cast and maps camera RGB into XYZ.
\item \emph{XYZ to ProPhoto RGB --} Converts XYZ to linear ProPhoto RGB, the pipeline's working color space.
\item \emph{Hue-Saturation Map --} Applies a 3D look-up table (LUT) in HSV space, typically to correct residual errors from stage 7.
\item \emph{Profile Gain Table Map --} Applies local tone mapping parameterized by a 3D LUT indexed by 2D image position and pixel intensity.
\item \emph{Exposure Curve --} Adjusts brightness with a linear gain and a quadratic toe near black to avoid crushed shadows.
\item \emph{Profile LUT --} Applies the default look of the camera profile, stored as a 3D LUT in HSV space.
\item \emph{Tone Mapping --} Applies a 1D tone curve in a hue-preserving manner to adjust contrast and dynamic range.
\item \emph{RGB Tables --} Applies localized 3D LUT color adjustments weighted by semantic masks (e.g., a sky mask).
\item \emph{Color Space Transform --} Converts linear ProPhoto RGB to the target display color space (sRGB or P3).
\item \emph{Gamma Correction --} Applies the nonlinear encoding required by the display space.
\item \emph{Orientation Correction --} Applies the stored orientation (rotation and mirroring) for display.
\end{enumerate}

\noindent We also provide additional stages, such as denoising and sharpening, that can be integrated into \methodname{}. Users can define and insert custom algorithmic or learned stages, as illustrated in \cref{fig:usage}c and demonstrated in \cref{sec:loss-functions}. Details for every stage are in Supp.~\cref{sec:supp-modisp-implementation-details}.

\subsection{Using \methodname{}}
\label{sec:method-usage}

\methodname{} is distributed as a pip-installable library and supports a wide variety of applications.
\cref{fig:usage} shows four common workflows that require only a few lines of code. Users can render a DNG, extract the intermediate output of any stage, modify the pipeline stages and metadata, and train a network through the pipeline with a display-referred loss.

\section{Evaluation}
\label{sec:results}
We evaluate the DNG compliance (\cref{sec:dng_spec_compliance}) and throughput (\cref{sec:throughput}) of \methodname{}, classical ISPs (DNG SDK~\cite{dng_sdk}, RawPy~\cite{rawpy}, SCP~\cite{scp}, Darktable~\cite{darktable}), and neural ISPs (DualDn~\cite{dualdn}, MNISP~\cite{afifi2025modularneuralimagesignal}, ParamISP~\cite{paramisp}, NPF~\cite{neural_photo_finishing}).

\subsection{DNG Specification Compliance}
\label{sec:dng_spec_compliance}

The DNG specification~\cite{dng_spec} defines how an ISP must apply certain image metadata, while leaving rendering choices such as photofinishing open.
We evaluate compliance in two ways. First, we use tests derived from the specification to show that, apart from the DNG SDK, existing software ISPs are not DNG-compliant, whereas \methodname{} is. Second, we show that \methodname{}'s output matches the DNG SDK, Adobe's reference implementation.

\noindent\textbf{DNG-compliance tests.} We run three categories of tests on each ISP to identify DNG specification noncompliance.
\begin{enumerate}[wide=0pt, label=\textbf{\arabic*)}, itemsep=0.6em, topsep=0.4em, parsep=0pt]
\item \emph{Reading tests} -- We test if each ISP can read 31 kinds of valid DNGs that differ in encoding or sensor layout (e.g., JPEG XL compression or a non-Bayer sensor pattern).
\item \emph{Metadata tests} -- For each of the 23 metadata fields that the DNG specification requires an ISP to apply, we change the field and check if the rendering changes. An unchanged rendering means that the ISP ignores that metadata field.
\item \emph{Equivalence tests} -- We render seven pairs of files that the DNG specification treats as equal (e.g., lens shading can be stored as a radial gain function or a gain map), and verify that the renderings match.
\end{enumerate}

In \cref{tab:dng-compliance}, we report the pass rate for each category.
\methodname{} and the DNG SDK pass every test, whereas other baseline ISPs fail tests across all categories.

\begin{figure*}[t]
\centering
\includegraphics[width=1\linewidth]{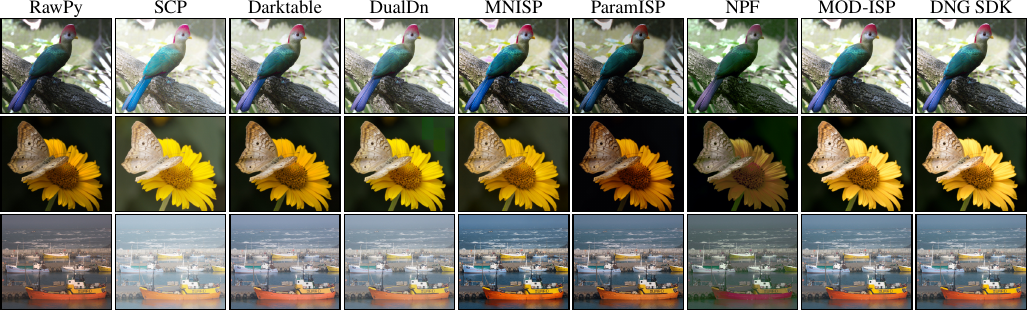}

\caption{We visualize renderings of DNGs (top:~Nikon, middle:~Sony, bottom:~Minolta) from classical ISPs (RawPy~\cite{rawpy}, SCP~\cite{scp}, Darktable~\cite{darktable}), neural ISPs (DualDn~\cite{dualdn}, MNISP~\cite{afifi2025modularneuralimagesignal}, ParamISP~\cite{paramisp}, NPF~\cite{neural_photo_finishing}), and \methodname{}, compared with the DNG SDK~\cite{dng_sdk}. \methodname{} renders the same images as the DNG SDK, while baseline ISPs fail to pass DNG-compliance tests (\cref{sec:dng_spec_compliance}).}
\vspace{-10pt}
\label{fig:rendering-accuracy}
\end{figure*}

\noindent\textbf{Agreement with the DNG SDK.}
Because the DNG-compliance tests cover only part of the specification, we further verify compliance by comparing \methodname{} with the DNG SDK.
We assemble a multi-camera dataset of \numaccuracydngs{} DNGs, one from each distinct camera, from existing sources~\cite{fivek, sidd, tedla2025multispectral, tedla2023examining, tedla2025examining, Tedla2025Refocus,rawpixls,rawsamples}, and render each DNG with every ISP.
As reported in \cref{tab:isp-comparison}, every baseline except the DNG SDK fails to process \minbaselinefailrate{} to \maxfailurerate{} of these DNGs.
In contrast, \methodname{} renders every DNG without error. Across all \numaccuracydngs{} DNGs, \methodname{} matches the DNG SDK to at least $\modispminpsnr{}$\,dB 16-bit PSNR. Since the DNG SDK is DNG-compliant, matching the SDK shows that \methodname{} is DNG-compliant too.
Qualitative comparisons are in \cref{fig:rendering-accuracy}, and additional details are in Supp.~\cref{sec:supp-modisp-implementation-details} and~\cref{sec:supp-evaluating-isps}.

\begin{table}[t]
\centering
\small
\caption{For three categories, we report the percentage of DNG-compliance tests that each ISP passes (\cref{sec:dng_spec_compliance}). \emph{Reading} tests check that an ISP renders 31 valid DNGs that differ in encoding or sensor layout. \emph{Metadata} tests check that changing one of 23 required metadata fields changes the rendering. \emph{Equivalence} tests check that seven pairs of DNGs that the specification treats as equal render the same image. See Supp.~\cref{sec:supp-evaluating-isps} for details.}
\label{tab:dng-compliance}
\setlength{\tabcolsep}{3.2pt}
\begin{tabular*}{\linewidth}{@{\extracolsep{\fill}}l ccc@{}}
\toprule
method & reading (\%) & metadata (\%) & equivalence (\%) \\
\midrule
DNG SDK~\cite{dng_sdk}                              & \textbf{100} & \textbf{100} & \textbf{100} \\
RawPy~\cite{rawpy}                                  & 87           & 22           & 71           \\
SCP~\cite{scp}                                      & 39           & 22           & 43           \\
Darktable~\cite{darktable}                          & 65           & 30           & 71           \\
DualDn~\cite{dualdn}                                & 61           & 13           & 57           \\
MNISP~\cite{afifi2025modularneuralimagesignal}      & 58           & 13           & 71           \\
ParamISP~\cite{paramisp}                            & 23           & 13           & 71           \\
NPF~\cite{neural_photo_finishing}                   & 23           & 22           & 57           \\
\methodname{}                                       & \textbf{100} & \textbf{100} & \textbf{100} \\
\bottomrule
\end{tabular*}
\end{table}

\subsection{Throughput}
\label{sec:throughput}
Throughput matters when rendering large raw datasets or rendering raw images inside a training loop (\cref{sec:loss-functions,sec:data-augmentation}). Adobe provides DNG SDK build files only for macOS and Windows, so we compile the SDK on Linux with custom build files to compare on the same hardware. We time each ISP on \numthroughputdngs{} MIT-Adobe FiveK~\cite{fivek} DNGs on \linuxhw{}. We run each method with the number of parallel processes and, where supported, the batch size that maximize its throughput. As reported in \cref{tab:isp-comparison}, \methodname{} renders \modispgputhroughput{} images/s, \speedupvssdk{} the throughput of the fastest baseline (the DNG SDK on CPU, \sdkcputhroughput{} images/s) and more than $50\times$ that of the fastest GPU baseline (Darktable, 2.7 images/s). On CPU, \methodname{} renders \modispcputhroughput{} images/s, which we attribute in part to PyTorch runtime overhead. Additional details are in Supp.~\cref{sec:supp-evaluating-isps}.

\section{Applications}
\label{sec:applications}

We demonstrate the usefulness of \methodname{} through three applications: (1) training raw restoration networks with display-referred losses (\cref{sec:loss-functions}), (2) improving neural ISPs (\cref{sec:photofinishing}), and (3) online data augmentation (\cref{sec:data-augmentation}).

\subsection{Restoration with Display-Referred Loss}
\label{sec:loss-functions}

Image restoration tasks such as demosaicing~\cite{tedla2025examining}, denoising~\cite{sidd, sidd-cc}, and super-resolution~\cite{super_res_example, BSRAW} often operate on raw images, where the signal is linear and has undergone minimal processing~\cite{ghimpeteanu2016local, brooks2019unprocessing}. Such networks are usually trained with a loss computed in raw space. However, users view restored images after processing them into a display-referred space. Because the ISP applies nonlinear operations, minimizing the error in raw space does not necessarily minimize error in the rendered display-referred space~\cite{dualdn}. Prior work computes losses in this space through neural ISPs~\cite{neural_photo_finishing}. We similarly show that \methodname{}'s differentiability allows raw restoration networks to instead be supervised in the display-referred space.

\noindent\textbf{Loss functions.}
Let $R$ denote a raw-domain restoration network that maps a raw input $I_{\text{in}}$ to a restored raw output $R(I_{\text{in}})$, supervised against a ground-truth raw target $I_{\text{target}}$. The conventional loss minimizes raw reconstruction error:
\begin{equation}
\mathcal{L}_{\text{raw}} \;=\; \bigl\| R(I_{\text{in}}) - I_{\text{target}} \bigr\|_2^2 .
\end{equation}
Let $F_d$ denote \methodname{}, configured with the image's metadata, rendering a raw image into the display-referred space $d$. Since \methodname{} is differentiable, we can supervise the restoration network on the rendered outputs. In this work, we focus on two standard display color spaces, sRGB and P3, which give two display-referred losses:
\begin{align}
\mathcal{L}_{\text{sRGB}} &= \bigl\| F_{\text{sRGB}}\!\bigl(R(I_{\text{in}})\bigr) - F_{\text{sRGB}}\!\bigl(I_{\text{target}}\bigr) \bigr\|_2^2, \\
\mathcal{L}_{\text{P3}}   &= \bigl\| F_{\text{P3}}\!\bigl(R(I_{\text{in}})\bigr) - F_{\text{P3}}\!\bigl(I_{\text{target}}\bigr) \bigr\|_2^2.
\end{align}

\begin{figure}[t]
    \centering
    \includegraphics[width=1.0\linewidth]{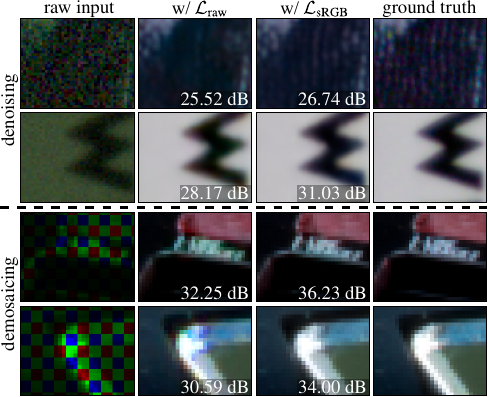}
    \vspace{-6mm}
    \caption{We visualize NAFNet~\cite{nafnet} (top row of each task) and ERIRNet~\cite{erirnet-t} (bottom row) trained for raw denoising and demosaicing with a raw-space loss ($\mathcal{L}_{\text{raw}}$) or with a display-referred loss ($\mathcal{L}_{\text{sRGB}}$) computed through \methodname{}. All outputs and the ground truth are rendered to sRGB with \methodname{}, and PSNR is computed in sRGB on the crops shown. Training with the display-referred loss reduces color artifacts in sRGB.}%
    \label{fig:loss-functions}
    \vspace{-8pt}

\end{figure}

\noindent\textbf{Setup.}
We evaluate on Nona-Bayer demosaicing using the HDD dataset~\cite{tedla2025examining} and on raw denoising using the SIDD-CC dataset~\cite{sidd-cc}. For demosaicing, we train ESUM~\cite{tedla2025examining} (3.2M parameters), and for denoising, Restormer~\cite{restormer} (\restormerparams{}). For both tasks, we also train NAFNet~\cite{nafnet} (\nafnetparams{}) and the lightweight version of ERIRNet~\cite{erirnet-t} (\erirnetparams{}). For each network, we obtain three versions by training with $\mathcal{L}_{\text{raw}}$, $\mathcal{L}_{\text{sRGB}}$, and $\mathcal{L}_{\text{P3}}$, respectively, while keeping the architecture, optimizer, schedule, and data fixed. \methodname{}'s modular design allows us to insert each restoration network directly into the pipeline, and \methodname{} renders the network output using each capture's original metadata. Additional details are in Supp.~\cref{sec:supp-display-referred-loss}.

\noindent\textbf{Results.}
Training with a display-referred loss improves PSNR and SSIM in the target space for both tasks (\cref{tab:hard-clip-viewsplit-demosaic-denoise}).
For denoising, the lightweight ERIRNet~\cite{erirnet-t}, trained with \methodname{}'s display-referred loss, matches or outperforms the larger Restormer and NAFNet trained with raw loss. Additionally,~\cref{fig:loss-functions} shows that $\mathcal{L}_{\text{raw}}$ leaves color artifacts that are visible after rendering, which $\mathcal{L}_{\text{sRGB}}$ reduces. When the final display space is known, training through \methodname{} is a simple way to improve the rendered result without changing the network. We note that optimizing in display-referred space can increase the error measured in raw space. See Supp.~\cref{sec:supp-display-referred-loss} for details.

\subsection{Improving Neural ISPs}
\label{sec:photofinishing}
Neural ISPs learn to reproduce a target rendering, such as a proprietary ISP or a photographer's editing style, from pairs of raw and sRGB images.
State-of-the-art methods~\cite{paramisp, afifi2025modularneuralimagesignal} color-correct the raw input and train the network to learn the remaining photofinishing stages. However, the color-corrected inputs these neural ISPs use are typically computed with custom pipelines that are not DNG-compliant and do not leverage all of the color calibration metadata (Supp.~\cref{sec:supp-evaluating-isps}). Instead, we propose using the color-corrected image from \methodname{}, which is DNG-compliant.

\noindent\textbf{Setup.}
We train ParamISP~\cite{paramisp} and MNISP~\cite{afifi2025modularneuralimagesignal} on the MIT-Adobe FiveK dataset~\cite{fivek} with Expert~C as the target. The baseline and the \methodname{} variant of each network differ only in their input images. We follow the training protocol of MNISP~\cite{afifi2025modularneuralimagesignal} to process color-corrected linear sRGB images for both baselines.
In contrast, we extract color-corrected linear sRGB images from \methodname{} by running stages one to eight, which output linear ProPhoto RGB, followed by stage 15, which converts the result to linear sRGB. Performance is evaluated across PSNR, SSIM, LPIPS~\cite{lpips}, and $\Delta E_{2000}$~\cite{deltae2000} (see Supp.~\cref{sec:supp_photofinishing_setup_details} for details).

\noindent\textbf{Results.}
The \methodname{} input improves all four metrics for both networks, with the largest relative gains in LPIPS and $\Delta E_{2000}$ (\cref{tab:isp-comparison-neural}).
\cref{fig:photofinishing-comparison} shows the same trend qualitatively.

\subsection{Online Data Augmentation}
\label{sec:data-augmentation}
Augmenting raw datasets by re-rendering with varied metadata is usually done before training (offline augmentation)~\cite{afifi2020deep,rendered_cube}. \methodname{} can also generate these offline datasets. However, offline augmentation stores every rendering on disk, so storage grows linearly with the number of renderings and triples with just two augmented copies per image (\cref{tab:augmentation-scaling,tab:augmentation-white-balance-cube-2}). The number of renderings must also be fixed before training, without knowing whether more renderings would help. \methodname{} enables \emph{online augmentation}, which re-renders each raw image with newly sampled metadata at every training step, an approach made practical by \methodname{}'s PyTorch implementation and high GPU throughput. Because renderings are generated on the fly, online augmentation stores no sRGB renderings. Both strategies use the same ISP and metadata distributions and differ only in when the metadata is sampled. We compare the two strategies on sRGB denoising and sRGB white-balance correction. For simplicity, we stochastically sample two metadata parameters: a raw exposure gain and the white point. Please see Supp.~\cref{sec:supp-data-augmentation} for details.

\begin{table}[p]
\begin{minipage}[b][\textheight][s]{\linewidth} %
\begin{minipage}{\linewidth} %
\centering
\caption{We report performance of denoising and demosaicing networks trained with raw-space loss ($\mathcal{L}_{\text{raw}}$) versus display-referred loss ($\mathcal{L}_{\text{sRGB}}$ / $\mathcal{L}_{\text{P3}}$) through \methodname{}. Each display-referred model is evaluated in its own space; the $\mathcal{L}_{\text{raw}}$ model is evaluated in both. Display-referred loss results in higher PSNR/SSIM in all cases.}
\vspace{-5pt}
\label{tab:hard-clip-viewsplit-demosaic-denoise}
\resizebox{\linewidth}{!}{
\begin{tabular}{cl ccc ccc}
\toprule
&
& \multicolumn{3}{c}{rendered to sRGB}
& \multicolumn{3}{c}{rendered to P3} \\
\cmidrule(lr){3-5} \cmidrule(lr){6-8}
& method & loss & PSNR\rlap{$^\uparrow$} & SSIM\rlap{$^\uparrow$} & loss & PSNR\rlap{$^\uparrow$} & SSIM\rlap{$^\uparrow$} \\
\midrule
\multirow{6}{*}{\rotatebox{90}{\textbf{denoising}}}
& Restormer~\cite{restormer} & $\mathcal{L}_{\text{raw}}$ & 35.07 & 0.875 & $\mathcal{L}_{\text{raw}}$ & 36.15 & 0.895 \\
& Restormer~\cite{restormer} & $\mathcal{L}_{\text{sRGB}}$ & \textbf{35.36} & \textbf{0.879} & $\mathcal{L}_{\text{P3}}$ & \textbf{36.44} & \textbf{0.898} \\
\cmidrule{2-8}
& NAFNet~\cite{nafnet} & $\mathcal{L}_{\text{raw}}$ & 34.57 & 0.867 & $\mathcal{L}_{\text{raw}}$ & 35.66 & 0.888 \\
& NAFNet~\cite{nafnet} & $\mathcal{L}_{\text{sRGB}}$ & \textbf{35.06} & \textbf{0.874} & $\mathcal{L}_{\text{P3}}$ & \textbf{36.11} & \textbf{0.894} \\
\cmidrule{2-8}
& ERIRNet~\cite{erirnet-t} & $\mathcal{L}_{\text{raw}}$ & 34.51 & 0.867 & $\mathcal{L}_{\text{raw}}$ & 35.64 & 0.888 \\
& ERIRNet~\cite{erirnet-t} & $\mathcal{L}_{\text{sRGB}}$ & \textbf{35.13} & \textbf{0.875} & $\mathcal{L}_{\text{P3}}$ & \textbf{36.19} & \textbf{0.895} \\
\midrule
\multirow{6}{*}{\rotatebox{90}{\textbf{demosaicing}}}
& ESUM~\cite{tedla2025examining} & $\mathcal{L}_{\text{raw}}$ & 39.74 & 0.984 & $\mathcal{L}_{\text{raw}}$ & 41.18 & 0.988 \\
& ESUM~\cite{tedla2025examining} & $\mathcal{L}_{\text{sRGB}}$ & \textbf{40.30} & \textbf{0.986} & $\mathcal{L}_{\text{P3}}$ & \textbf{41.73} & \textbf{0.989} \\
\cmidrule{2-8}
& NAFNet~\cite{nafnet} & $\mathcal{L}_{\text{raw}}$ & 38.45 & 0.979 & $\mathcal{L}_{\text{raw}}$ & 39.87 & 0.984 \\
& NAFNet~\cite{nafnet} & $\mathcal{L}_{\text{sRGB}}$ & \textbf{38.69} & \textbf{0.980} & $\mathcal{L}_{\text{P3}}$ & \textbf{40.15} & \textbf{0.985} \\
\cmidrule{2-8}
& ERIRNet~\cite{erirnet-t} & $\mathcal{L}_{\text{raw}}$ & 38.58 & 0.981 & $\mathcal{L}_{\text{raw}}$ & 40.03 & 0.985 \\
& ERIRNet~\cite{erirnet-t} & $\mathcal{L}_{\text{sRGB}}$ & \textbf{39.13} & \textbf{0.983} & $\mathcal{L}_{\text{P3}}$ & \textbf{40.63} & \textbf{0.987} \\
\bottomrule
\end{tabular}
}
\end{minipage}
\vfill

\begin{minipage}{\linewidth}
\centering
\small
\setlength{\tabcolsep}{6pt}
\caption{We report photofinishing results on MIT-Adobe FiveK~\cite{fivek} (Expert~C). Replacing the baseline color-corrected image with the color-corrected \methodname{} image (+\methodname{}) improves PSNR, SSIM, LPIPS, and $\Delta E_{2000}$ for both networks.}
\vspace{-5pt}
\label{tab:isp-comparison-neural}
\begin{tabular}{l cccc}
\toprule
method & PSNR $\uparrow$ & SSIM $\uparrow$ & LPIPS $\downarrow$ & $\Delta E_{2000}$ $\downarrow$ \\
\midrule
ParamISP~\cite{paramisp}                     & 22.07 & 0.799 & 0.151 & 8.78 \\
\;\;+ \methodname{}                          & \textbf{22.49} & \textbf{0.846} & \textbf{0.130} & \textbf{8.12} \\
\midrule
MNISP~\cite{afifi2025modularneuralimagesignal} & 23.54 & 0.851 & 0.125 & 7.39 \\
\;\;+ \methodname{}                          & \textbf{23.67} & \textbf{0.875} & \textbf{0.115} & \textbf{7.07} \\
\bottomrule
\end{tabular}
\end{minipage}

\vfill
\begin{minipage}{\linewidth} %
\centering
\includegraphics[width=0.99\linewidth]{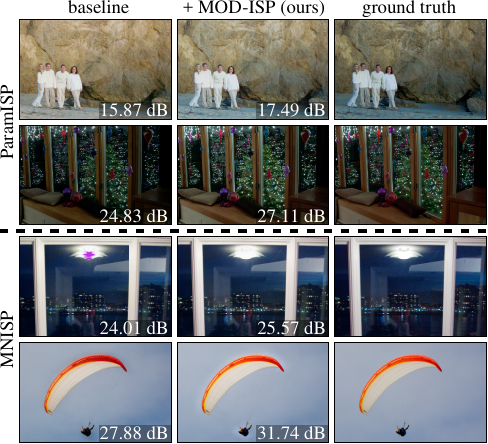}
\vspace{-5pt}
\captionof{figure}{Replacing the input of neural ISPs with the color-corrected \methodname{} image (+\methodname{}) improves photofinishing on MIT-Adobe FiveK~\cite{fivek} (Expert~C). Both ParamISP~\cite{paramisp} (top) and MNISP~\cite{afifi2025modularneuralimagesignal} (bottom) reproduce the ground-truth target more closely with the \methodname{} input.}
\label{fig:photofinishing-comparison}
\end{minipage}
\par\vspace{0pt} %
\end{minipage}
\end{table}

\noindent\textbf{sRGB denoising.}
Using SIDD-CC~\cite{sidd-cc}, we compare no augmentation, offline augmentation with two additional pre-rendered copies per image, and online augmentation.
For each strategy, we train NAFNet~\cite{nafnet} and Restormer~\cite{restormer}. To measure the impact of augmentation strategies across different dataset scales, we conduct experiments on both a limited subset of 10 scenes and all 101 training scenes. As \cref{tab:augmentation-scaling} shows, online augmentation yields the highest PSNR for both networks at both dataset scales, and uses less than half the storage of offline augmentation. The gains are largest with the 10-scene subset.

\noindent\textbf{sRGB white balance correction.}
Post-capture white-balance correction maps an incorrectly white-balanced sRGB image to a corrected target~\cite{afifi2020deep}. We train DeepWB~\cite{afifi2020deep} on the NUS~\cite{nus} dataset with the same augmentation strategies as for sRGB denoising.
To test generalization beyond NUS, we evaluate on both the NUS test split and the rendered Cube+~\cite{rendered_cube} dataset, which is produced by a different ISP and from a camera never seen during training. Among the three strategies in \cref{tab:augmentation-white-balance-cube-2}, online augmentation achieves the lowest error on both datasets and reduces residual color casts (\cref{fig:augmentation}).

\section{Conclusion}
\label{sec:conclusion}
We presented \methodname{}, a modern software ISP for current research workflows. \methodname{} is DNG-compliant, modular, open-source, differentiable, and GPU-accelerated.
Together, these properties enable raw restoration networks to be trained in the target display space, improve neural ISP renderings, and make online augmentation of raw datasets practical.
By releasing \methodname{} as a pip-installable package, we provide the community with a DNG-compliant ISP to measure against, differentiate through, and build upon.

\noindent\textbf{Limitations.} \methodname{} implements the public DNG specification but cannot replicate the proprietary processing used by camera manufacturers and commercial raw image editors. Our pipeline does not currently support multi-image fusion (e.g., burst imaging), although its modular design allows such stages to be added. Additionally, \methodname{} requires DNG input, so other raw formats must first be converted via the Adobe DNG Converter~\cite{dng_converter}.

\begin{table}[p]
\begin{minipage}[b][\textheight][s]{\linewidth} %
\begin{minipage}{\linewidth}
\centering
\caption{
We measure the effect of augmentation on sRGB denoising on SIDD-CC~\cite{sidd-cc}, with 10 or all 101 training scenes. We compare training without augmentation (\emph{none}), on a fixed augmented dataset rendered before training (\emph{offline}), and with \methodname{} re-rendering new augmented data at every step (\emph{online}). We additionally report disk storage for each augmentation strategy.
}
\vspace{-5pt}
\label{tab:augmentation-scaling}
\small
\setlength{\tabcolsep}{4.2pt}
\begin{tabular}{@{}c l c cc cc@{}}
\toprule
& & & \multicolumn{2}{c}{NAFNet~\cite{nafnet}} & \multicolumn{2}{c}{Restormer~\cite{restormer}} \\
\cmidrule(lr){4-5} \cmidrule(lr){6-7}
\smash{\shortstack{training\\scenes}} & \multicolumn{1}{c}{\smash{\shortstack{aug.\\strategy}}} & \smash{\shortstack{disk\\(GB)}} & PSNR \rlap{$^\uparrow$} & SSIM \rlap{$^\uparrow$} & PSNR \rlap{$^\uparrow$} & SSIM \rlap{$^\uparrow$} \\
\midrule
\multirow{3}{*}{10}
& none    & 1.6 & 32.84 & 0.8239 & 33.21 & 0.8329 \\
& offline & 4.7 & 33.60 & 0.8399 & 33.98 & 0.8527 \\
& online  & 2.1 & \textbf{33.81} & \textbf{0.8464} & \textbf{34.23} & \textbf{0.8559} \\
\midrule
\multirow{3}{*}{101}
& none    & 15.9 & 35.07 & 0.8723 & 35.42 & 0.8792 \\
& offline & 47.6 & 35.07 & 0.8739 & 35.51 & \textbf{0.8827} \\
& online  & 21.2 & \textbf{35.23} & \textbf{0.8757} & \textbf{35.62} & 0.8824 \\
\bottomrule
\end{tabular}
\end{minipage}
\vfill
\begin{minipage}{\linewidth}
\centering
\caption{
We measure the effect of metadata augmentation on sRGB white-balance correction. Following DeepWB~\cite{afifi2020deep}, we train on NUS~\cite{nus} pairs rendered by \methodname{} with incorrect and correct white balance, and test on held-out NUS images and on rendered Cube+~\cite{rendered_cube}. We compare a single rendering per training image (\emph{none}), an augmented dataset rendered before training (\emph{offline}), and \methodname{} re-rendering new augmentations at every step (\emph{online}). For each augmentation strategy, we report mean angular error (MAE), $\Delta E_{2000}$~\cite{deltae2000}, and disk storage.
}
\vspace{-5pt}
\label{tab:augmentation-white-balance-cube-2}
\small
\begin{tabular}{@{}l c cc cc@{}}
\toprule
& & \multicolumn{2}{c}{NUS~\cite{nus}} & \multicolumn{2}{c}{rendered Cube+~\cite{rendered_cube}} \\
\cmidrule(lr){3-4} \cmidrule(lr){5-6}
\smash{\shortstack[l]{aug.\\strategy}} & \smash{\shortstack{disk\\(GB)}} & MAE\rlap{$^\downarrow$} & $\Delta E_{2000}$\rlap{$^\downarrow$} & MAE\rlap{$^\downarrow$} & $\Delta E_{2000}$\rlap{$^\downarrow$} \\
\midrule
none    & 136.6 & 4.54 & 4.04 & 4.31 & 5.70 \\
offline & 409.7 & 3.68 & 3.31 & 4.02 & 5.24 \\
online  & 137.1 & \textbf{3.34} & \textbf{2.97} & \textbf{3.98} & \textbf{5.14} \\
\bottomrule
\end{tabular}
\end{minipage}
\vfill
\begin{minipage}{\linewidth}
\centering
\includegraphics[width=1.0\linewidth]{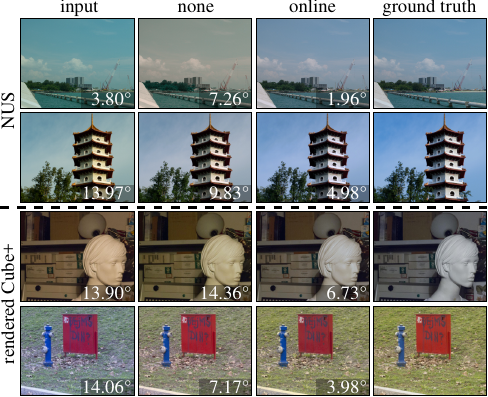}
\vspace{-18pt}
\captionof{figure}{We visualize qualitative results of white-balance correction with DeepWB~\cite{afifi2020deep} trained on NUS~\cite{nus} without dataset augmentation (none) and with online \methodname{} augmentation (online). We evaluate on NUS~\cite{nus} (top) and on rendered Cube+~\cite{rendered_cube} (bottom). Rendered Cube+ contains images from a different ISP and from a camera not seen during training. Online augmentation reduces color casts and lowers mean angular error.}
\label{fig:augmentation}
\end{minipage}
\par\vspace{0pt} %
\end{minipage}
\end{table}

\noindent\textbf{Future Work.} The modularity and differentiability of \methodname{} open several directions for future work. First, \methodname{} can be reconfigured for tasks such as rendering raw 3D representations~\cite{guo2026dark3r} or synthesizing reflections~\cite{kee2025reflectionremoval}. Second, \methodname{} enables optimizing any network through the ISP, allowing extensions beyond the raw restoration networks we demonstrated. Third, \methodname{} enables joint training of the ISP with downstream vision tasks~\cite{berdan2025rerawrgbtorawimagereconstruction}. Beyond computational photography, \methodname{} broadly applies to computer vision, since ISP design directly affects downstream model performance. A growing body of work in robotics~\cite{d2023robotic, liu2026rawvla}, autonomous driving~\cite{ghilotti2026truckdrive}, augmented reality~\cite{perrett2025hdepic}, and object detection~\cite{sony2025ram} could benefit from raw data integration, in which fixed camera pipelines are replaced by processing that can be tuned or learned jointly with each task. Such a shift calls for ISPs that are fast, modular, differentiable, and native to modern GPU parallelization, a gap \methodname{} is designed to close.

\section*{LLM Usage Statement}
\label{sec:llmusagestatement}
We used OpenAI ChatGPT, Anthropic Claude, and Google Gemini to assist with writing this manuscript, including drafting and restructuring text and improving language and clarity. We used Anthropic Claude and OpenAI ChatGPT to write, edit, and review code for implementing \methodname{} and running the experiments. We used Google Gemini to refine SVG files for figures, and Perplexity to assist with the literature search. The authors checked every cited work. No LLMs or generative AI tools were used to generate data or images for the experiments, or to develop the research ideas, hypotheses, claims, or conclusions. The authors take full responsibility for all content.

{
    \small
    \bibliographystyle{ieeenat_fullname}
    \bibliography{main}

\begin{thebibliography}{97}
\providecommand{\natexlab}[1]{#1}
\providecommand{\url}[1]{\texttt{#1}}
\expandafter\ifx\csname urlstyle\endcsname\relax
  \providecommand{\doi}[1]{doi: #1}\else
  \providecommand{\doi}{doi: \begingroup \urlstyle{rm}\Url}\fi

\bibitem[Abdelhamed(2022)]{scp}
Abdelrahman Abdelhamed.
\newblock Simple camera pipeline.
\newblock \url{https://github.com/AbdoKamel/simple-camera-pipeline}, 2022.
\newblock Accessed: 2026-11-16.

\bibitem[Abdelhamed et~al.(2018)Abdelhamed, Lin, and Brown]{sidd}
Abdelrahman Abdelhamed, Stephen Lin, and Michael~S. Brown.
\newblock A high-quality denoising dataset for smartphone cameras.
\newblock In \emph{CVPR}, 2018.

\bibitem[Adams et~al.(2012)Adams, Jacobs, Dolson, Tico, Pulli, Talvala, Ajdin,
  Vaquero, Lensch, Horowitz, Park, Gelfand, Baek, Matusik, and
  Levoy]{adams_frankencamera_SIGGRAPH2010}
Andrew Adams, David~E. Jacobs, Jennifer Dolson, Marius Tico, Kari Pulli,
  Eino-Ville Talvala, Boris Ajdin, Daniel Vaquero, Hendrik P.~A. Lensch, Mark
  Horowitz, Sung~Hee Park, Natasha Gelfand, Jongmin Baek, Wojciech Matusik, and
  Marc Levoy.
\newblock The frankencamera: an experimental platform for computational
  photography.
\newblock \emph{Commun. ACM}, 2012.

\bibitem[{Adobe Inc.}(2025)]{cameraraw}
{Adobe Inc.}
\newblock Adobe camera raw.
\newblock
  \url{https://helpx.adobe.com/camera-raw/desktop/using/supported-cameras.html},
  2025.
\newblock Accessed: 2026-11-16.

\bibitem[{Adobe Inc.}(2026)]{lightroom}
{Adobe Inc.}
\newblock Adobe lightroom.
\newblock \url{https://www.adobe.com/products/photoshop-lightroom.html}, 2026.
\newblock Accessed: 2026-11-16.

\bibitem[Afifi and Abuolaim(2021)]{afifi2021raw2raw}
Mahmoud Afifi and Abdullah Abuolaim.
\newblock Semi-supervised raw-to-raw mapping.
\newblock In \emph{BMVC}, 2021.

\bibitem[Afifi and Brown(2020)]{afifi2020deep}
Mahmoud Afifi and Michael~S Brown.
\newblock Deep white-balance editing.
\newblock In \emph{CVPR}, 2020.

\bibitem[Afifi et~al.(2019)Afifi, Price, Cohen, and Brown]{rendered_cube}
Mahmoud Afifi, Brian Price, Scott Cohen, and Michael~S Brown.
\newblock When color constancy goes wrong: Correcting improperly white-balanced
  images.
\newblock In \emph{CVPR}, 2019.

\bibitem[Afifi et~al.(2021)Afifi, Derpanis, Ommer, and
  Brown]{afifi2021learning}
Mahmoud Afifi, Konstantinos~G. Derpanis, Bj{\"o}rn Ommer, and Michael~S Brown.
\newblock Learning multi-scale photo exposure correction.
\newblock In \emph{CVPR}, 2021.

\bibitem[Afifi et~al.(2025)Afifi, Zhao, Punnappurath, Abdelsalam, Zhang, and
  Brown]{afifi2025time}
Mahmoud Afifi, Luxi Zhao, Abhijith Punnappurath, Mohamed~Ashraf Abdelsalam, Ran
  Zhang, and Michael~S. Brown.
\newblock Time-aware auto white balance in mobile photography.
\newblock In \emph{ICCV}, 2025.

\bibitem[Afifi et~al.(2026)Afifi, Wang, Zhang, and
  Brown]{afifi2025modularneuralimagesignal}
Mahmoud Afifi, Zhongling Wang, Ran Zhang, and Michael~S Brown.
\newblock Modular neural image signal processing.
\newblock In \emph{SIGGRAPH Asia}, 2026.

\bibitem[Berdan et~al.(2025)Berdan, Besbinar, Reinders, Otsuka, and
  Iso]{berdan2025rerawrgbtorawimagereconstruction}
Radu Berdan, Beril Besbinar, Christoph Reinders, Junji Otsuka, and Daisuke Iso.
\newblock Re{RAW}: {RGB}-to-{RAW} image reconstruction via stratified sampling
  for efficient object detection on the edge.
\newblock In \emph{CVPR}, 2025.

\bibitem[Brooks et~al.(2019)Brooks, Mildenhall, Xue, Chen, Sharlet, and
  Barron]{brooks2019unprocessing}
Tim Brooks, Ben Mildenhall, Tianfan Xue, Jiawen Chen, Dillon Sharlet, and
  Jonathan~T Barron.
\newblock Unprocessing images for learned raw denoising.
\newblock In \emph{CVPR}, 2019.

\bibitem[Buckler et~al.(2017)Buckler, Jayasuriya, and
  Sampson]{buckler2017reconfiguring}
Mark Buckler, Suren Jayasuriya, and Adrian Sampson.
\newblock Reconfiguring the imaging pipeline for computer vision.
\newblock In \emph{ICCV}, 2017.

\bibitem[bullbin(2026)]{pysp}
bullbin.
\newblock py{SP}.
\newblock \url{https://github.com/bullbin/pySP}, 2026.
\newblock Accessed: 2026-11-16.

\bibitem[Bychkovsky et~al.(2011)Bychkovsky, Paris, Chan, and Durand]{fivek}
Vladimir Bychkovsky, Sylvain Paris, Eric Chan, and Fr{\'e}do Durand.
\newblock Learning photographic global tonal adjustment with a database of
  input / output image pairs.
\newblock In \emph{CVPR}, 2011.

\bibitem[Cardei et~al.(2002)Cardei, Funt, and Barnard]{cardei2002estimating}
Vlad~C. Cardei, Brian Funt, and Kobus Barnard.
\newblock Estimating the scene illumination chromaticity by using a neural
  network.
\newblock \emph{JOSA A}, 2002.

\bibitem[Chen et~al.(2022)Chen, Chu, Zhang, and Sun]{nafnet}
Liangyu Chen, Xiaojie Chu, Xiangyu Zhang, and Jian Sun.
\newblock Simple baselines for image restoration.
\newblock In \emph{ECCV}, 2022.

\bibitem[Cheng et~al.(2014)Cheng, Prasad, and Brown]{nus}
Dongliang Cheng, Dilip~K. Prasad, and Michael~S. Brown.
\newblock Illuminant estimation for color constancy: why spatial-domain methods
  work and the role of the color distribution.
\newblock \emph{JOSA A}, 2014.

\bibitem[Conde et~al.(2024{\natexlab{a}})Conde, Vasluianu, and Timofte]{BSRAW}
Marcos~V. Conde, Florin Vasluianu, and Radu Timofte.
\newblock Bsraw: Improving blind raw image super-resolution.
\newblock In \emph{WACV}, 2024{\natexlab{a}}.

\bibitem[Conde et~al.(2024{\natexlab{b}})Conde, Vasluianu, Timofte, Zhang, Li,
  Wang, Li, Liu, Park, Song, Kim, Huang, Yu, Wan, Xiang, Lin, Zhong, Zhang,
  Sun, Yin, Zuo, Xu, Jiang, Sun, Zhu, Li, Chen, Li, Ning, Zhao, Chen, Yu, Xu,
  Xu, and Dou]{Conde_2024_CVPR}
Marcos~V. Conde, Florin-Alexandru Vasluianu, Radu Timofte, Jianxing Zhang, Jia
  Li, Fan Wang, Xiaopeng Li, Zikun Liu, Hyunhee Park, Sejun Song, Changho Kim,
  Zhijuan Huang, Hongyuan Yu, Cheng Wan, Wending Xiang, Jiamin Lin, Hang Zhong,
  Qiaosong Zhang, Yue Sun, Xuanwu Yin, Kunlong Zuo, Senyan Xu, Siyuan Jiang,
  Zhijing Sun, Jiaying Zhu, Liangyan Li, Ke Chen, Yunzhe Li, Yimo Ning, Guanhua
  Zhao, Jun Chen, Jinyang Yu, Kele Xu, Qisheng Xu, and Yong Dou.
\newblock Deep {RAW} image super-resolution. a {NTIRE} 2024 challenge survey.
\newblock In \emph{CVPRW}, 2024{\natexlab{b}}.

\bibitem[Conde et~al.(2025{\natexlab{a}})Conde, Lu, and Timofte]{pixtalk}
Marcos~V. Conde, Zihao Lu, and Radu Timofte.
\newblock Pix{T}alk: Controlling photorealistic image processing and editing
  with language.
\newblock In \emph{ICCV}, 2025{\natexlab{a}}.

\bibitem[Conde et~al.(2025{\natexlab{b}})Conde, Timofte, Lu, Kong, Xing, Wang,
  Han, Park, Zhang, Luo, Chen, Liu, Pang, Yang, Wang, Cao, Jiang, Xu, Jiang,
  Fu, Zha, Hao, He, Li, Yang, Yu, Hong, Yi, Chen, Zhang, Jin, Li, Liu, Song,
  Sun, Wang, Wang, Lu, and Ruangsang]{erirnet-t}
Marcos~V. Conde, Radu Timofte, Zihao Lu, Xiangyu Kong, Xiaoxia Xing, Fan Wang,
  Suejin Han, MinKyu Park, Tianyu Zhang, Xin Luo, Yeda Chen, Dong Liu, Li Pang,
  Yuhang Yang, Hongzhong Wang, Xiangyong Cao, Ruixuan Jiang, Senyan Xu, Siyuan
  Jiang, Xueyang Fu, ZhengJun Zha, Tianyu Hao, Yuhong He, Ruoqi Li, Yueqi Yang,
  Xiang Yu, Guanlan Hong, Minmin Yi, Yuanjia Chen, Liwen Zhang, Zijie Jin,
  Cheng Li, Lian Liu, Wei Song, Heng Sun, Yubo Wang, Jinghua Wang, Jiajie Lu,
  and Watchara Ruangsang.
\newblock {NTIRE} 2025 challenge on {RAW} image restoration and
  super-resolution.
\newblock In \emph{CVPRW}, 2025{\natexlab{b}}.

\bibitem[contributors(2017)]{rawpixls}
RAW.PIXLS.US contributors.
\newblock Raw.pixls.us.
\newblock \url{https://raw.pixls.us/}, 2017.
\newblock Accessed: 2026-11-16.

\bibitem[D'Ambrosio et~al.(2023)D'Ambrosio, Abelian, Abeyruwan, Ahn, Bewley,
  Boyd, Choromanski, Cortes, Coumans, Ding, et~al.]{d2023robotic}
David~B D'Ambrosio, Jonathan Abelian, Saminda Abeyruwan, Michael Ahn, Alex
  Bewley, Justin Boyd, Krzysztof Choromanski, Omar Cortes, Erwin Coumans,
  Tianli Ding, et~al.
\newblock Robotic table tennis: A case study into a high speed learning system.
\newblock In \emph{Robotics: Science and Systems}, 2023.

\bibitem[Dong et~al.(2016)Dong, Loy, He, and Tang]{dong2015image}
Chao Dong, Chen~Change Loy, Kaiming He, and Xiaoou Tang.
\newblock Image super-resolution using deep convolutional networks.
\newblock \emph{IEEE TPAMI}, 2016.

\bibitem[Farghaly et~al.(2023)Farghaly, Mansour, and Sewisy]{farghaly2023two}
Marwa Farghaly, Romany~F. Mansour, and Adel~A. Sewisy.
\newblock Two-stage deep learning framework for s{RGB} image white balance.
\newblock \emph{Signal, Image and Video Processing}, 2023.

\bibitem[Flepp et~al.(2024)Flepp, Ignatov, Timofte, and
  Van~Gool]{flepp2024real}
Roman Flepp, Andrey Ignatov, Radu Timofte, and Luc Van~Gool.
\newblock Real-world mobile image denoising dataset with efficient baselines.
\newblock In \emph{CVPR}, 2024.

\bibitem[Gamrian et~al.(2025)Gamrian, Barel, Li, Yoshimura, and
  Iso]{sony2025ram}
Shani Gamrian, Hila Barel, Feiran Li, Masakazu Yoshimura, and Daisuke Iso.
\newblock Beyond {RGB}: Adaptive parallel processing for raw object detection.
\newblock In \emph{ICCV}, 2025.

\bibitem[Ghilotti et~al.(2026)Ghilotti, Palladin, Brucker, Sigal, Bijelic, and
  Heide]{ghilotti2026truckdrive}
Filippo Ghilotti, Edoardo Palladin, Samuel Brucker, Adam Sigal, Mario Bijelic,
  and Felix Heide.
\newblock {TruckDrive}: Long-range autonomous highway driving dataset.
\newblock In \emph{CVPR}, 2026.

\bibitem[Ghimpe{\c{t}}eanu et~al.(2016)Ghimpe{\c{t}}eanu, Batard, Seybold, and
  Bertalm{\'i}o]{ghimpeteanu2016local}
Gabriela Ghimpe{\c{t}}eanu, Thomas Batard, Tamara Seybold, and Marcelo
  Bertalm{\'i}o.
\newblock Local denoising applied to {RAW} images may outperform non-local
  patch-based methods applied to the camera output.
\newblock \emph{Electronic Imaging}, 2016.

\bibitem[Guo et~al.(2026)Guo, Malik, Tedla, Dai, Qin, Salehe, Attal, Nousias,
  Kutulakos, and Lindell]{guo2026dark3r}
Andrew~Y Guo, Anagh Malik, SaiKiran Tedla, Yutong Dai, Yiqian Qin, Zach Salehe,
  Benjamin Attal, Sotiris Nousias, Kyros Kutulakos, and David~B. Lindell.
\newblock {Dark3R}: Learning structure from motion in the dark.
\newblock In \emph{CVPR}, 2026.

\bibitem[Hansen et~al.(2021)Hansen, Vilkin, Krustalev, Imber, Talagala,
  Hanwell, Mattina, and Whatmough]{hansen2021isp4ml}
Patrick Hansen, Alexey Vilkin, Yury Krustalev, James Imber, Dumidu Talagala,
  David Hanwell, Matthew Mattina, and Paul~N Whatmough.
\newblock {ISP4ML}: The role of image signal processing in efficient deep
  learning vision systems.
\newblock In \emph{ICPR}, 2021.

\bibitem[Hasinoff et~al.(2016)Hasinoff, Sharlet, Geiss, Adams, Barron, Kainz,
  Chen, and Levoy]{hasinoff2016burst}
Samuel~W. Hasinoff, Dillon Sharlet, Ryan Geiss, Andrew Adams, Jonathan~T.
  Barron, Florian Kainz, Jiawen Chen, and Marc Levoy.
\newblock Burst photography for high dynamic range and low-light imaging on
  mobile cameras.
\newblock \emph{ACM TOG}, 2016.

\bibitem[He et~al.(2024)He, Hu, Wang, Wang, Wang, Zhang, Yan, Chen, Li, Xie,
  Zhang, and Zhou]{fourier}
Xuanhua He, Tao Hu, Guoli Wang, Zejin Wang, Run Wang, Qian Zhang, Keyu Yan,
  Ziyi Chen, Rui Li, Chenjun Xie, Jie Zhang, and Man Zhou.
\newblock Enhancing {RAW}-to-s{RGB} with decoupled style structure in fourier
  domain.
\newblock In \emph{AAAI}, 2024.

\bibitem[Hirakawa and Parks(2003)]{ahd_demosaicing}
Keigo Hirakawa and Thomas~W Parks.
\newblock Adaptive homogeneity-directed demosaicing algorithm.
\newblock In \emph{ICIP}, 2003.

\bibitem[Hu et~al.(2022)Hu, Chen, and Allebach]{hu2022joint}
Litao Hu, Huaijin Chen, and Jan~P. Allebach.
\newblock Joint multi-scale tone mapping and denoising for {HDR} image
  enhancement.
\newblock In \emph{WACV}, 2022.

\bibitem[Huang et~al.(2023)Huang, Zhao, Zhou, Xiao, Zheng, Zheng, and
  Xiong]{huang2023learning}
Jie Huang, Feng Zhao, Man Zhou, Jie Xiao, Naishan Zheng, Kaiwen Zheng, and
  Zhiwei Xiong.
\newblock Learning sample relationship for exposure correction.
\newblock In \emph{CVPR}, 2023.

\bibitem[Ignatov et~al.(2020)Ignatov, Van~Gool, and
  Timofte]{ignatov2020replacing}
Andrey Ignatov, Luc Van~Gool, and Radu Timofte.
\newblock Replacing mobile camera {ISP} with a single deep learning model.
\newblock In \emph{CVPRW}, 2020.

\bibitem[Ignatov et~al.(2022)Ignatov, Sycheva, Timofte, Tseng, Xu, Yu, Chiang,
  Kuo, Chen, Cheng, and Gool]{microisp}
Andrey Ignatov, Anastasia Sycheva, Radu Timofte, Yu Tseng, Yu-Syuan Xu,
  Po-Hsiang Yu, Cheng-Ming Chiang, Hsien-Kai Kuo, Min-Hung Chen, Chia-Ming
  Cheng, and Luc~Van Gool.
\newblock Micro{ISP}: Processing 32{MP} photos on mobile devices with deep
  learning.
\newblock In \emph{ECCV}, 2022.

\bibitem[Inc.(2026{\natexlab{a}})]{dng_converter}
Adobe Inc.
\newblock Adobe {DNG} converter.
\newblock \url{https://helpx.adobe.com/camera-raw/digital-negative.html},
  2026{\natexlab{a}}.
\newblock Version 19.0, Accessed: 2026-11-16.

\bibitem[Inc.(2026{\natexlab{b}})]{dng_sdk}
Adobe Inc.
\newblock Adobe {DNG SDK}.
\newblock \url{https://helpx.adobe.com/ca/security/products/dng-sdk.html},
  2026{\natexlab{b}}.
\newblock Version 1.7.1 Build 2802, Accessed: 2026-11-16.

\bibitem[Inc.(2026{\natexlab{c}})]{dng_spec}
Adobe Inc.
\newblock Digital negative {(DNG)} specification.
\newblock \url{https://helpx.adobe.com/camera-raw/digital-negative.html},
  2026{\natexlab{c}}.
\newblock Version 1.7.1.0, Accessed: 2026-11-16.

\bibitem[Karaimer and Brown(2016)]{karaimer_brown_ECCV_2016}
Hakki~Can Karaimer and Michael~S. Brown.
\newblock A software platform for manipulating the camera imaging pipeline.
\newblock In \emph{ECCV}, 2016.

\bibitem[Karargyris(2015)]{karargyris2015color}
Alexandros Karargyris.
\newblock Color space transformation network.
\newblock \emph{arXiv preprint arXiv:1511.01064}, 2015.

\bibitem[Kee et~al.(2025)Kee, Pikielny, Blackburn-Matzen, and
  Levoy]{kee2025reflectionremoval}
Eric Kee, Adam Pikielny, Kevin Blackburn-Matzen, and Marc Levoy.
\newblock Removing reflections from raw photos.
\newblock In \emph{CVPR}, 2025.

\bibitem[Kim et~al.(2024)Kim, Kim, Lee, Lee, Baek, and Cho]{paramisp}
Woohyeok Kim, Geonu Kim, Junyong Lee, Seungyong Lee, Seung-Hwan Baek, and
  Sunghyun Cho.
\newblock Param{ISP}: Learned forward and inverse {ISP}s using camera
  parameters.
\newblock In \emph{CVPR}, 2024.

\bibitem[Kingma and Ba(2015)]{adam}
Diederik~P. Kingma and Jimmy Ba.
\newblock Adam: A method for stochastic optimization.
\newblock In \emph{ICLR}, 2015.

\bibitem[Levoy(2010)]{levoy_camera20_2010}
Marc Levoy.
\newblock Experimental platforms for computational photography.
\newblock \emph{IEEE Computer Graphics and Applications}, 2010.

\bibitem[Li et~al.(2026)Li, Qiu, Cao, Xie, Ji, and Sun]{lireal}
Gongzhe Li, Linwei Qiu, Peibei Cao, Fengying Xie, Xiangyang Ji, and Qilin Sun.
\newblock Real-time scene-adaptive tone mapping for high-dynamic range object
  detection.
\newblock In \emph{NeurIPS}, 2026.

\bibitem[Li et~al.(2024)Li, Wang, Chen, Zhang, Gu, and Xue]{dualdn}
Ruikang Li, Yujin Wang, Shiqi Chen, Fan Zhang, Jinwei Gu, and Tianfan Xue.
\newblock Dual{Dn}: Dual-domain denoising via differentiable {ISP}.
\newblock In \emph{ECCV}, 2024.

\bibitem[Liang et~al.(2021)Liang, Cai, Cao, and Zhang]{CameraNet}
Zhetong Liang, Jianrui Cai, Zisheng Cao, and Lei Zhang.
\newblock {CameraNet}: A two-stage framework for effective camera {ISP}
  learning.
\newblock \emph{IEEE TIP}, 2021.

\bibitem[Liu et~al.(2022)Liu, Feng, Wang, Wang, Zhu, Li, and Lei]{flexisp}
Shuai Liu, Chaoyu Feng, Xiaotao Wang, Hao Wang, Ran Zhu, Yongqiang Li, and Lei
  Lei.
\newblock Deep-{F}lex{ISP}: A three-stage framework for night photography
  rendering.
\newblock In \emph{CVPRW}, 2022.

\bibitem[Liu et~al.(2026)Liu, Zhou, Qian, Fang, Hou, Zhou, Gu, Sui, Yang, and
  Cui]{liu2026rawvla}
Shuhong Liu, Heng Zhou, Lingfeng Qian, Yuhao Fang, Xianbao Hou, Qianyu Zhou,
  Lin Gu, Wei Sui, Jianfei Yang, and Ziteng Cui.
\newblock Rawvla: Embodied neural image signal processor for robotic
  manipulation.
\newblock \emph{arXiv preprint arXiv:2609.37530}, 2026.

\bibitem[LLC(2026)]{libraw}
LibRaw LLC.
\newblock Lib{R}aw.
\newblock \url{https://www.libraw.org/}, 2026.
\newblock Accessed: 2026-11-16.

\bibitem[Lou et~al.(2015)Lou, Gevers, Hu, and Lucassen]{lou2015color}
Zhongyu Lou, Theo Gevers, Ninghang Hu, and Marcel~P Lucassen.
\newblock Color constancy by deep learning.
\newblock In \emph{BMVC}, 2015.

\bibitem[Luo et~al.(2001)Luo, Cui, and Rigg]{deltae2000}
M~Ronnier Luo, Guihua Cui, and Bryan Rigg.
\newblock The development of the {CIE} 2000 colour-difference formula:
  {CIEDE}2000.
\newblock \emph{Color Research \& Application}, 2001.

\bibitem[Ma et~al.(2023)Ma, Wang, Zhang, and Zhang]{ma2023restoration}
Jiaqi Ma, Guoli Wang, Lefei Zhang, and Qian Zhang.
\newblock Restoration and enhancement on low exposure raw images by joint
  demosaicing and denoising.
\newblock \emph{Neural Networks}, 2023.

\bibitem[Mildenhall et~al.(2022)Mildenhall, Hedman, Martin-Brualla, Srinivasan,
  and Barron]{mildenhall2022_nerf_in_the_dark}
Ben Mildenhall, Peter Hedman, Ricardo Martin-Brualla, Pratul~P. Srinivasan, and
  Jonathan~T. Barron.
\newblock Ne{RF} in the dark: High dynamic range view synthesis from noisy raw
  images.
\newblock In \emph{CVPR}, 2022.

\bibitem[Mohammadi et~al.(2026)Mohammadi, Honari, Tsogkas, Aumentado-Armstrong,
  Brown, Mohomed, Derpanis, Levinshtein, and Gilitschenski]{sidd-cc}
Mohammad Mohammadi, Sina Honari, Stavros Tsogkas, Tristan Aumentado-Armstrong,
  Michael~S Brown, Iqbal Mohomed, Konstantinos~G Derpanis, Alex Levinshtein,
  and Igor Gilitschenski.
\newblock Why low-light cameras go color blind: Removing color bias in raw
  denoising.
\newblock In \emph{ICCP}, 2026.

\bibitem[Monakhova et~al.(2022)Monakhova, Richter, Waller, and
  Koltun]{Monakhova_2022_CVPR}
Kristina Monakhova, Stephan~R. Richter, Laura Waller, and Vladlen Koltun.
\newblock Dancing under the stars: Video denoising in starlight.
\newblock In \emph{CVPR}, 2022.

\bibitem[Morawski et~al.(2022)Morawski, Chen, Lin, Dangi, He, and
  Hsu]{morawski2022genispneuralisplowlight}
Igor Morawski, Yu-An Chen, Yu-Sheng Lin, Shusil Dangi, Kai He, and Winston Hsu.
\newblock Gen{ISP}: Neural {ISP} for low-light machine cognition.
\newblock In \emph{CVPRW}, 2022.

\bibitem[Paris(2007)]{paris2007gentle}
Sylvain Paris.
\newblock A gentle introduction to bilateral filtering and its applications.
\newblock \emph{ACM SIGGRAPH 2007 courses}, 2007.

\bibitem[Peng et~al.(2025)Peng, Li, Pei, Ren, Xu, Wang, Cao, and
  Zha]{peng2024unveilinghiddendetailsraw}
Long Peng, Wenbo Li, Renjing Pei, Jingjing Ren, Jiaqi Xu, Yang Wang, Yang Cao,
  and Zheng-Jun Zha.
\newblock Towards realistic data generation for real-world super-resolution.
\newblock In \emph{ICLR}, 2025.

\bibitem[Perrett et~al.(2025)Perrett, Darkhalil, Sinha, Emara, Pollard, Parida,
  Liu, Gatti, Bansal, Flanagan, et~al.]{perrett2025hdepic}
Toby Perrett, Ahmad Darkhalil, Saptarshi Sinha, Omar Emara, Sam Pollard,
  Kranti~Kumar Parida, Kaiting Liu, Prajwal Gatti, Siddhant Bansal, Kevin
  Flanagan, et~al.
\newblock Hd-epic: A highly-detailed egocentric video dataset.
\newblock In \emph{CVPR}, 2025.

\bibitem[Punnappurath et~al.(2022)Punnappurath, Abuolaim, Abdelhamed,
  Levinshtein, and Brown]{day_to_night_punnappurath_2022_cvpr}
Abhijith Punnappurath, Abdullah Abuolaim, Abdelrahman Abdelhamed, Alex
  Levinshtein, and Michael~S. Brown.
\newblock Day-to-night image synthesis for training nighttime neural isps.
\newblock In \emph{CVPR}, 2022.

\bibitem[Punnappurath et~al.(2026)Punnappurath, Zhao, Zhao, Nguyen, Grzeszczuk,
  and Brown]{editawarerawreconstruction}
Abhijith Punnappurath, Luxi Zhao, Ke Zhao, Hue Nguyen, Radek Grzeszczuk, and
  Michael~S. Brown.
\newblock Edit-aware raw reconstruction.
\newblock In \emph{CVPR}, 2026.

\bibitem[Raimundo et~al.(2022)Raimundo, Ignatov, and Timofte]{lan}
Daniel~Wirzberger Raimundo, Andrey Ignatov, and Radu Timofte.
\newblock {LAN}: Lightweight attention-based network for {RAW}-to-{RGB}
  smartphone image processing.
\newblock In \emph{CVPRW}, 2022.

\bibitem[Ratnasingam(2019)]{Ratnasingam_2019_ICCV}
Sivalogeswaran Ratnasingam.
\newblock Deep camera: A fully convolutional neural network for image signal
  processing.
\newblock In \emph{ICCVW}, 2019.

\bibitem[rawsamples.ch Contributors(2007)]{rawsamples}
rawsamples.ch Contributors.
\newblock rawsamples.ch.
\newblock \url{https://rawsamples.ch/}, 2007.
\newblock Accessed: 2026-11-16.

\bibitem[Reich et~al.(2024)Reich, Debnath, Patel, and
  Chakradhar]{reich2024differentiable}
Christoph Reich, Biplob Debnath, Deep Patel, and Srimat Chakradhar.
\newblock Differentiable {JPEG}: The devil is in the details.
\newblock In \emph{WACV}, 2024.

\bibitem[Ren et~al.(2025)Ren, Jiang, Yang, Li, and Liu]{ispdiffuser}
Yang Ren, Hai Jiang, Menglong Yang, Wei Li, and Shuaicheng Liu.
\newblock {ISPDiffuser}: Learning raw-to-s{RGB} mappings with texture-aware
  diffusion models and histogram-guided color consistency.
\newblock In \emph{AAAI}, 2025.

\bibitem[Riechert(2026)]{rawpy}
Maik Riechert.
\newblock rawpy.
\newblock \url{https://github.com/letmaik/rawpy}, 2026.
\newblock Accessed: 2026-11-16.

\bibitem[R{\"u}ckert et~al.(2022)R{\"u}ckert, Franke, and
  Stamminger]{ruckert2022adop}
Darius R{\"u}ckert, Linus Franke, and Marc Stamminger.
\newblock {ADOP}: Approximate differentiable one-pixel point rendering.
\newblock \emph{ACM TOG}, 2022.

\bibitem[Sajjadi et~al.(2017)Sajjadi, Scholkopf, and
  Hirsch]{sajjadi2017enhancenet}
Mehdi S.~M. Sajjadi, Bernhard Scholkopf, and Michael Hirsch.
\newblock Enhance{N}et: Single image super-resolution through automated texture
  synthesis.
\newblock In \emph{ICCV}, 2017.

\bibitem[Seo et~al.(2023)Seo, Punnappurath, Zhao, Abdelhamed, Tedla, Park,
  Choe, and Brown]{Seo_2023_ICCV}
Donghwan Seo, Abhijith Punnappurath, Luxi Zhao, Abdelrahman Abdelhamed,
  Sai~Kiran Tedla, Sanguk Park, Jihwan Choe, and Michael~S. Brown.
\newblock Graphics2{RAW}: Mapping computer graphics images to sensor raw
  images.
\newblock In \emph{ICCV}, 2023.

\bibitem[Syu et~al.(2018)Syu, Chen, and Chuang]{syu2018learning}
Nai-Sheng Syu, Yu-Sheng Chen, and Yung-Yu Chuang.
\newblock Learning deep convolutional networks for demosaicing.
\newblock \emph{arXiv preprint arXiv:1802.03769}, 2018.

\bibitem[Tedla et~al.(2023)Tedla, Yang, and Brown]{tedla2023examining}
SaiKiran Tedla, Beixuan Yang, and Michael~S Brown.
\newblock Examining autoexposure for challenging scenes.
\newblock In \emph{ICCV}, 2023.

\bibitem[Tedla et~al.(2025{\natexlab{a}})Tedla, Lee, Yang, Afifi, and
  Brown]{tedla2025multispectral}
SaiKiran Tedla, Junyong Lee, Beixuan Yang, Mahmoud Afifi, and Michael~S Brown.
\newblock Multispectral demosaicing via dual cameras.
\newblock In \emph{ICCV}, 2025{\natexlab{a}}.

\bibitem[Tedla et~al.(2025{\natexlab{b}})Tedla, Punnappurath, Zhao, and
  Brown]{tedla2025examining}
SaiKiran Tedla, Abhijith Punnappurath, Luxi Zhao, and Michael~S Brown.
\newblock Examining joint demosaicing and denoising for single-, quad-, and
  nona-bayer patterns.
\newblock In \emph{ICCP}, 2025{\natexlab{b}}.

\bibitem[Tedla et~al.(2025{\natexlab{c}})Tedla, Zhang, Zhang, and
  Xin]{Tedla2025Refocus}
SaiKiran Tedla, Zhoutong Zhang, Xuaner Zhang, and Shumian Xin.
\newblock Learning to refocus with video diffusion models.
\newblock In \emph{SIGGRAPH Asia}, 2025{\natexlab{c}}.

\bibitem[Tedla et~al.(2026)Tedla, Little, Karaimer, and
  Brown]{tedla2026planckianlocususing2d}
SaiKiran Tedla, Joshua Little, Hakki~C. Karaimer, and Michael~S. Brown.
\newblock Off the planckian locus: Using 2{D} chromaticity to improve in-camera
  color.
\newblock In \emph{ECCV}, 2026.

\bibitem[{The darktable team}(2026)]{darktable}
{The darktable team}.
\newblock darktable, 2026.
\newblock Version 5.6.2, Accessed: 2026-11-16.

\bibitem[{The RawTherapee Team}(2026)]{rawtherapee}
{The RawTherapee Team}.
\newblock Raw{T}herapee, 2026.
\newblock Version 5.13, Accessed: 2026-11-16.

\bibitem[Tseng et~al.(2019)Tseng, Yu, Yang, Mannan, Arnaud, Nowrouzezahrai,
  Lalonde, and Heide]{tseng2019hyperparameter}
Ethan Tseng, Felix Yu, Yuting Yang, Fahim Mannan, Karl~ST. Arnaud, Derek
  Nowrouzezahrai, Jean-Fran{\c c}ois Lalonde, and Felix Heide.
\newblock Hyperparameter optimization in black-box image processing using
  differentiable proxies.
\newblock \emph{ACM TOG}, 2019.

\bibitem[Tseng et~al.(2022)Tseng, Zhang, Jebe, Zhang, Xia, Fan, Heide, and
  Chen]{neural_photo_finishing}
Ethan Tseng, Yuxuan Zhang, Lars Jebe, Xuaner Zhang, Zhihao Xia, Yifei Fan,
  Felix Heide, and Jiawen Chen.
\newblock Neural photo-finishing.
\newblock \emph{ACM TOG}, 2022.

\bibitem[Wang et~al.(2018)Wang, Yu, Wu, Gu, Liu, Dong, Qiao, and
  Loy]{Wang_2018_ECCV_Workshops}
Xintao Wang, Ke Yu, Shixiang Wu, Jinjin Gu, Yihao Liu, Chao Dong, Yu Qiao, and
  Chen~Change Loy.
\newblock {ESRGAN}: Enhanced super-resolution generative adversarial networks.
\newblock In \emph{ECCVW}, 2018.

\bibitem[Wang et~al.(2020)Wang, Huang, Xu, Liu, Liu, and Wang]{wang2020}
Yuzhi Wang, Haibin Huang, Qin Xu, Jiaming Liu, Yiqun Liu, and Jue Wang.
\newblock Practical deep raw image denoising on mobile devices.
\newblock In \emph{ECCV}, 2020.

\bibitem[Xing et~al.(2021)Xing, Qian, and Chen]{invertible}
Yazhou Xing, Zian Qian, and Qifeng Chen.
\newblock Invertible image signal processing.
\newblock In \emph{CVPR}, 2021.

\bibitem[Xu et~al.(2022)Xu, Ma, Sun, and Yang]{super_res_example}
Xiangyu Xu, Yongrui Ma, Wenxiu Sun, and Ming-Hsuan Yang.
\newblock Exploiting raw images for real-scene super-resolution.
\newblock \emph{IEEE TPAMI}, 2022.

\bibitem[Yu et~al.(2021)Yu, Li, Peng, Loy, and Gu]{reconfigisp}
Ke Yu, Zexian Li, Yue Peng, Chen~Change Loy, and Jinwei Gu.
\newblock {R}econfig{ISP}: Reconfigurable camera image processing pipeline.
\newblock In \emph{ICCV}, 2021.

\bibitem[Zamir et~al.(2020)Zamir, Arora, Khan, Hayat, Khan, Yang, and
  Shao]{cycleisp}
Syed~Waqas Zamir, Aditya Arora, Salman Khan, Munawar Hayat, Fahad~Shahbaz Khan,
  Ming-Hsuan Yang, and Ling Shao.
\newblock Cycle{ISP}: Real image restoration via improved data synthesis.
\newblock In \emph{CVPR}, 2020.

\bibitem[Zamir et~al.(2022)Zamir, Arora, Khan, Hayat, Khan, and
  Yang]{restormer}
Syed~Waqas Zamir, Aditya Arora, Salman Khan, Munawar Hayat, Fahad~Shahbaz Khan,
  and Ming-Hsuan Yang.
\newblock Restormer: Efficient transformer for high-resolution image
  restoration.
\newblock In \emph{CVPR}, 2022.

\bibitem[Zhang et~al.(2017{\natexlab{a}})Zhang, Zuo, Chen, Meng, and
  Zhang]{zhang2017beyond}
Kai Zhang, Wangmeng Zuo, Yunjin Chen, Deyu Meng, and Lei Zhang.
\newblock Beyond a {Gaussian} denoiser: Residual learning of deep {CNN} for
  image denoising.
\newblock \emph{IEEE TIP}, 2017{\natexlab{a}}.

\bibitem[Zhang et~al.(2017{\natexlab{b}})Zhang, Zuo, Gu, and
  Zhang]{zhang2017learning}
Kai Zhang, Wangmeng Zuo, Shuhang Gu, and Lei Zhang.
\newblock Learning deep {CNN} denoiser prior for image restoration.
\newblock In \emph{CVPR}, 2017{\natexlab{b}}.

\bibitem[Zhang et~al.(2018)Zhang, Isola, Efros, Shechtman, and Wang]{lpips}
Richard Zhang, Phillip Isola, Alexei~A. Efros, Eli Shechtman, and Oliver Wang.
\newblock The unreasonable effectiveness of deep features as a perceptual
  metric.
\newblock In \emph{CVPR}, 2018.

\bibitem[Zhang et~al.(2021)Zhang, Wang, Liu, Wang, Zhang, and Zuo]{lite-isp}
Zhilu Zhang, Haolin Wang, Ming Liu, Ruohao Wang, Jiawei Zhang, and Wangmeng
  Zuo.
\newblock Learning {RAW}-to-s{RGB} mappings with inaccurately aligned
  supervision.
\newblock In \emph{ICCV}, 2021.

\end{thebibliography}
}

\clearpage
\renewcommand{\thesection}{S\arabic{section}}
\renewcommand{\thefigure}{S\arabic{figure}}
\renewcommand{\thetable}{S\arabic{table}}
\renewcommand{\theequation}{S\arabic{equation}}

\renewcommand{\theHsection}{S\arabic{section}}
\renewcommand{\theHsubsection}{S\arabic{section}.\arabic{subsection}}
\renewcommand{\theHsubsubsection}{S\arabic{section}.\arabic{subsection}.\arabic{subsubsection}}
\renewcommand{\theHfigure}{S\arabic{figure}}
\renewcommand{\theHtable}{S\arabic{table}}
\renewcommand{\theHequation}{S\arabic{equation}}

\setcounter{section}{0}
\setcounter{figure}{0}
\setcounter{table}{0}

\maketitlesupplementary

This document provides additional implementation details, methods, experiments, and results.
\cref{sec:supp-supplemental-webpage} describes the project webpage and code, \cref{sec:supp-modisp-implementation-details} details the implementation of \methodname{} and per-stage agreement with the DNG SDK~\cite{dng_sdk}, and \cref{sec:supp-evaluating-isps} covers the baselines, compliance tests, and throughput measurements.
\cref{sec:supp-display-referred-loss,sec:supp-neural-isps,sec:supp-data-augmentation} give the setup and full results for the three applications of the main paper.

\section{Project Webpage and Code}
\label{sec:supp-supplemental-webpage}

\subsection{Webpage Demo}
\label{sec:supp-supplemental-webpage-website}

We encourage readers to interact with \methodname{} using our online demo at \url{https://modisp.github.io/}, which lets users load their own DNG images or the provided examples, inspect intermediate stage outputs, adjust metadata parameters, and edit the pipeline. For the provided examples, the webpage also compares \methodname{} with the DNG SDK~\cite{dng_sdk}, RawPy~\cite{rawpy}, and Darktable~\cite{darktable}.

\subsection{\methodname{} Code}
\label{sec:supp-modisp-package}

The \methodname{} code and installation instructions are available at \url{https://github.com/KaranpreetRaja/modisp}. The package can be installed with \texttt{pip install modisp}, and we refer readers to the repository README for setup and usage details.

\section{Implementation of \methodname{}}
\label{sec:supp-modisp-implementation-details}

This section elaborates on how \methodname{} implements the properties and capabilities in Main.~\cref{sec:method-implementation}, and details each stage of Main.~\cref{sec:method-pipeline}.
We first describe how we extract stage outputs from the DNG SDK (\cref{sec:supp_extracting_dng_sdk_intermediaries}) and how we measure the agreement between \methodname{} and the DNG SDK, both for the final rendering and after each stage (\cref{sec:supp-modisp-per-stage-agreement}).
Next, we describe every pipeline stage (\cref{sec:supp-detailed-pipeline-architecture}) and the supplemental stages (\cref{sec:supp-supplemental-stages}).
Finally, we explain \methodname{}'s modular interface (\cref{sec:supp-modular-interface}), its support for mixed-camera batches (\cref{sec:supp-modisp-mixed-camera-batches}) and patch-based processing (\cref{sec:supp-patch-based-processing}), and a soft-differentiable mode (\cref{sec:supp-modisp-diff-render-modes}).

\subsection{Extracting Stage Outputs from DNG SDK}
\label{sec:supp_extracting_dng_sdk_intermediaries}
The DNG SDK~\cite{dng_sdk} contains a DNG-compliant reference ISP for rendering DNG files. We use the DNG SDK to render DNGs and extract intermediate outputs to guide and validate our implementation of \methodname{}. However, obtaining these intermediate outputs is not trivial.

For most stages, the DNG SDK splits the image into tiles and processes each tile independently across parallel threads, so that no full-frame intermediate image is formed for those stages. To obtain these intermediates, we wrap the SDK with a custom overhead process that intercepts each intermediate tile and reassembles them into a full image per stage.

\subsection{Measuring Agreement with DNG SDK}
\label{sec:supp-modisp-per-stage-agreement}

The DNG-compliance tests (Main.~\cref{sec:dng_spec_compliance}) are not exhaustive, since they cover only part of the requirements that a DNG-compliant ISP must satisfy. We therefore further verify \methodname{} against the DNG SDK, Adobe's reference implementation, on the \numaccuracydngs{} DNGs of Main.~\cref{sec:dng_spec_compliance}, each from a different camera.
The 16-bit PSNR compared to the DNG SDK has a mean of 112.4\,dB, a median of 111.9\,dB, and a minimum of \modispminpsnr{}\,dB. %

\noindent\textbf{Per-stage agreement.}
We additionally confirm each stage of \methodname{} matches our extracted outputs from the DNG SDK. We find that for every stage, \methodname{} is either bit-identical to the DNG SDK or agrees to at least 100.8\,dB (\cref{tab:supp-per-stage-agreement}).

\begin{table}[t]
\centering
\caption{We measure the per-stage agreement between \methodname{} and the DNG SDK~\cite{dng_sdk} across \numaccuracydngs{} DNGs from different cameras. Each stage of \methodname{} runs on the SDK output of the preceding stage, so errors cannot accumulate, and the minimum PSNR reported is measured against the DNG SDK output for that isolated stage. \emph{Identical} means that no value differs on any DNG.}
\label{tab:supp-per-stage-agreement}
\setlength{\tabcolsep}{2.5pt}
\begin{tabular*}{\linewidth}{@{\extracolsep{\fill}}cl r@{}}
\toprule
stage & name & min PSNR (dB) $\uparrow$ \\
\midrule
1    & Pre-linearization operations  & identical \\
2    & Linearization                 & 100.8 \\
3    & Post-linearization operations & identical \\
4    & Demosaicing                   & identical \\
5    & Post-demosaic ops             & 161.9 \\
6    & Default crop                  & 169.3 \\
7--8 & White balance to ProPhoto$^{\dagger}$ & 119.6 \\
9    & Hue-sat map                   & 149.6 \\
10   & Profile gain table map        & 164.0 \\
11   & Exposure curve                & 147.1 \\
12   & Profile LUT                   & 140.0 \\
13   & Tone mapping                  & 147.8 \\
14   & RGB tables                    & 159.8 \\
15   & Color space transform         & 147.9 \\
16   & Gamma                         & 108.9 \\
17   & Orientation                   & 122.3 \\
\bottomrule
\end{tabular*}
\par\smallskip\raggedright\footnotesize
$^{\dagger}$ The DNG SDK combines the camera-to-XYZ and XYZ-to-ProPhoto transformations into a single matrix rather than forming an intermediate XYZ image, so stages 7 and 8 are evaluated together.
\end{table}

\subsection{Pipeline Stages}
\label{sec:supp-detailed-pipeline-architecture}
This subsection describes each of the 17 stages of Main.~\cref{sec:method-pipeline} and the metadata that each stage reads.

\begin{enumerate}[wide=0pt, label=\textbf{\arabic*)}, itemsep=0.3em, topsep=0.3em, parsep=0pt]
\item \textbf{Pre-Linearization Operations.}
A DNG file can store corrections as parameterized operations, which the DNG specification calls opcodes~\cite{dng_spec}.
The file holds three lists of operations, which correspond to opcodes that must be applied at stages 1, 3, and 5, respectively.
This stage applies the pre-linearization operations to the raw values as stored in the file, before linearization.
A common operation done at this stage is dead pixel correction.

\item \textbf{Linearization.}
This stage applies a linearization table which corrects for non-linear regions in the sensor response and is the identity when the file has no table. Additionally, it normalizes the values between $[0,1]$ by applying the black and white level.

\item \textbf{Post-Linearization Operations.}
Similar to stage 1, this stage applies a list of specified operations to the linear mosaic~\cite{dng_spec}. A common operation done at this stage is lens shading correction with a gain map.

\item \textbf{Demosaicing.}
This stage reconstructs one value per color channel at every pixel by interpolating the missing values of the mosaic.
Users can select bilinear interpolation (used in this paper to match the DNG SDK~\cite{dng_sdk}) or adaptive homogeneity-directed (AHD) demosaicing~\cite{ahd_demosaicing} (the default in the released library).

\item \textbf{Post-Demosaicing Operations.}
This stage applies the post-demosaicing operations of the file to the demosaiced image~\cite{dng_spec}. A common operation performed at this stage is lens distortion correction.

\item \textbf{Default Crop.}
Raw images often store extra pixels around the edges of the final image. This stage crops the image to the output size specified by the DNG metadata.

\item \textbf{White Balance and Color Correction.}
This stage white-balances camera RGB values and transforms the result to CIE XYZ with a D50 white point~\cite{dng_spec}. First, the stage clips each camera channel to the scene white point so that saturated highlights remain neutral.
The stage then applies a $3\times3$ camera-to-XYZ matrix computed according to the DNG specification from the metadata present in the file, such as the as-shot white balance, analog balance, the camera calibration, and the color or forward matrices for each calibration illuminant (see DNG specification~\cite{dng_spec}).

\item \textbf{XYZ to ProPhoto RGB.}
This stage converts CIE~XYZ (D50) to linear ProPhoto RGB, the pipeline's working color space, with a fixed $3\times3$ matrix.

\item \textbf{Hue-Saturation Map.}
This stage applies the profile hue-saturation LUT in HSV space. DNGs often store two LUTs, one for each calibration illuminant, which before processing are interpolated using the color temperature of the white balance. The table stores a hue shift in degrees, a saturation scale, and a value scale at each entry of the LUT.
The stage reads the table with trilinear interpolation.
The hue shift is added to the hue, the saturation is multiplied by the saturation scale and clipped to $[0,1]$, and the value is multiplied by the value scale and clipped to $[0,1]$.
After applying the LUT, the pixel values are converted back to ProPhoto RGB and clipped to $[0,1]$

\item \textbf{Profile Gain Table Map.}
This stage applies a spatially varying gain map defined via a spatially varying LUT (gain table in the DNG specification~\cite{dng_spec}).
The LUT is indexed by spatial position of each pixel as well as the weighted sum of the color channels, and results in a per-pixel gain value that is applied to all three color channels.

\item \textbf{Exposure Curve.}
This stage applies exposure compensation defined by the DNG specification~\cite{dng_spec}.
The total exposure $e$ (in stops) is the baseline exposure plus an optional user exposure offset (0 by default).
The stage maps each pixel through a piecewise curve with a quadratic toe near the black point $x_b$ and a linear gain up to the white point $x_w=2^{-\max(0,e)}$.

\item \textbf{Profile LUT.}
This stage applies the profile LUT, a single three-dimensional table in HSV space that sets the default camera look~\cite{dng_spec}. The profile LUT is applied through the same trilinear HSV lookup described in stage 9.

\item \textbf{Tone Mapping.}
This stage applies the tone curve of the camera profile, defined by control points $(\text{input}, \text{output})$ with values in $[0,1]$. The stage fits a cubic spline through these points and samples a 1D LUT, falling back to the default LUT of the DNG SDK when no valid curve is present.

\item \textbf{RGB Tables.}
This stage applies 3D color LUTs weighted by semantic masks (e.g., sky or skin regions)~\cite{dng_spec}.
A DNG file can store up to 20 of these LUTs, each with metadata specifying a mask, color primaries, and a transfer encoding.
For each table, the stage converts pixels into the table's primaries, clips to $[0,1]$, applies the transfer encoding, samples the LUT with tetrahedral interpolation, and converts the result back to linear ProPhoto RGB by inverting the encoding and primaries. Finally, the stage combines the per-table results via mask-weighted blending.

\item \textbf{Color Space Transform.}
This stage maps the linear ProPhoto RGB values to the target RGB color space (sRGB by default, Display P3, or ProPhoto RGB) via a fixed $3\times3$ matrix and clips to $[0,1]$.
If the user selects CIELAB as the output space, the stage instead converts the image to CIE XYZ (D50) and applies the standard nonlinear transform.

\item \textbf{Gamma Correction.}
This stage applies the non-linear encoding of the output color space to each channel.

\item \textbf{Orientation Correction.}
This stage rotates and flips the image according to the stored EXIF orientation tag so that the image appears upright~\cite{dng_spec}.

\end{enumerate}

\subsection{Additional Stages}
\label{sec:supp-supplemental-stages}

In addition to the 17 standard stages, \methodname{} provides additional stages that users can insert into a pipeline (\cref{sec:supp-modular-interface}).

\begin{enumerate}[wide=0pt, label=\textbf{\arabic*)}, itemsep=0.6em, topsep=0.4em, parsep=0pt]

\item \textbf{Bilateral Denoising.}
Applies an edge-preserving bilateral filter~\cite{paris2007gentle} with spatial and range standard deviations ($\sigma_s, \sigma_r$).
This stage is intended to be used on linear camera RGB at any stage after demosaicing (stage~4).

\item \textbf{Gaussian Blur.}
Convolves every channel with a separable Gaussian with a standard deviation $\sigma$. This stage uses reflected borders.

\item \textbf{Unsharp-Mask Sharpening.}
This stage adds the high-frequency detail of the image back to the image by applying a high-pass luminance (or per-channel) filter. An optional sigmoid gate suppresses sharpening of small details while keeping the stage smooth.

\item \textbf{Highlight Recovery.}
This stage smoothly compresses bright ProPhoto luminance above a threshold instead of hard clipping, and scales all three channels equally to preserve hue and saturation. This stage is designed to be placed before the tone curve, with user-defined threshold and blending strength parameters.

\item \textbf{Local Contrast.}
This stage adjusts mid-scale contrast (clarity) on linear or tone-mapped ProPhoto RGB by scaling all channels using high-pass log luminance ($\sigma=20$ pixels by default).

\item \textbf{Saturation.}
This stage scales the color difference from ProPhoto luminance by a factor $s$ in linear ProPhoto RGB while keeping luminance fixed.

\item \textbf{Vibrance.}
This stage boosts saturation in linear ProPhoto RGB while weighting muted colors more strongly than already vivid ones, limiting oversaturation and clipping.

\end{enumerate}

\emph{We plan to add more stages in the future and will also update the repository with community-contributed stages.}

\subsection{Modular Interface}
\label{sec:supp-modular-interface}
\methodname{} provides modularity at the level of individual processing stages, custom processing pipelines, and metadata configurations. Here, we define the programmatic definitions used within our library.

\noindent\textbf{Stages.}
\methodname{} defines each stage as an atomic processing step that maps an input image tensor with optional metadata to an output image tensor.
Beyond this uniform interface, \methodname{} allows both classical and neural stages to be used within the pipeline. A stage can declare properties such as input and output color spaces, how far the stage reads around each pixel, whether the stage is pointwise, and the metadata fields that the stage requires.

\noindent\textbf{Pipelines.}
A pipeline is an ordered, named container of stages supporting insertion, removal, replacement, slicing by name or index, and concatenation.
Pipelines inspect neighboring stages and issue warnings when the provided stages are not compatible.

\noindent\textbf{Metadata.}
Users can override metadata fields globally for the whole pipeline or attach stage-specific overrides, and custom stages can introduce custom metadata fields. Metadata fields can be configured to be constants or optimizable parameters that can be learned.

\subsection{Mixed-Camera Batches}
\label{sec:supp-modisp-mixed-camera-batches}
Raw images from different cameras differ in size, the layout of the color filter array (CFA), the number of color planes, and the length of metadata fields.
However, batched operations require every image and every metadata field to have one shape, so we adapt \methodname{} to handle mixed-camera batches by padding the pixels and the metadata to common shapes. This allows rendering the whole batch in one forward pass.

\subsection{Patch-Based Processing}
\label{sec:supp-patch-based-processing}
Many workflows that process raw images, such as training restoration networks and neural ISPs, operate on image patches rather than full frames. We design \methodname{} for fast patch-based processing while ensuring that every rendered patch matches the corresponding region of the full-frame rendering.
This equivalence is non-trivial for two reasons.
Stages that read neighboring pixels (such as demosaicing) require pixels outside the patch boundary, while spatially varying stages (such as gain maps and CFA phase) depend on the global position of each pixel in the full image.
We handle both of these cases by appropriately padding the input and output regions, along with recomputing the metadata from the position in a spatially-aware manner.

\noindent\textbf{Speed and memory.} \cref{tab:supp-patch-benchmark} compares the time and peak GPU memory of patch rendering with full-frame rendering. Rendering one patch per call is 13.9 to 18.9 times faster than rendering the full frame and uses 3.2 to 6.7 times less peak memory. Rendering 16 patches in one batch spreads the overhead cost of each call across the batch, so the time per patch falls to 2.1 to 14.4\,ms, which is 21 to 141 times faster than rendering a full frame.

\begin{table}[t]
\centering
\small
\caption{Runtime and peak GPU memory of patch rendering compared with full-frame rendering of a Nikon D750 DNG ($6016\times4016$ output) on one Quadro RTX 6000 GPU (forward pass only, raw image already on the GPU). With one patch per call, time levels off near 16\,ms because of the fixed cost of each call. For batch size 16, all 16 patches are drawn from the same raw image, time is reported per patch (batch total divided by 16), and peak memory is for the whole batch. Patch renderings match the corresponding crops of the full-frame rendering.}
\label{tab:supp-patch-benchmark}
\setlength{\tabcolsep}{3pt}
\begin{tabular*}{\columnwidth}{@{\extracolsep{\fill}}l cc cc@{}}
\toprule
& \multicolumn{2}{c}{time (ms)$^\downarrow$} & \multicolumn{2}{c}{peak memory (MB)$^\downarrow$} \\
\cmidrule(lr){2-3} \cmidrule(lr){4-5}
crop size & batch 1 & batch 16 & batch 1 & batch 16 \\
\midrule
Full frame         & 302.5 & -- & 2568 & -- \\
\midrule
$1024 \times 1024$ & 21.8 & 14.4 & 807 & 1967 \\
$512 \times 512$   & 16.4 & 4.8  & 490 & 1304 \\
$256 \times 256$   & 16.8 & 2.5  & 405 & 811 \\
$128 \times 128$   & 16.0 & 2.1  & 385 & 491 \\
\bottomrule
\end{tabular*}
\end{table}

\subsection{Soft-Differentiable Mode}
\label{sec:supp-modisp-diff-render-modes}

By default, \methodname{} uses hard clipping in stages such as linearization and color space conversion, so clipped pixels receive zero gradient. Flat segments of the tone curve and the zero-clamped dark region of the exposure curve also produce zero gradients.
We provide a soft-clipping alternative inspired by leaky clamping~\cite{ruckert2022adop, reich2024differentiable} that replaces hard clips with a strictly increasing function and assigns a small positive slope $\varepsilon$ to flat curve regions.

Let $x$ be the input pixel value for a single channel and $[\ell,h]$ the target output range of the step, which is $[0,1]$ for most stages.
The soft clip is a three-part piecewise function with two parameters, the softness $s\in(0,1]$ (default 1), which sets the knee width $w=0.005\,s\,(h-\ell)$ and the knee start $b=h-w$, and the tail slope $\varepsilon$ (default $10^{-2}$).
The soft-clipped output $S(x)$ is given by
\begin{equation}
S(x) =
\begin{cases}
\ell+\varepsilon\,(x-\ell) & x<\ell,\\
x & \ell\le x\le b,\\
b+\varepsilon d+(1-\varepsilon)\,\phi_{w}(d) & x>b,
\end{cases}
\label{eq:supp-soft-clip}
\end{equation}
where $d=x-b$ is the distance past the knee start $b$, and $\phi_w(d)$ is a smooth knee curve that maps $d>0$ into $(0,w)$,
\begin{equation}
\phi_w(d) = \frac{d}{\bigl(1+(d/w)^{1.2}\bigr)^{1/1.2}}.
\label{eq:supp-soft-knee}
\end{equation}

Values in $[\ell,b]$ are unchanged, so most pixels render as in the default hard-clipping behavior, while values outside $[\ell,b]$ keep a slope of at least $\varepsilon$, so even heavily clipped pixels receive gradients. Setting $s=0$ switches back to hard clipping, which gives the default rendering exactly.

\begin{table*}[p]
\centering
\footnotesize
\setlength{\tabcolsep}{2pt}
\renewcommand{\arraystretch}{0.88}
\caption{Result of every DNG-compliance test for every ISP, one row per test. \checkmark{} marks a pass and $\times$ marks a fail. Rows are grouped into the 31 reading, 23 metadata, and 7 equivalence tests of \cref{sec:supp-dng-compliance-tests}. We report the pass rate (\%) per category for each ISP.}
\label{tab:supp-dng-items-full}
\begin{tabular*}{\textwidth}{@{\extracolsep{\fill}}l ccccccccc@{}}
\toprule
check & DNG SDK & RawPy & SCP & Darktable & DualDn & MNISP & ParamISP & NPF & \methodname{} \\
\midrule
\multicolumn{10}{l}{\textbf{Reading tests}} \\
Big-endian byte order & \checkmark & \checkmark & \checkmark & \checkmark & \checkmark & \checkmark & \checkmark & \checkmark & \checkmark \\
Uncompressed instead of lossless JPEG & \checkmark & \checkmark & \checkmark & \checkmark & \checkmark & \checkmark & $\times$ & $\times$ & \checkmark \\
BigTIFF container & \checkmark & $\times$ & $\times$ & $\times$ & $\times$ & $\times$ & $\times$ & $\times$ & \checkmark \\
Alternative tag types & \checkmark & \checkmark & \checkmark & \checkmark & \checkmark & \checkmark & \checkmark & \checkmark & \checkmark \\
Strips rewritten as tiles & \checkmark & \checkmark & \checkmark & \checkmark & \checkmark & \checkmark & $\times$ & $\times$ & \checkmark \\
Raw image in IFD 0 $\leftrightarrow$ SubIFD & \checkmark & \checkmark & \checkmark & \checkmark & \checkmark & \checkmark & \checkmark & \checkmark & \checkmark \\
Lossless JPEG XL & \checkmark & $\times$ & $\times$ & $\times$ & $\times$ & $\times$ & $\times$ & $\times$ & \checkmark \\
Baseline lossless-JPEG Bayer & \checkmark & \checkmark & \checkmark & $\times$ & \checkmark & \checkmark & \checkmark & $\times$ & \checkmark \\
Big-endian file & \checkmark & \checkmark & $\times$ & $\times$ & $\times$ & \checkmark & $\times$ & $\times$ & \checkmark \\
Uncompressed 16-bit CFA & \checkmark & \checkmark & \checkmark & \checkmark & \checkmark & \checkmark & $\times$ & \checkmark & \checkmark \\
Packed 10/12/14-bit CFA & \checkmark & \checkmark & $\times$ & \checkmark & \checkmark & \checkmark & $\times$ & \checkmark & \checkmark \\
LinearizationTable & \checkmark & \checkmark & $\times$ & \checkmark & $\times$ & \checkmark & $\times$ & $\times$ & \checkmark \\
BlackLevelDeltaH/V & \checkmark & \checkmark & $\times$ & \checkmark & \checkmark & $\times$ & \checkmark & \checkmark & \checkmark \\
Two-sample CFA (dual pixel) & \checkmark & \checkmark & \checkmark & $\times$ & \checkmark & \checkmark & \checkmark & $\times$ & \checkmark \\
X-Trans 6$\times$6 CFA & \checkmark & \checkmark & $\times$ & \checkmark & \checkmark & $\times$ & $\times$ & $\times$ & \checkmark \\
SuperCCD layout & \checkmark & \checkmark & $\times$ & $\times$ & \checkmark & $\times$ & $\times$ & $\times$ & \checkmark \\
Four-colour CFA & \checkmark & \checkmark & $\times$ & $\times$ & \checkmark & $\times$ & $\times$ & $\times$ & \checkmark \\
LinearRaw (demosaiced) & \checkmark & $\times$ & $\times$ & \checkmark & $\times$ & $\times$ & $\times$ & $\times$ & \checkmark \\
Lossy-JPEG raw data & \checkmark & \checkmark & $\times$ & \checkmark & $\times$ & \checkmark & $\times$ & $\times$ & \checkmark \\
Floating-point raw data & \checkmark & \checkmark & $\times$ & \checkmark & \checkmark & \checkmark & $\times$ & $\times$ & \checkmark \\
JPEG XL raw data & \checkmark & $\times$ & $\times$ & $\times$ & $\times$ & $\times$ & $\times$ & $\times$ & \checkmark \\
Monochrome sensor & \checkmark & \checkmark & $\times$ & \checkmark & $\times$ & $\times$ & $\times$ & $\times$ & \checkmark \\
AsShotWhiteXY only & \checkmark & \checkmark & $\times$ & \checkmark & $\times$ & \checkmark & $\times$ & $\times$ & \checkmark \\
No as-shot white balance & \checkmark & \checkmark & \checkmark & \checkmark & \checkmark & \checkmark & $\times$ & $\times$ & \checkmark \\
Three calibrations & \checkmark & \checkmark & \checkmark & \checkmark & \checkmark & \checkmark & $\times$ & $\times$ & \checkmark \\
Raw image in IFD 0 & \checkmark & \checkmark & $\times$ & $\times$ & $\times$ & $\times$ & $\times$ & $\times$ & \checkmark \\
Strip-organised raw data & \checkmark & \checkmark & $\times$ & \checkmark & $\times$ & $\times$ & $\times$ & $\times$ & \checkmark \\
Non-RGGB 2$\times$2 order & \checkmark & \checkmark & \checkmark & \checkmark & \checkmark & \checkmark & \checkmark & \checkmark & \checkmark \\
Orientation $\neq$ 1 & \checkmark & \checkmark & $\times$ & $\times$ & $\times$ & $\times$ & $\times$ & $\times$ & \checkmark \\
DefaultScale $\neq$ 1 & \checkmark & \checkmark & $\times$ & $\times$ & \checkmark & $\times$ & $\times$ & $\times$ & \checkmark \\
MaskedAreas & \checkmark & \checkmark & \checkmark & \checkmark & \checkmark & \checkmark & $\times$ & $\times$ & \checkmark \\
\cmidrule{1-10}
\emph{Pass rate (\%)} & \textbf{100} & 87 & 39 & 65 & 61 & 58 & 23 & 23 & \textbf{100} \\
\midrule
\multicolumn{10}{l}{\textbf{Metadata tests}} \\
WarpRectilinear & \checkmark & $\times$ & $\times$ & $\times$ & $\times$ & $\times$ & $\times$ & $\times$ & \checkmark \\
WarpFisheye & \checkmark & $\times$ & $\times$ & $\times$ & $\times$ & $\times$ & $\times$ & $\times$ & \checkmark \\
FixVignetteRadial & \checkmark & $\times$ & $\times$ & $\times$ & $\times$ & $\times$ & $\times$ & $\times$ & \checkmark \\
FixBadPixelsConstant & \checkmark & $\times$ & $\times$ & $\times$ & $\times$ & $\times$ & $\times$ & \checkmark & \checkmark \\
FixBadPixelsList & \checkmark & $\times$ & $\times$ & \checkmark & $\times$ & $\times$ & $\times$ & \checkmark & \checkmark \\
TrimBounds & \checkmark & $\times$ & $\times$ & \checkmark & $\times$ & $\times$ & $\times$ & $\times$ & \checkmark \\
MapTable & \checkmark & $\times$ & $\times$ & $\times$ & $\times$ & $\times$ & $\times$ & $\times$ & \checkmark \\
MapPolynomial & \checkmark & $\times$ & $\times$ & $\times$ & $\times$ & $\times$ & $\times$ & $\times$ & \checkmark \\
GainMap & \checkmark & $\times$ & \checkmark & $\times$ & $\times$ & $\times$ & $\times$ & $\times$ & \checkmark \\
DeltaPerRow & \checkmark & $\times$ & $\times$ & $\times$ & $\times$ & $\times$ & $\times$ & $\times$ & \checkmark \\
DeltaPerColumn & \checkmark & $\times$ & $\times$ & $\times$ & $\times$ & $\times$ & $\times$ & $\times$ & \checkmark \\
ScalePerRow & \checkmark & $\times$ & $\times$ & $\times$ & $\times$ & $\times$ & $\times$ & $\times$ & \checkmark \\
ScalePerColumn & \checkmark & $\times$ & $\times$ & $\times$ & $\times$ & $\times$ & $\times$ & $\times$ & \checkmark \\
WarpRectilinear2 & \checkmark & $\times$ & $\times$ & $\times$ & $\times$ & $\times$ & $\times$ & $\times$ & \checkmark \\
AsShotNeutral & \checkmark & \checkmark & \checkmark & \checkmark & \checkmark & \checkmark & \checkmark & \checkmark & \checkmark \\
ColorMatrix & \checkmark & \checkmark & \checkmark & \checkmark & $\times$ & \checkmark & \checkmark & \checkmark & \checkmark \\
ForwardMatrix & \checkmark & $\times$ & $\times$ & $\times$ & $\times$ & $\times$ & $\times$ & $\times$ & \checkmark \\
Calibrations 1 and 2 & \checkmark & $\times$ & $\times$ & $\times$ & $\times$ & $\times$ & $\times$ & $\times$ & \checkmark \\
Third calibration & \checkmark & $\times$ & $\times$ & $\times$ & $\times$ & $\times$ & $\times$ & $\times$ & \checkmark \\
Orientation & \checkmark & \checkmark & \checkmark & \checkmark & \checkmark & $\times$ & $\times$ & \checkmark & \checkmark \\
DefaultCrop & \checkmark & $\times$ & $\times$ & \checkmark & $\times$ & $\times$ & $\times$ & $\times$ & \checkmark \\
ActiveArea & \checkmark & \checkmark & \checkmark & \checkmark & \checkmark & \checkmark & \checkmark & $\times$ & \checkmark \\
DefaultScale & \checkmark & \checkmark & $\times$ & $\times$ & $\times$ & $\times$ & $\times$ & $\times$ & \checkmark \\
\cmidrule{1-10}
\emph{Pass rate (\%)} & \textbf{100} & 22 & 22 & 30 & 13 & 13 & 13 & 22 & \textbf{100} \\
\midrule
\multicolumn{10}{l}{\textbf{Equivalence tests}} \\
Little- vs big-endian & \checkmark & \checkmark & \checkmark & \checkmark & \checkmark & \checkmark & \checkmark & \checkmark & \checkmark \\
Uncompressed vs lossless JPEG & \checkmark & \checkmark & \checkmark & \checkmark & \checkmark & \checkmark & $\times$ & $\times$ & \checkmark \\
BlackLevel/WhiteLevel tag types & \checkmark & \checkmark & \checkmark & \checkmark & \checkmark & \checkmark & \checkmark & \checkmark & \checkmark \\
AsShotNeutral vs AsShotWhiteXY & \checkmark & $\times$ & $\times$ & $\times$ & $\times$ & $\times$ & \checkmark & $\times$ & \checkmark \\
BlackLevel vs BlackLevel + deltas & \checkmark & \checkmark & $\times$ & \checkmark & \checkmark & \checkmark & \checkmark & \checkmark & \checkmark \\
Calibration sets swapped & \checkmark & \checkmark & $\times$ & \checkmark & $\times$ & \checkmark & \checkmark & \checkmark & \checkmark \\
FixVignetteRadial vs sampled GainMap & \checkmark & $\times$ & $\times$ & $\times$ & $\times$ & $\times$ & $\times$ & $\times$ & \checkmark \\
\cmidrule{1-10}
\emph{Pass rate (\%)} & \textbf{100} & 71 & 43 & 71 & 57 & 71 & 71 & 57 & \textbf{100} \\
\bottomrule
\end{tabular*}
\end{table*}

\section{Evaluating ISPs}
\label{sec:supp-evaluating-isps}
This section gives additional details on how we evaluate the baseline ISPs and \methodname{}.
\cref{sec:supp-evaluation-baselines} describes the baselines, \cref{sec:supp-dng-compliance-tests} defines the DNG-compliance tests, \cref{sec:supp-throughput} details the throughput measurements, and \cref{sec:supp-baseline-observations} shows failures of the baselines in rendered images. The agreement of \methodname{} with the DNG SDK, for the final rendering and after each stage, is in \cref{sec:supp-modisp-per-stage-agreement}.

\begin{figure*}[t]
\centering
\includegraphics[width=\textwidth]{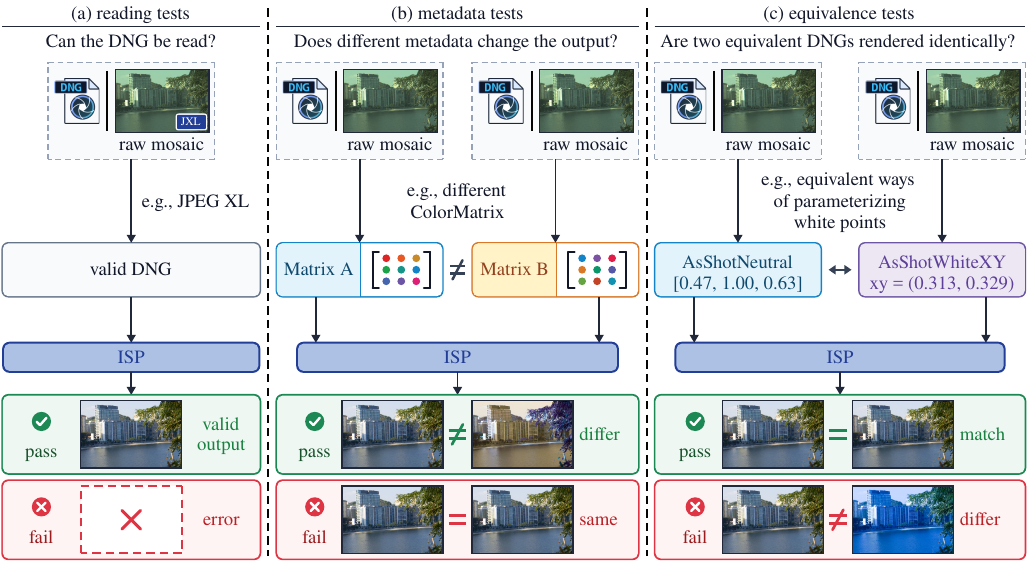}
\caption{The three categories of DNG-compliance tests. (a)~A reading test passes if the ISP returns a non-blank image without errors for every file of a given DNG format. (b)~A metadata test renders the same raw image with two different values of a metadata field, for example two different ColorMatrix values, and passes if the two renderings differ. (c)~An equivalence test renders two files that the DNG specification treats as equal, for example the same white point stored as AsShotNeutral or as AsShotWhiteXY, and passes if the two renderings match.}
\label{fig:supp-dng-compliance-overview}
\end{figure*}

\subsection{Baselines}
\label{sec:supp-evaluation-baselines}
We compare \methodname{} with four classical ISPs (the DNG SDK~\cite{dng_sdk}, RawPy~\cite{rawpy}, SCP~\cite{scp}, and Darktable~\cite{darktable}) and four neural ISPs (DualDn~\cite{dualdn}, MNISP~\cite{afifi2025modularneuralimagesignal}, ParamISP~\cite{paramisp}, and NPF~\cite{neural_photo_finishing}). Here we describe additional implementation details for each baseline.

\begin{enumerate}[wide=0pt, label=\textbf{\arabic*)}, itemsep=0.6em, topsep=0.4em, parsep=0pt]
\item \textbf{DNG SDK~\cite{dng_sdk}.}
This is Adobe's open-source reference implementation of the DNG specification~\cite{dng_spec}, and its command-line tool \texttt{dng\_validate} renders a DNG to a specification-compliant output.
The DNG SDK is the reference for both the agreement measurements and the compliance tests (Main.~\cref{sec:dng_spec_compliance}). We use version 1.7.1 (build 2768) without changes to Adobe's source code. Adobe provides build files only for macOS and Windows, so we wrote CMake build files to compile the DNG SDK on Linux in order to measure throughput on the same hardware as the other baseline methods.

\item \textbf{RawPy~\cite{rawpy}.}
RawPy is a Python library that wraps LibRaw~\cite{libraw}, a C++ library that decodes raw files of many formats and renders them to sRGB. We use RawPy 0.26.1 with LibRaw 0.22.0 and no source changes. In the compliance tests and the throughput measurement, we use the as-shot white balance of the DNG, turn off automatic white balance and automatic brightness, and write 8-bit sRGB images. Rawpy also dynamically adjusts the sensor saturation limit based on channel maximum values in the image; we disable this for the compliance tests.

\item \textbf{SCP~\cite{scp}.}
This Python and MATLAB camera pipeline was introduced to render the raw images of SIDD~\cite{sidd} to sRGB. Of the classical ISPs, SCP is the only one whose programming interface returns the color-corrected linear sRGB image as a pipeline stage, so we also use this image as an alternative input for neural ISPs (\cref{sec:supp-neural-isps-inputs}). We use the Python code at commit \texttt{26b4041}.
The released code throws an error on any DNG that lacks \texttt{GainMap} metadata, so we modify the code to skip the \texttt{GainMap} step on those files.
Main.~\cref{tab:isp-comparison} reports the failure rate of SCP with this fix (18.6\% across the \numaccuracydngs{} DNGs), whereas without the fix SCP fails on 78.3\% of the images.
We use this patched version of SCP for the compliance tests, the throughput measurements, and as a baseline color-corrected input for neural ISPs (\cref{sec:supp-neural-isps-inputs}).

\item \textbf{Darktable~\cite{darktable}.}
We run Darktable 5.6.2 (official release) through \texttt{darktable-cli} with the shipped defaults and no source changes. We pass no style, sidecar file, or custom preset, and start every call from a fresh configuration, so no edit history or user setting reaches the rendering. The compliance tests run on the CPU and write 16-bit sRGB images, and when measuring throughput, we enable OpenCL for GPU execution and write 8-bit images.

\item \textbf{DualDn~\cite{dualdn}.}
This is a simplified differentiable ISP utilized between a raw-domain and an sRGB-domain denoising network. It reads DNG files with RawPy~\cite{rawpy} and we run the released checkpoint and the code at commit \texttt{7ec5f6a} without retraining. We disable the optional Bilateral Guided Upsampling, which needs a full-size reference JPEG that a DNG does not always provide, set the noise conditioning to zero, and set the tone-mapping strength to 0.5 for every image. We keep rendering in default settings using $512\times512$ tiles with an 8-pixel overlap, and pad the image border by reflection so that every pixel is rendered.

\item \textbf{MNISP~\cite{afifi2025modularneuralimagesignal}.}
This neural ISP renders raw Bayer images to sRGB with three cascaded networks for denoising, photofinishing, and detail enhancement. MNISP reads raw files with RawPy~\cite{rawpy} and takes only the as-shot white balance and the color matrix from the metadata. We use the official code at commit \texttt{2d4a245}. For both the compliance tests and the throughput measurements, we use the released weights without retraining (the generic denoiser and the style-0 photofinishing and enhancement networks) and run the provided DNG inference script.

\item \textbf{ParamISP~\cite{paramisp}.}
This neural ISP maps a raw Bayer mosaic to an sRGB image and conditions its networks on capture parameters. We use the code at commit \texttt{0e4913f} and the released checkpoint fine-tuned for the Nikon D7000, which we apply to every camera, and we do not change the network code. The upstream code has no DNG reader, so we read each DNG with RawPy~\cite{rawpy} and ExifRead and pass the network the raw values normalized by the black and white levels, the as-shot white balance gains, the RawPy color matrix, and the exposure values from the EXIF tags. The DNG specification does not require these EXIF tags, and ParamISP returns a constant black image when they are missing (\cref{fig:supp-paramisp-black}). For the DNG compliance testing (\cref{sec:supp-dng-compliance-tests}), we fill each missing tag with a fixed value (24\,mm, f/10, 1/80\,s, and ISO~400).

\begin{figure*}[t]
\centering
\includegraphics[width=\textwidth]{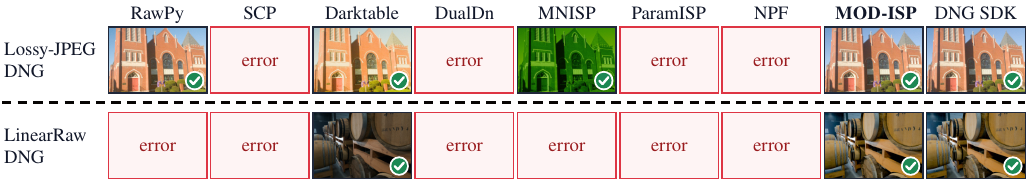}
\captionof{figure}{We show examples of reading tests for lossy-JPEG raw (top) and LinearRaw (bottom) formats. Red tiles mark runs that threw an error. \methodname{} and Darktable~\cite{darktable} pass both reading tests, while the other baselines shown do not.}
\label{fig:supp-read-tests}

\vspace{10pt}

\includegraphics[width=\textwidth]{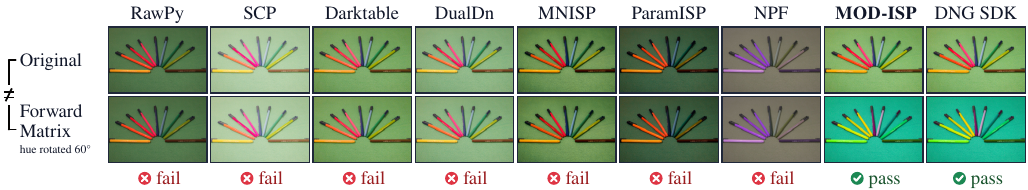}
\captionof{figure}{We show an example of a metadata test for ForwardMatrix, which maps white-balanced camera colors to CIE~XYZ when present. We leave the pixels unchanged and rotate the hue of the matrix by $60^\circ$ (bottom row), then compare the rendering with the original file (top row). \methodname{} and the DNG SDK~\cite{dng_sdk} follow the edited matrix and shift the colors, whereas every other baseline fails as their rendering does not change.}
\label{fig:supp-forward-matrix}

\end{figure*}

\item \textbf{NPF~\cite{neural_photo_finishing}.}
This method approximates an ISP with a sequence of neural proxies, each trained to reproduce one processing module. In the original paper, the proxies imitate Adobe Camera Raw~\cite{cameraraw}, and the authors could not release that code or the weights. Instead, the authors released code, named DarkProxies, that trains proxies of Darktable~\cite{darktable} modules, and we use it at commit \texttt{83615a2} with Darktable~5.6.2. Because the release includes no trained weights, we train the five proxies of the authors' pipeline (temperature, demosaic, exposure, input color, and color balance) on the 15 DNGs supplied with the code. Each proxy trains on 2,250 crops of $736\times736$ pixels rendered by Darktable at sampled slider settings, with the authors' training settings. At inference, Darktable decodes the DNG and supplies the input mosaic, as in the authors' protocol, and the proxies run in Darktable's module order with default sliders and the as-shot white balance. We render full images in $736\times736$ tiles with blended edges, and pad mosaics that are not in BGGR order, because the networks expect this order.

\end{enumerate}

\subsection{DNG Compliance Tests}
\label{sec:supp-dng-compliance-tests}

The main paper reports the pass rates of each baseline for the DNG-compliance tests (Main.~\cref{tab:dng-compliance}). This section defines the tests behind them, and \cref{tab:supp-dng-items-full} lists the result of every test for each ISP.

To measure how well each baseline ISP follows the DNG specification~\cite{dng_spec}, we treat every ISP as a black box. We pass in a DNG file and compare its sRGB output on the 8-bit scale. Each test compares renderings by the same ISP and never the renderings of two different ISPs, so differences in photofinishing style do not affect the result. We summarize the three test categories in \cref{fig:supp-dng-compliance-overview} and describe each one below.

\begin{figure}[t]
\centering
\includegraphics[width=\linewidth]{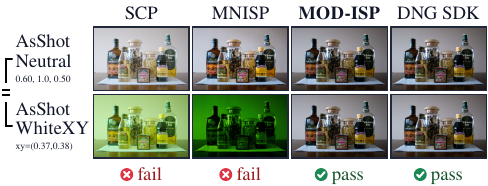}
\caption{We show an example of an equivalence test. The same white point is stored as AsShotNeutral (top row) or as AsShotWhiteXY (bottom row), which the DNG specification treats as equal. \methodname{} and the DNG SDK render both files identically. SCP and MNISP render the AsShotWhiteXY file with a strong color cast, and NPF fails to read AsShotWhiteXY.}
\label{fig:supp-asshotneutral-vs-xy}
\end{figure}

\subsubsection{Reading Tests}
\label{sec:supp-dng-compliance-reading-tests}

A reading test passes if the ISP decodes every file of a given DNG format without errors and returns a non-blank image. We test the 31 kinds of DNGs in \cref{tab:supp-dng-items-full} (\cref{fig:supp-read-tests}). Apart from the DNG SDK, no baseline reads the BigTIFF container or JPEG~XL.

\subsubsection{Metadata Tests}
We measure the sensitivity of each baseline to 23 metadata fields (see \cref{tab:supp-dng-items-full}) that must change the rendering.
An ISP passes each test if the rendering changes when the metadata field changes (\cref{fig:supp-forward-matrix}). Additional details for each field are in the DNG specification~\cite{dng_spec}.

\subsubsection{Equivalence Tests}
\label{sec:supp-dng-equiv}
Each equivalence test confirms that an ISP renders the same output for two DNGs that encode the same underlying image and metadata in different ways allowed by the DNG specification~\cite{dng_spec}.
When the two DNGs encode a metadata field differently, we also edit that field and require the rendering to change, so that an ISP cannot pass simply by ignoring the field. An ISP passes only if the two equivalent DNGs agree to at least 45\,dB PSNR (\cref{fig:supp-asshotneutral-vs-xy}).

\begin{enumerate}[wide=0pt, label=\textbf{\arabic*)}, itemsep=0.6em, topsep=0.4em, parsep=0pt]
\item \textbf{Little- vs big-endian.}
The DNG can encode raw data in either little- or big-endian byte order.
We create two DNGs that are identical except for the byte order of the raw data.
\item \textbf{Uncompressed vs lossless JPEG.}
The DNG can encode raw data in either uncompressed or lossless JPEG format.
We create two DNGs that are identical except for the compression method used to encode the raw data.
\item \textbf{Alternative tag types.} BlackLevel and WhiteLevel can be stored with different allowed integer types (SHORT or LONG). We create two DNGs that are identical except for the type of these tags.
\item \textbf{AsShotNeutral vs AsShotWhiteXY.} The DNG can store the white balance as a camera-neutral vector (AsShotNeutral) or as the chromaticity of the as-shot white (AsShotWhiteXY).
We create two DNGs that are identical except for how white balance is encoded.
\item \textbf{BlackLevel vs BlackLevel plus deltas.} The DNG can store the black level as a single value or as a base value plus per-row and per-column deltas that sum to the same total.
We create two DNGs that are identical except for how the black level is encoded.
\item \textbf{Calibration sets swapped.} The two calibration illuminants (along with their calibration matrices and LUTs) can be stored in arbitrary order.
We create two DNGs that are identical except for the order of the two calibration sets.
\item \textbf{FixVignetteRadial vs GainMap.} The DNG can store lens shading correction either as a radial polynomial (FixVignetteRadial) or as a per-pixel gain image (GainMap) sampled from that same polynomial.
We create two DNGs that are identical except for how the lens shading correction is encoded.
\end{enumerate}

\begin{figure}[t]
\centering
\includegraphics[width=\linewidth]{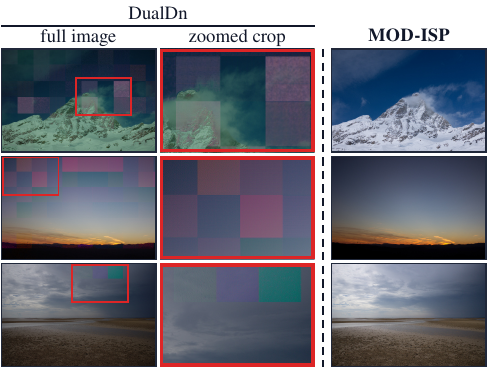}
\caption{We show tiling artifacts from DualDn~\cite{dualdn} across three DNGs (rows). From left to right, we show the full DualDn rendering, a zoomed crop of the region highlighted in red, and the \methodname{} rendering. DualDn produces square $512\times512$ tiles with shifted colors (such as pink, purple, and green), whereas \methodname{} renders all three files without tiling artifacts.}
\label{fig:supp-dualdn-tiles}
\end{figure}

\subsection{Throughput}
\label{sec:supp-throughput}

All throughput experiments run on the same Linux server reported in Main.~\cref{sec:throughput} while no other user workloads are active.
We evaluate all ISPs on \numthroughputdngs{} DNGs from MIT-Adobe FiveK~\cite{fivek} that every evaluated method can read and render.
To prevent storage speed from bottlenecking throughput, all ISPs read the input DNGs and write the rendered output images on an in-memory filesystem (\texttt{tmpfs}).
We benchmark each method while scaling up the number of parallel processes and batch sizes (where supported) until throughput saturates, and report the highest throughput achieved.
Before starting the timer, we preload neural ISP weights and process warm-up images.

\subsection{Additional Observations of Baseline ISPs}
\label{sec:supp-baseline-observations}

The DNG-compliance tests (\cref{sec:supp-dng-compliance-tests}) count how many tests each ISP passes, but a count does not show what a failure looks like, and a passed test can hide one. This section shows such failures in the rendered images, including failures that we observed outside the tests. \methodname{} shows none of them.

\paragraph{Tiling artifacts.}
DualDn renders each image in $512\times512$ tiles (\cref{sec:supp-evaluation-baselines}), which can introduce visible square boundaries and color shifts between neighboring tiles.
\cref{fig:supp-dualdn-tiles} shows these artifacts on three unedited DNGs, whereas \methodname{} renders all three cleanly without tiling artifacts.

\begin{figure*}[t]
\centering
\includegraphics[width=\textwidth]{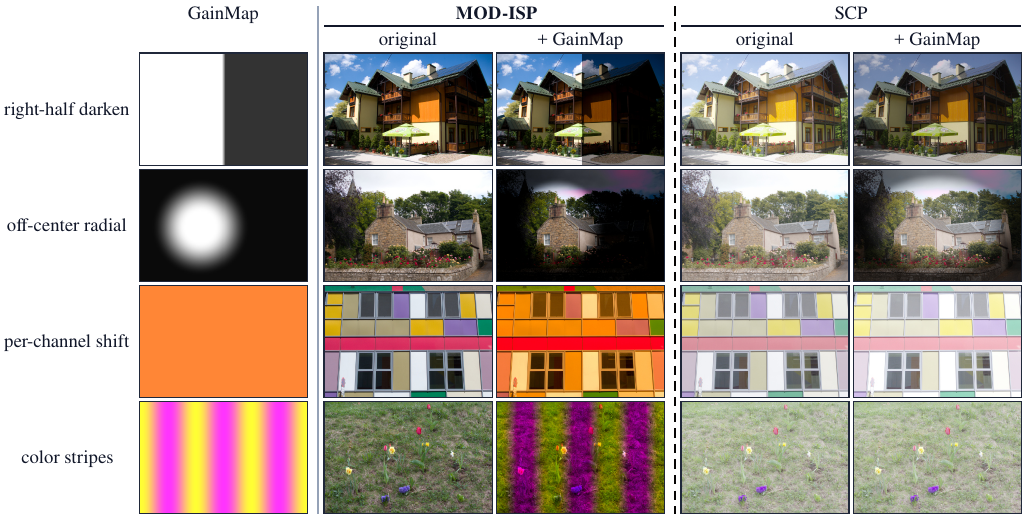}
\caption{We show four gain maps rendered by \methodname{} and SCP~\cite{scp}, with each gain map visualized in the first column. Gain maps can be defined per color channel, so the bottom two maps are meant to produce color shifts. \methodname{} applies every map as defined by the DNG specification~\cite{dng_spec}. In contrast, SCP darkens the entire image for the right-half map, applies the off-center radial map to the wrong region, and produces no color shift or stripes for either per-channel map.}
\label{fig:supp-scp-gainmap}
\end{figure*}

\noindent\textbf{Incorrect gain-map application.}
SCP is the only baseline that applies GainMap metadata, yet SCP applies the maps incorrectly (\cref{fig:supp-scp-gainmap}). On a gain map meant to darken only the right half of an image, SCP darkens the entire image. On an off-center radial map, SCP applies the gain to the wrong region. Finally, on per-channel gain maps with distinct red, green, and blue gains, SCP produces no color shift.

\begin{figure*}[t]
\centering
\includegraphics[width=\textwidth]{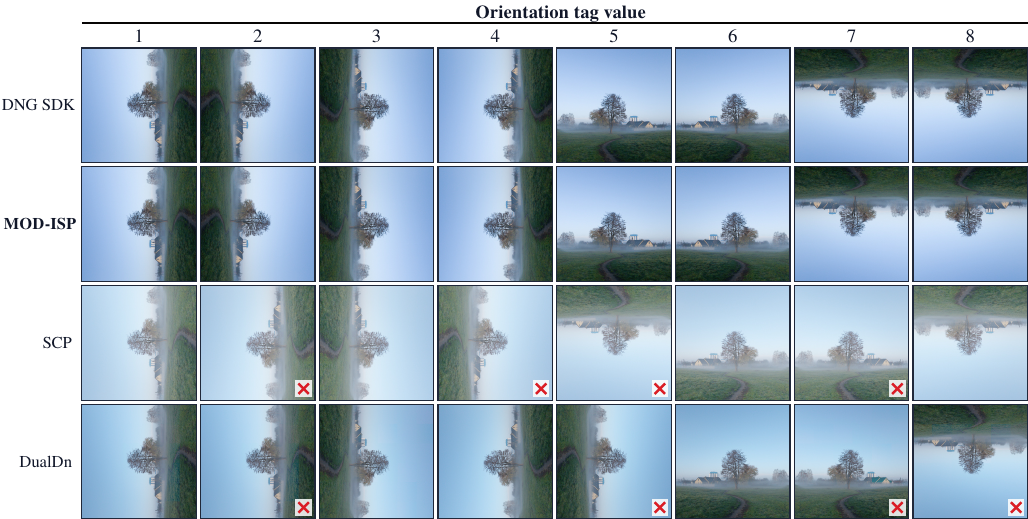}
\caption{We render one DNG with each of the eight values of the Orientation tag (columns). Red crosses mark renderings whose orientation differs from the DNG SDK. \methodname{} matches the DNG SDK for all eight values, while SCP~\cite{scp} is wrong for values 2, 4, 5, and 7, and DualDn~\cite{dualdn} for 2, 5, 7, and 8.}
\label{fig:supp-scp-orientation}
\end{figure*}

\noindent\textbf{Incorrect orientation.}
SCP and DualDn apply the Orientation tag, but handle some values incorrectly. When we render one file with all eight Orientation values, SCP and DualDn each render four of the eight with the wrong orientation (\cref{fig:supp-scp-orientation}).

\begin{figure}[t]
\centering
\includegraphics[width=\linewidth]{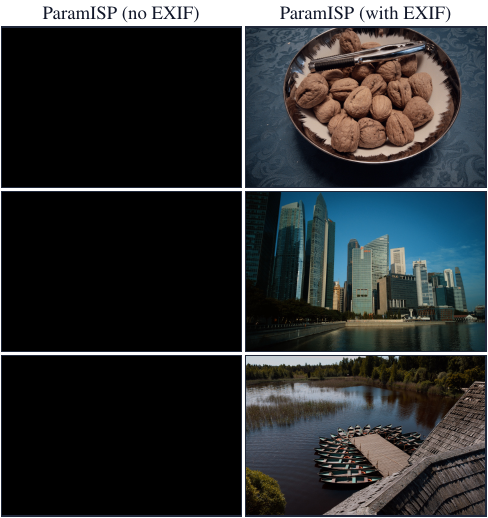}
\caption{We show ParamISP~\cite{paramisp} on three DNGs (rows) that contain no EXIF tags, which the DNG specification does not require. Because ParamISP expects EXIF inputs (exposure time, ISO, f-number, and focal length), leaving the files unmodified produces an all-black image (left), whereas supplying fixed default EXIF values allows ParamISP to render each scene (right).}
\label{fig:supp-paramisp-black}
\end{figure}

\noindent\textbf{Dependence on EXIF.}
ParamISP requires four EXIF tags as network inputs (exposure time, ISO, f-number, and focal length) and outputs an all-black image when any are missing (\cref{fig:supp-paramisp-black}). Because the DNG specification does not require these tags, our compliance tests substitute fixed default values for ParamISP (\cref{sec:supp-evaluation-baselines}), whereas \methodname{} renders every file without relying on EXIF inputs.

\begin{figure}[t]
\centering
\includegraphics[width=\linewidth]{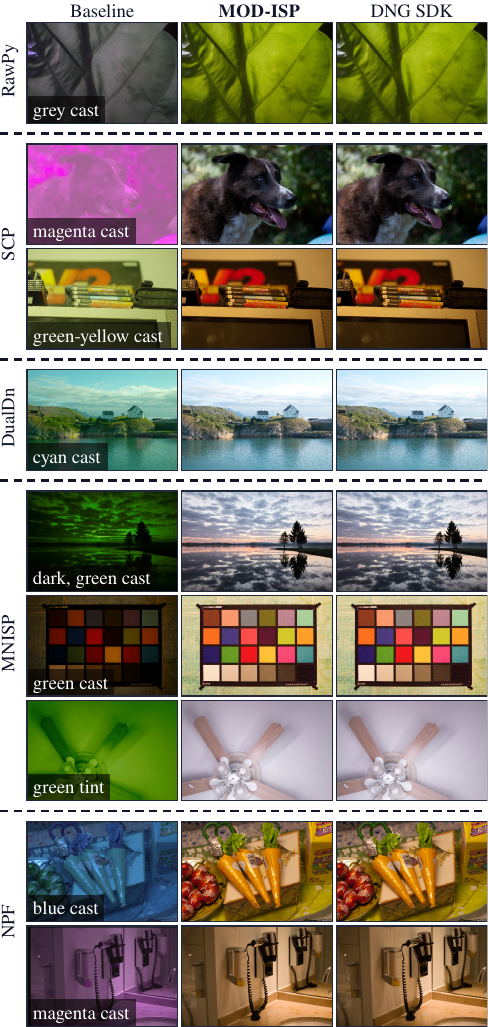}
\caption{We show unedited DNGs on which a baseline renders a strong color cast, labeled on each image. Each row compares the baseline named on the left, \methodname{}, and the DNG SDK (reference). \methodname{} matches the DNG SDK on all nine files.}
\label{fig:supp-natural-failures}
\end{figure}

\noindent\textbf{Color casts.}
Several baselines fail to produce plausible renderings on unedited DNGs from our DNG fidelity evaluation. RawPy, SCP, DualDn, MNISP, and NPF each render some files with a strong color cast, whereas \methodname{} matches the DNG SDK on every file (\cref{fig:supp-natural-failures}).

\section{Restoration with Display-Referred Loss}
\label{sec:supp-display-referred-loss}
This section gives the details of the restoration with display-referred losses experiment in Main.~\cref{sec:loss-functions}.

For each raw restoration network, the three versions trained with $\mathcal{L}_{\text{raw}}$, $\mathcal{L}_{\text{sRGB}}$, and $\mathcal{L}_{\text{P3}}$ share the same setup (data, architecture, optimizer, schedule, and evaluation), and differ only in the training loss.
We define the losses and the training setup (\cref{sec:supp-display-referred-loss-setup}), report the full results (\cref{sec:supp-display-referred-loss-results}), and extend the experiment to joint-domain denoising (\cref{sec:supp-dual-domain}).

\noindent\textbf{Losses.}
We train with three losses defined in Main.~\cref{sec:loss-functions}: $\mathcal{L}_{\text{raw}}$, $\mathcal{L}_{\text{sRGB}}$, and $\mathcal{L}_{\text{P3}}$.
Each network takes and predicts raw values scaled from $[0,1]$ to $[-1,1]$.
$\mathcal{L}_{\text{raw}}$ compares the prediction with the target in this range without clipping, because SIDD-CC contains values below zero after black-level subtraction~\cite{sidd-cc}.
For display-referred losses, we clip the prediction and the target to $[-1,1]$ and map both back to $[0,1]$, the input range of \methodname{}, before rendering.

\begin{table*}[t]
\centering
\caption{Test metrics of every network trained with each loss on raw denoising and demosaicing. Metrics are measured in raw space and after rendering to sRGB and Display P3 with \methodname{} in hard mode. Bold marks the best value for each network. Both display-referred losses improve sRGB and P3 PSNR over $\mathcal{L}_{\text{raw}}$ for every network.}
\label{tab:supp-full-lf-metrics}
\small
\begin{tabular*}{\textwidth}{@{\extracolsep{\fill}}cll cccccc@{}}
\toprule
&
&
& \multicolumn{2}{c}{raw}
& \multicolumn{2}{c}{rendered to sRGB}
& \multicolumn{2}{c}{rendered to P3} \\
\cmidrule(lr){4-5} \cmidrule(lr){6-7} \cmidrule(lr){8-9}
& method & loss & PSNR\rlap{$^\uparrow$} & SSIM\rlap{$^\uparrow$} & PSNR\rlap{$^\uparrow$} & SSIM\rlap{$^\uparrow$} & PSNR\rlap{$^\uparrow$} & SSIM\rlap{$^\uparrow$} \\
\midrule
\multirow{9}{*}{\rotatebox{90}{denoising}}
& Restormer~\cite{restormer} & $\mathcal{L}_{\text{raw}}$ & 50.40 & 0.9877 & 35.07 & 0.8752 & 36.15 & 0.8948 \\
& Restormer~\cite{restormer} & $\mathcal{L}_{\text{sRGB}}$ & 50.44 & \textbf{0.9879} & 35.36 & \textbf{0.8786} & 36.41 & \textbf{0.8979} \\
& Restormer~\cite{restormer} & $\mathcal{L}_{\text{P3}}$ & \textbf{50.48} & \textbf{0.9879} & \textbf{35.38} & 0.8784 & \textbf{36.44} & \textbf{0.8979} \\
\cmidrule{2-9}
& NAFNet~\cite{nafnet} & $\mathcal{L}_{\text{raw}}$ & 50.00 & 0.9863 & 34.57 & 0.8672 & 35.66 & 0.8878 \\
& NAFNet~\cite{nafnet} & $\mathcal{L}_{\text{sRGB}}$ & 50.13 & 0.9868 & \textbf{35.06} & 0.8737 & \textbf{36.13} & 0.8937 \\
& NAFNet~\cite{nafnet} & $\mathcal{L}_{\text{P3}}$ & \textbf{50.18} & \textbf{0.9871} & 35.04 & \textbf{0.8745} & 36.11 & \textbf{0.8943} \\
\cmidrule{2-9}
& ERIRNet~\cite{erirnet-t} & $\mathcal{L}_{\text{raw}}$ & \textbf{50.25} & \textbf{0.9874} & 34.51 & 0.8670 & 35.64 & 0.8879 \\
& ERIRNet~\cite{erirnet-t} & $\mathcal{L}_{\text{sRGB}}$ & 50.10 & 0.9863 & \textbf{35.13} & \textbf{0.8751} & 36.18 & 0.8945 \\
& ERIRNet~\cite{erirnet-t} & $\mathcal{L}_{\text{P3}}$ & 50.17 & 0.9865 & 35.10 & 0.8747 & \textbf{36.19} & \textbf{0.8946} \\
\midrule
\multirow{9}{*}{\rotatebox{90}{demosaicing}}
& ESUM~\cite{tedla2025examining} & $\mathcal{L}_{\text{raw}}$ & \textbf{53.67} & \textbf{0.9970} & 39.74 & 0.9844 & 41.18 & 0.9880 \\
& ESUM~\cite{tedla2025examining} & $\mathcal{L}_{\text{sRGB}}$ & 52.73 & 0.9965 & \textbf{40.30} & 0.9859 & 41.49 & 0.9879 \\
& ESUM~\cite{tedla2025examining} & $\mathcal{L}_{\text{P3}}$ & 53.03 & 0.9966 & \textbf{40.30} & \textbf{0.9860} & \textbf{41.73} & \textbf{0.9891} \\
\cmidrule{2-9}
& NAFNet~\cite{nafnet} & $\mathcal{L}_{\text{raw}}$ & \textbf{51.96} & \textbf{0.9955} & 38.45 & 0.9793 & 39.87 & 0.9838 \\
& NAFNet~\cite{nafnet} & $\mathcal{L}_{\text{sRGB}}$ & 51.50 & 0.9951 & 38.69 & 0.9801 & 40.08 & 0.9843 \\
& NAFNet~\cite{nafnet} & $\mathcal{L}_{\text{P3}}$ & 51.62 & 0.9952 & \textbf{38.73} & \textbf{0.9802} & \textbf{40.15} & \textbf{0.9845} \\
\cmidrule{2-9}
& ERIRNet~\cite{erirnet-t} & $\mathcal{L}_{\text{raw}}$ & \textbf{52.27} & \textbf{0.9961} & 38.58 & 0.9807 & 40.03 & 0.9849 \\
& ERIRNet~\cite{erirnet-t} & $\mathcal{L}_{\text{sRGB}}$ & 51.54 & 0.9953 & 39.13 & 0.9827 & 40.46 & 0.9860 \\
& ERIRNet~\cite{erirnet-t} & $\mathcal{L}_{\text{P3}}$ & 51.71 & 0.9956 & \textbf{39.21} & \textbf{0.9829} & \textbf{40.63} & \textbf{0.9868} \\
\bottomrule
\end{tabular*}
\end{table*}

\subsection{Setup}
\label{sec:supp-display-referred-loss-setup}

For the denoising task, each network outputs a denoised Bayer mosaic, and then \methodname{} renders output images by applying stages~4-17.
For the demosaicing task, each network outputs a linear-demosaiced camera RGB image, and then \methodname{} renders output images by applying stages 6-17.
We train and evaluate with the default hard-clipping mode of \methodname{}. We note that not all pixels receive a gradient (due to clipping), but we found training to be stable as many pixels still receive gradients.

\noindent\textbf{Denoising.}
SIDD-CC~\cite{sidd-cc} contains 230 training images (derived from 115 scenes, each with two pairs of noisy and clean captures) and provides 928 test patches of $256\times256$ pixels (derived from 29 test scenes).
To render with \methodname{}, we use the corresponding DNG metadata for each image.
However, for five test scenes, the DNG metadata is no longer available.
We exclude these five scenes and test on the remaining 24 scenes, which contain 768 of the 928 patches.
We hold out 28 of the 230 training images for validation. During training, we use all 281,344 non-overlapping $96\times96$ raw patches of the remaining 202 training images, for validation we use 896 patches of $256\times256$ pixels, and for testing we evaluate on the provided $256\times256$ patches.

\noindent\textbf{Demosaicing.}
We evaluate demosaicing with the Hard Demosaicing Dataset (HDD)~\cite{tedla2025examining} on the Nona-Bayer pattern. We evaluate in the only demosaicing setting, and utilize the provided ISO 100 patches without added noise.
Following the HDD protocol, we train and test only on the hardest quarter of the $48\times48$ patches.
We split the views of HDD into training (113,045 patches from 167 views), validation (11,470 patches from 18 views), and test (79,293 patches from 123 views) sets, such that no view is shared across splits, while views of the same scene can fall in different splits. All views share identical DNG metadata, so we provide \methodname{} with the metadata of one DNG for every patch.

\noindent\textbf{Training.}
All networks use Adam~\cite{adam} ($\beta_1=0.9$, $\beta_2=0.999$) with a constant learning rate of $10^{-4}$ and global gradient-norm clipping at 0.01.
For raw denoising on SIDD-CC, Restormer~\cite{restormer} (\restormerparams{} parameters) models were trained for 60 epochs, NAFNet~\cite{nafnet} (width 32, \nafnetparams{} parameters) models were trained for 100 epochs, and ERIRNet~\cite{erirnet-t} models were trained for 400 epochs. For demosaicing on HDD, ESUM~\cite{tedla2025examining} models were trained for 200 epochs, NAFNet~\cite{nafnet} models were trained for 360 epochs, and ERIRNet~\cite{erirnet-t} models were trained for 600 epochs.
We chose these epoch counts so that every network converges during training.
We validate after every epoch and keep the checkpoint with the best validation score on the training objective, which is raw PSNR for $\mathcal{L}_{\text{raw}}$, sRGB PSNR for $\mathcal{L}_{\text{sRGB}}$, and P3 PSNR for $\mathcal{L}_{\text{P3}}$.

\noindent\textbf{Evaluation.}
All models are evaluated with the same protocol. First, we compute the raw PSNR and SSIM of the restored patch with the raw target. Then, we render both the restored patch and the target to sRGB and to Display P3 with \methodname{} in its default hard-clipping mode, remove a 2-pixel border from each rendered patch following the HDD protocol~\cite{tedla2025examining}, compute PSNR and SSIM for both display spaces. We average the metrics over all test patches.

\subsection{Results}
\label{sec:supp-display-referred-loss-results}

\cref{tab:supp-full-lf-metrics} reports PSNR and SSIM in all three color spaces for each combination of task, network, and loss.
We always find the display-referred loss improves PSNR and SSIM in the targeted display space, with PSNR gains of \lossgainmin{} to \lossgainmax{}\,dB. Training through \methodname{} adds 7\% to 12\% to the time per epoch (\cref{tab:supp-lf-time}).

\begin{figure*}[p]
\centering
\includegraphics[width=\textwidth]{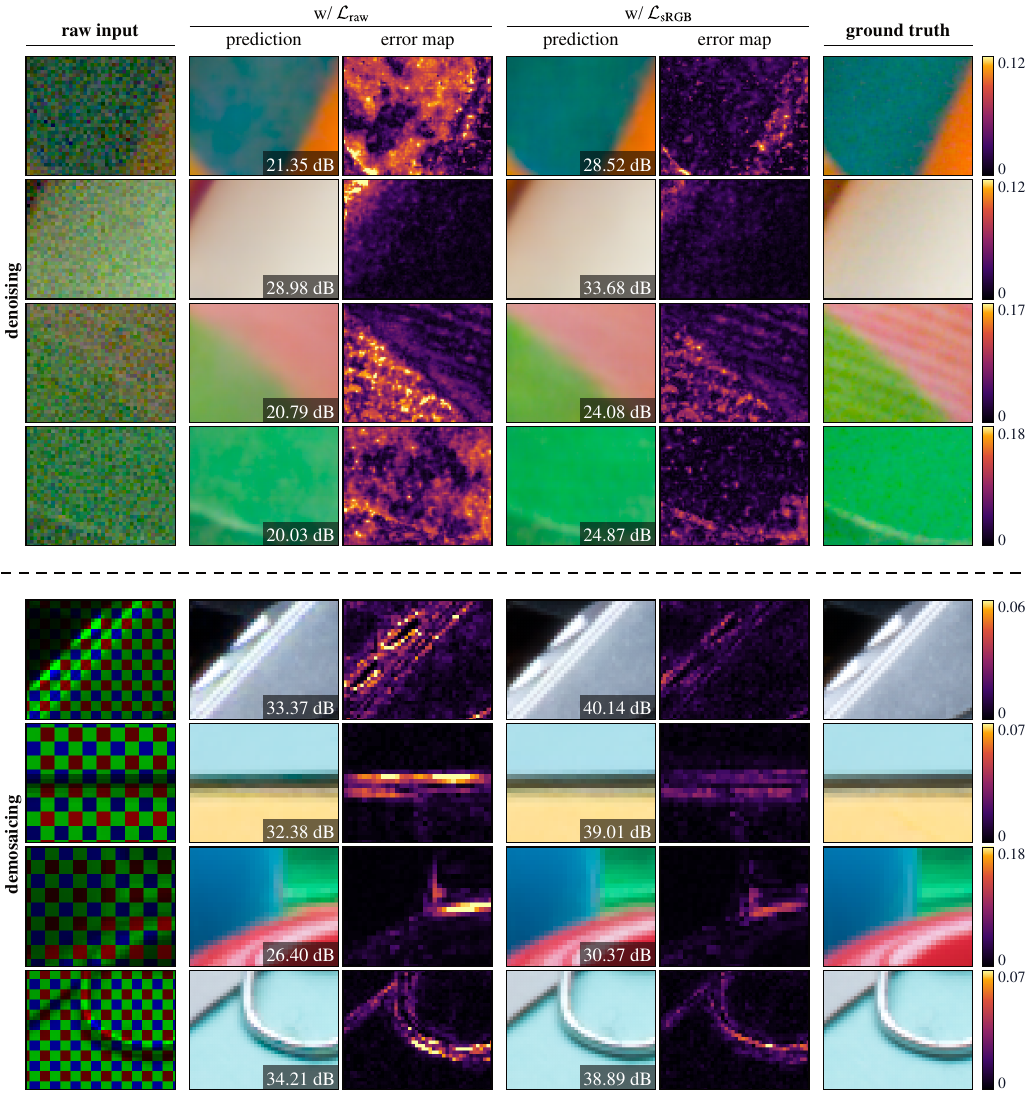}
\caption{We visualize additional results (1 of 2) of raw denoising on SIDD-CC~\cite{sidd-cc} (rows 1--4) and Nona-Bayer demosaicing on HDD~\cite{tedla2025examining} (rows 5--8) trained with $\mathcal{L}_{\text{raw}}$ and $\mathcal{L}_{\text{sRGB}}$. From left to right, we show the raw input, the $\mathcal{L}_{\text{raw}}$ prediction and error map, the $\mathcal{L}_{\text{sRGB}}$ prediction and error map, and the ground truth. Each error map plots the mean absolute RGB difference against the ground truth (rendered to sRGB with \methodname{}), using the inferno color map, with PSNR shown for each each prediction. Training with $\mathcal{L}_{\text{sRGB}}$ reduces visible artifacts and gives higher sRGB PSNR.}
\label{fig:supp-loss-qualitative}
\end{figure*}

\begin{figure*}[p]
\centering
\includegraphics[width=\textwidth]{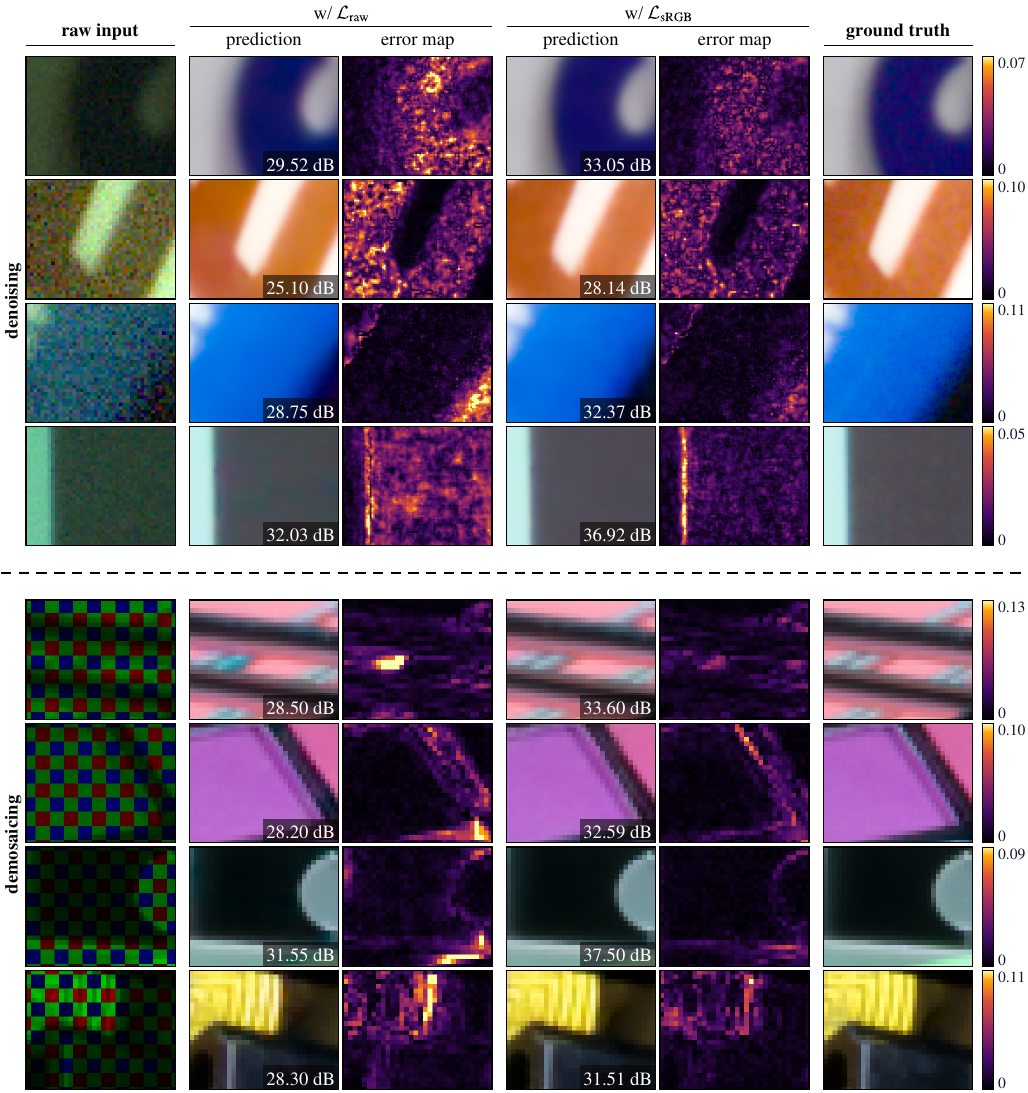}
\caption{We visualize additional results (2 of 2) of raw denoising on SIDD-CC~\cite{sidd-cc} (rows 1--4) and Nona-Bayer demosaicing on HDD~\cite{tedla2025examining} (rows 5--8) trained with $\mathcal{L}_{\text{raw}}$ and $\mathcal{L}_{\text{sRGB}}$. From left to right, we show the raw input, the $\mathcal{L}_{\text{raw}}$ prediction and error map, the $\mathcal{L}_{\text{sRGB}}$ prediction and error map, and the ground truth. Each error map plots the mean absolute RGB difference against the ground truth (rendered to sRGB with \methodname{}), using the inferno color map, with PSNR shown for each each prediction. Training with $\mathcal{L}_{\text{sRGB}}$ reduces visible artifacts and gives higher sRGB PSNR.}
\label{fig:supp-loss-qualitative-p2}
\end{figure*}

We also find that a model trained for one display space also improves PSNR in the other space.
However, optimizing in a display space can increase the error measured in raw space. For demosaicing, the raw PSNR drops by 0.34 to 0.94\,dB, whereas for denoising it changes by less than 0.2\,dB.
We additionally visualize more results in \cref{fig:supp-loss-qualitative,fig:supp-loss-qualitative-p2}.

\subsection{Dual Domain Denoising}
\label{sec:supp-dual-domain}
Prior work shows that jointly training a raw and sRGB denoiser through a simplified differentiable ISP improves denoising quality~\cite{dualdn}.
Similarly, \methodname{} allows both a raw denoiser and an sRGB denoiser to be trained end-to-end with a display-referred loss.

We evaluate this setup on SIDD-CC~\cite{sidd-cc} using NAFNet~\cite{nafnet} and Restormer~\cite{restormer}, following the evaluation protocol in \cref{sec:supp-display-referred-loss-setup} with \methodname{} in hard-clipping mode (\cref{tab:joint-domain-denoising}).

We compare three single-network baselines (a raw network trained with $\mathcal{L}_{\text{raw}}$, a raw network trained with $\mathcal{L}_{\text{sRGB}}$, and an sRGB network trained on rendered frames) against three strategies for a dual-denoising pipeline.
Two strategies freeze a pretrained raw network (trained with either $\mathcal{L}_{\text{raw}}$ or $\mathcal{L}_{\text{sRGB}}$) and train only the sRGB network with $\mathcal{L}_{\text{sRGB}}$.
The third strategy trains both networks jointly from scratch through \methodname{} with $\mathcal{L}_{\text{sRGB}}$.

\cref{tab:joint-domain-denoising} shows joint end-to-end training from scratch outperforms both frozen strategies and all single-network baselines.

\begin{table}[t]
\centering
\small
\caption{We report dual-domain denoising results on SIDD-CC~\cite{sidd-cc}, measuring sRGB PSNR (dB) and SSIM across the 768 test patches. The top three rows show single raw or sRGB denoisers. The bottom three rows pass the raw denoiser output through \methodname{} into an sRGB denoiser. In the frozen-raw rows, we freeze a pretrained raw denoiser (trained with $\mathcal{L}_{\text{raw}}$ or $\mathcal{L}_{\text{sRGB}}$) and train only the sRGB denoiser with $\mathcal{L}_{\text{sRGB}}$. In the joint row, we train both networks from scratch through \methodname{} with $\mathcal{L}_{\text{sRGB}}$. Joint end-to-end training achieves the highest PSNR and SSIM for both architectures.}
\label{tab:joint-domain-denoising}
\setlength{\tabcolsep}{2pt}
\begin{tabular*}{\linewidth}{@{\extracolsep{\fill}}l cc cc@{}}
\toprule
& \multicolumn{2}{c}{NAFNet~\cite{nafnet}} & \multicolumn{2}{c}{Restormer~\cite{restormer}} \\
\cmidrule(lr){2-3} \cmidrule(lr){4-5}
method & PSNR $\uparrow$ & SSIM $\uparrow$ & PSNR $\uparrow$ & SSIM $\uparrow$ \\
\midrule
Raw ($\mathcal{L}_{\text{raw}}$)                    & 34.57 & 0.8672 & 35.07 & 0.8752 \\
Raw ($\mathcal{L}_{\text{sRGB}}$)                   & 35.06 & 0.8737 & 35.36 & 0.8786 \\
sRGB ($\mathcal{L}_{\text{sRGB}}$)                  & 35.07 & 0.8723 & 35.42 & 0.8792 \\
\midrule
Frozen raw ($\mathcal{L}_{\text{raw}}$) + sRGB      & 34.74 & 0.8712 & 35.41 & 0.8786 \\
Frozen raw ($\mathcal{L}_{\text{sRGB}}$) + sRGB     & 35.19 & 0.8758 & 35.49 & 0.8805 \\
Joint raw + sRGB                          & \textbf{35.53} & \textbf{0.8802} & \textbf{35.81} & \textbf{0.8844} \\
\bottomrule
\end{tabular*}
\end{table}

\begin{table}[t]
\centering
\caption{Training time per epoch (seconds) and throughput (patches/s) for NAFNet~\cite{nafnet} and Restormer~\cite{restormer} on SIDD-CC denoising on one NVIDIA L40 GPU, for a single epoch. Percentages show the time increase of $\mathcal{L}_{\text{sRGB}}$ over $\mathcal{L}_{\text{raw}}$ (7\% to 12\%).}
\label{tab:supp-lf-time}
\small
\setlength{\tabcolsep}{3pt}
\begin{tabular*}{\columnwidth}{@{\extracolsep{\fill}}l cc cc@{}}
\toprule
& \multicolumn{2}{c}{$\mathcal{L}_{\text{raw}}$} & \multicolumn{2}{c}{$\mathcal{L}_{\text{sRGB}}$} \\
\cmidrule(lr){2-3} \cmidrule(lr){4-5}
network & time\,(s)$^\downarrow$ & patches/s$^\uparrow$ & time\,(s)$^\downarrow$ & patches/s$^\uparrow$ \\
\midrule
NAFNet    & 827  & 340.2 & 925 (+12\%)  & 304.2 \\
Restormer & 1851 & 152.0 & 1980 (+7\%)  & 142.1 \\
\bottomrule
\end{tabular*}
\end{table}

\section{Improving Neural ISPs}
\label{sec:supp-neural-isps}
\label{sec:supp_photofinishing_setup_details}
\label{sec:supp_photofinishing_results}

This section provides additional details on the setup and results of the experiment in Main.~\cref{sec:photofinishing}.
We train ParamISP~\cite{paramisp} and MNISP~\cite{afifi2025modularneuralimagesignal} to reproduce the Expert~C renderings in MIT-Adobe FiveK~\cite{fivek}.

For each network, we train three variants that share the same data, architecture, parameter count, training recipe, and evaluation protocol. These variants only differ in the color-corrected image that the network receives as input. We compare using three color-corrected images: the baseline input, the color-corrected stage of SCP~\cite{scp}, and the color-corrected output of \methodname{}.
\cref{tab:supp-pf-full} reports the results for each network.

\subsection{Data}
\label{sec:supp-neural-isps-data}
We use the DNG images sourced from MIT FiveK with the Expert~C renderings as targets, and the training (3452 images), validation (493 images), and test (989 images) splits of the released MNISP code.

\subsection{Color-Corrected Inputs}
\label{sec:supp-neural-isps-inputs}
Each neural ISP receives a white-balanced, color-corrected linear sRGB image, cropped at the default crop window of the DNG, clipped to $[0,1]$, and kept in the orientation of the raw image.
None of the three color-corrected inputs contains tone mapping or gamma encoding, so in every variant the network learns the entire photofinishing.

\noindent\textbf{Baseline input.}
The baseline input follows the MNISP code. This pipeline applies the white balance and one color matrix, and not the rest of the color calibration that the DNG specification defines, such as the forward matrix, the camera calibration, and the interpolation between the two calibration illuminants (\cref{sec:supp-evaluating-isps}).

\noindent\textbf{SCP input.}
Among the classical ISPs in \cref{sec:supp-evaluating-isps}, SCP~\cite{scp} is the only one whose programming interface returns the color-corrected linear sRGB image as a pipeline stage.
SCP therefore gives a baseline for a color-corrected input from an alternative ISP that we can measure against.
We run the patched SCP code of \cref{sec:supp-evaluation-baselines} on each DNG and extract the output of the linear sRGB stage, which comes before gamma encoding and tone mapping. %

\noindent\textbf{\methodname{} input.}
\methodname{} processes each DNG through stages 1 to 8 (Main.~\cref{sec:method-pipeline}), which output a white-balanced, color-corrected linear ProPhoto RGB image cropped at the default crop window.
Stage 7 applies the color calibration metadata as the DNG specification defines (\cref{sec:supp-detailed-pipeline-architecture}).
Stage 15 then converts the image to linear sRGB and clips the result to $[0,1]$.

\subsection{ParamISP}
\label{sec:supp-neural-isps-paramisp}
ParamISP~\cite{paramisp} does not release a data preparation script for DNG files.
We therefore train ParamISP with the protocol MNISP uses for competing methods~\cite{afifi2025modularneuralimagesignal}.

We train ParamISP for 250 epochs.
Each epoch draws 1,024 random $448\times448$ crops at even coordinates, in batches of 8.
We use an L1 loss, AdamW with a learning rate of $2\times10^{-4}$ and a weight decay of $10^{-12}$, and gradient clipping at a norm of 1.0.
The learning rate follows the step schedule configured in the ParamISP code, which multiplies the rate by 0.8 every 10 epochs, and we step the schedule after every epoch.
After every epoch, we compute the PSNR on five fixed $448\times448$ crops of each of the 493 validation images and keep the checkpoint with the best PSNR.

\subsection{MNISP}
\label{sec:supp-neural-isps-mnisp}
MNISP~\cite{afifi2025modularneuralimagesignal} consists of a raw denoiser, a photofinishing module, bilateral guided upsampling, and a detail-enhancement network.
The photofinishing module runs at a quarter of the input resolution and contains five sub-networks, which predict a gain, a global tone curve, a local tone map, a chroma lookup table, and a gamma.
Guided upsampling restores the full resolution with the full-resolution input as the guide, and the lite detail-enhancement network of MNISP refines the upsampled image.

\noindent\textbf{Raw denoiser.} We remove the raw denoiser from every variant, including the baseline, because the FiveK targets are not denoised.
The denoiser operates on the demosaiced camera RGB image before white balance and color correction, so the denoiser cannot take a color-corrected input.
The MNISP rows of Main.~\cref{tab:isp-comparison-neural} and \cref{tab:supp-pf-full} therefore use MNISP without the denoiser.
\cref{tab:supp-mnisp-denoiser-ablation} compares this pipeline with the MNISP pipeline as published, which we train with the lite denoiser.
The pipeline without the denoiser reproduces the targets more closely on all four metrics with about half the parameters.

\subsection{Evaluation}
\label{sec:supp-neural-isps-evaluation}
We evaluate each model variant on the 989 test images at full resolution, following the evaluation protocol of MNISP~\cite{afifi2025modularneuralimagesignal}.
We compute PSNR, SSIM, LPIPS~\cite{lpips}, and $\Delta E_{2000}$~\cite{deltae2000} between the network output and the 16-bit Expert~C target, and average each metric over the test images.
SSIM uses a $7\times7$ window and LPIPS uses the VGG backbone on images resized to $1024\times1024$.

We deviate from the MNISP protocol in two ways. First, we export the Expert~C targets from Adobe Lightroom~\cite{lightroom} as 16-bit uncompressed sRGB TIFF files so that the networks do not learn compression artifacts in addition to photofinishing, whereas MNISP uses JPEG files at quality 90. Second, we crop each raw image at the default crop window of the DNG, which is the region that Lightroom exports, whereas MNISP center-crops the raw image. Center cropping misaligns the input and the target by one or more pixels on 84\% of the images.

\begin{table}[t]
\centering
\small
\setlength{\tabcolsep}{1.5pt}
\caption{Ablation comparison of the published MNISP pipeline~\cite{afifi2025modularneuralimagesignal} with the lite raw denoiser and our pipeline without the denoiser, on the 989 FiveK test images (Expert~C) after full-resolution detail enhancement. The FiveK Expert~C targets are rendered from the noisy raw images, and the MNISP baseline without the denoiser reproduces them more closely on all four metrics, despite having about half the parameters due to having one less module.}
\label{tab:supp-mnisp-denoiser-ablation}
\begin{tabular*}{\linewidth}{@{\extracolsep{\fill}}l ccccc@{}}
\toprule
denoiser & params & PSNR $\uparrow$ & SSIM $\uparrow$ & LPIPS $\downarrow$ & $\Delta E_{2000}$ $\downarrow$ \\
\midrule
with denoiser    & 503k & 23.17 & 0.788 & 0.171 & 7.89 \\
without denoiser & 258k & \textbf{23.54} & \textbf{0.851} & \textbf{0.125} & \textbf{7.39} \\
\bottomrule
\end{tabular*}
\end{table}

\subsection{Results}
\begin{table}[t]
\centering
\caption{Photofinishing results on the 989 FiveK test images (Expert~C) when using three color-corrected inputs: the baseline input, SCP, and \methodname{} (ours). These results demonstrate that utilizing the color-corrected output of \methodname{} for neural ISPs improves photofinishing performance.}
\label{tab:supp-pf-full}
\small
\setlength{\tabcolsep}{4.5pt}
\begin{tabular*}{\linewidth}{@{\extracolsep{\fill}}l cccc@{}}
\toprule
method & PSNR $\uparrow$ & SSIM $\uparrow$ & LPIPS $\downarrow$ & $\Delta E_{2000}$ $\downarrow$ \\
\midrule
ParamISP~\cite{paramisp}        & 22.07 & 0.799 & 0.151 & 8.78 \\
\;\;+ SCP          & 22.21 & 0.822 & 0.149 & 8.83 \\
\;\;+ \methodname{} (ours)      & \textbf{22.49} & \textbf{0.846} & \textbf{0.130} & \textbf{8.12} \\
\midrule
MNISP~\cite{afifi2025modularneuralimagesignal} & 23.54 & 0.851 & 0.125 & 7.39 \\
\;\;+ SCP              & 22.28 & 0.813 & 0.181 & 9.36 \\
\;\;+ \methodname{} (ours)      & \textbf{23.67} & \textbf{0.875} & \textbf{0.115} & \textbf{7.07} \\
\bottomrule
\end{tabular*}
\end{table}

\begin{figure*}[p]
\centering
\includegraphics[width=\textwidth]{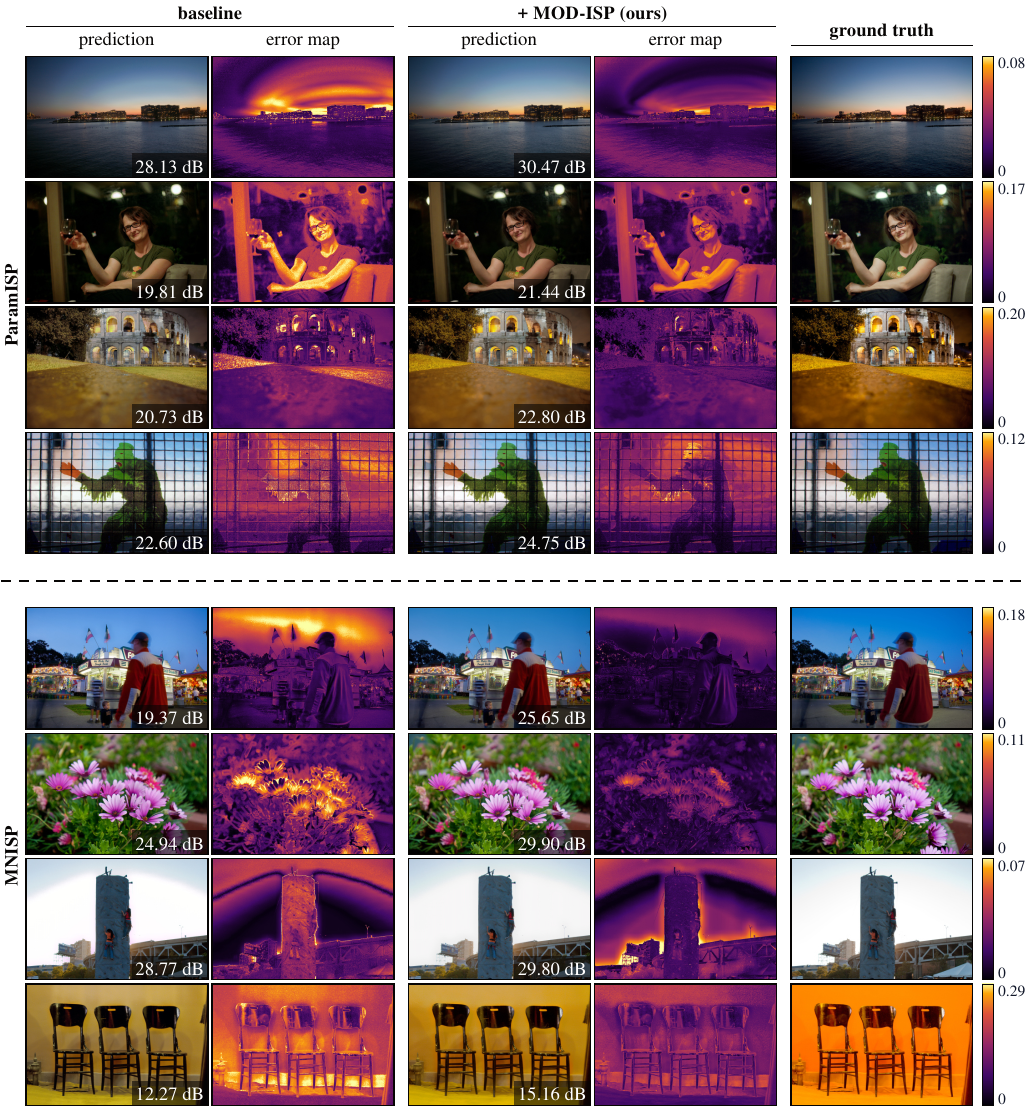}
\caption{We visualize additional neural photofinishing results on MIT-Adobe FiveK~\cite{fivek} (Expert~C target) for ParamISP~\cite{paramisp} (rows 1--4) and MNISP~\cite{afifi2025modularneuralimagesignal} (rows 5--8). From left to right, we show the baseline prediction and error map, the prediction and error map using the \methodname{} color-corrected input, and the ground truth. Each error map plots the mean absolute RGB difference against the ground truth, using the inferno color map, with PSNR shown for each each prediction.}
\label{fig:supp-pf-qualitative}
\end{figure*}

\cref{tab:supp-pf-full} reports the results when using each of the three color-corrected inputs. \cref{fig:supp-pf-qualitative} visualizes additional test images comparing the baseline with using the color-corrected output of \methodname{}. We find that utilizing the color-corrected output of \methodname{} for neural ISPs improves photofinishing performance on all metrics for both networks.

\section{Online Data Augmentation}
\label{sec:supp-data-augmentation}
This section gives additional details on the experiments described in Main.~\cref{sec:data-augmentation}.

Networks that operate on sRGB images are often trained on images rendered from raw captures.
Because \methodname{} renders raw images by leveraging the DNG metadata, we can augment such a dataset by rendering each raw image again with modified metadata, for example rerendering with a different white point or exposure.
We compare three augmentation strategies on two tasks, sRGB denoising and sRGB white-balance correction.
All three augmentation strategies render the training images with \methodname{} and differ only in how many renderings of each raw image the network sees and when their metadata is sampled.
\begin{itemize}
\item \emph{No augmentation.} Each raw training image is rendered once, and the network sees this one rendering throughout training.
\item \emph{Offline augmentation.} Before training, a fixed number of additional copies for each raw image are rendered with modified metadata. The copies are stored on disk and reused throughout training. The main paper uses two copies per image. Here we also report four copies for both tasks, and one to nine copies for NAFNet on the 10-scene subset of the denoising task.
\item \emph{Online augmentation.} \methodname{} renders a raw image with newly sampled metadata within the training loop for every training iteration so each use of an image gets a new rendering. No sRGB renderings are stored.
\end{itemize}
Validation and test images are not augmented.

\subsection{Sampled Metadata}
\label{sec:supp-data-aug-metadata}
Each augmented rendering changes two quantities, the white point and the exposure.
Every other field of the DNG metadata keeps the value stored in the file.

\noindent\textbf{White point.}
The white point of a raw image is the camera's RGB value of a neutral surface under the scene illumination.
A DNG file stores the estimated white point in the \texttt{AsShotNeutral} tag, which \methodname{} uses to compute the white balance and every quantity that depends on the white point, such as the interpolation of the color matrices between the two calibration illuminants.

To sample realistic white points for each camera, we follow Graphics2RAW~\cite{Seo_2023_ICCV}.
First, we collect a set of white points for each camera from SIDD-CC~\cite{sidd-cc} and NUS~\cite{nus}.
We convert each white point into two ratios (red to green and blue to green) and fit a 2D Gaussian distribution to those training ratios.
During augmentation, we draw new ratios from this Gaussian distribution and reject any sample outside the region spanned by the camera's training white points.

\noindent\textbf{Exposure.}
We change the exposure with a gain $k$ on the linear raw values.
We draw the exposure change $\mathrm{EV}$, in stops, from a normal distribution with mean 0 and standard deviation 0.35, redraw until $|\mathrm{EV}|\le 1$, and set $k=2^{\mathrm{EV}}$, so the gain at most halves or doubles the light.
\methodname{} multiplies the demosaiced raw image by $k$.

To ensure that clipped highlights in the original raw image stay neutral after scaling exposure, \methodname{} clips the raw values at the white point before white balancing.
When $k<1$, we also multiply this clip level by $k$, so pixels that were saturated in the raw image stay saturated at the darker level.
Without this step, a saturated pixel would be clipped only in the channels where the white point falls below the scaled value, which can cause color casts in highlights.

\begin{table}[t]
\centering
\caption{Comparison of augmentation strategies on sRGB denoising with SIDD-CC~\cite{sidd-cc} (10 or 101 training scenes). Offline augmentation adds two or four copies per training image. Online augmentation renders a new image for each training iteration and has the highest PSNR.}
\label{tab:supp-aug-sidd}
\small
\setlength{\tabcolsep}{4pt}
\begin{tabular*}{\columnwidth}{@{\extracolsep{\fill}}c l cc cc@{}}
\toprule
& & \multicolumn{2}{c}{NAFNet~\cite{nafnet}} & \multicolumn{2}{c}{Restormer~\cite{restormer}} \\
\cmidrule(lr){3-4} \cmidrule(lr){5-6}
\smash{\shortstack{training\\scenes}} & augmentation & PSNR\rlap{$^\uparrow$} & SSIM\rlap{$^\uparrow$} & PSNR\rlap{$^\uparrow$} & SSIM\rlap{$^\uparrow$} \\
\midrule
\multirow{4}{*}{10}
& none & 32.84 & 0.8239 & 33.21 & 0.8329 \\
& offline (2) & 33.60 & 0.8399 & 33.98 & 0.8527 \\
& offline (4) & 33.69 & 0.8441 & 34.03 & 0.8523 \\
& online & \textbf{33.81} & \textbf{0.8464} & \textbf{34.23} & \textbf{0.8559} \\
\midrule
\multirow{4}{*}{101}
& none & 35.07 & 0.8723 & 35.42 & 0.8792 \\
& offline (2) & 35.07 & 0.8739 & 35.51 & \textbf{0.8827} \\
& offline (4) & 35.22 & \textbf{0.8773} & 35.54 & 0.8820 \\
& online & \textbf{35.23} & 0.8757 & \textbf{35.62} & 0.8824 \\
\bottomrule
\end{tabular*}
\end{table}

\begin{table}[t]
\centering
\caption{sRGB white-balance correction with DeepWB~\cite{afifi2020deep} for each augmentation strategy, on the 1,850 NUS~\cite{nus} test inputs and the 10,242 rendered Cube+~\cite{rendered_cube} images. MAE is the mean angular error in degrees.}
\label{tab:supp-aug-wb}
\small
\setlength{\tabcolsep}{3pt}
\begin{tabular*}{\linewidth}{@{\extracolsep{\fill}}l cc cc@{}}
\toprule
& \multicolumn{2}{c}{NUS~\cite{nus}} & \multicolumn{2}{c}{rendered Cube+~\cite{rendered_cube}} \\
\cmidrule(lr){2-3} \cmidrule(lr){4-5}
strategy & MAE $\downarrow$ & $\Delta E_{2000}$ $\downarrow$ & MAE $\downarrow$ & $\Delta E_{2000}$ $\downarrow$ \\
\midrule
none & 4.54 & 4.04 & 4.31 & 5.70 \\
offline (2 copies) & 3.68 & 3.31 & 4.02 & 5.24 \\
offline (4 copies) & 3.40 & 3.07 & \textbf{3.96} & 5.21 \\
online & \textbf{3.34} & \textbf{2.97} & 3.98 & \textbf{5.14} \\
\bottomrule
\end{tabular*}
\end{table}

\begin{table*}[t]
\centering
\caption{sRGB denoising on SIDD-CC~\cite{sidd-cc} with NAFNet~\cite{nafnet} trained on the 10-scene subset with one to nine offline augmented copies per training image. We additionally report the results for online augmentation.}
\label{tab:supp-aug-copies}
\small
\setlength{\tabcolsep}{3pt}
\begin{tabular*}{\textwidth}{@{\extracolsep{\fill}}l ccccccccccc@{}}
\toprule
copies & none & 1 & 2 & 3 & 4 & 5 & 6 & 7 & 8 & 9 & online \\
\midrule
PSNR $\uparrow$ & 32.84 & 33.54 & 33.60 & 33.68 & 33.69 & 33.70 & 33.77 & 33.77 & 33.69 & 33.77 & \textbf{33.81} \\
SSIM $\uparrow$ & 0.8239 & 0.8375 & 0.8399 & 0.8433 & 0.8441 & 0.8444 & 0.8418 & 0.8451 & 0.8442 & 0.8422 & \textbf{0.8464} \\
\bottomrule
\end{tabular*}
\end{table*}

\subsection{Setup}
\label{sec:supp-data-aug-design}

\noindent\textbf{Setup.}
Each augmentation strategy shares the same network architecture, initial weights, optimizer, learning rate, batch size, loss, number of training iterations, validation schedule, and rule for selecting the checkpoint.
The only difference is which rendering of an image the network receives at each visit.
We train each augmentation strategy once, with the same random seed, validate at the same iterations for every strategy, and select the checkpoint with the best validation score.

\noindent\textbf{sRGB denoising.}
\label{sec:supp-data-aug-srgb-denosing}
SIDD-CC~\cite{sidd-cc} contains pairs of noisy and clean raw images captured with five smartphone cameras.
We use the splits of \cref{sec:supp-display-referred-loss-setup}, with 101 training, 14 validation, and 24 test scenes (the other five test scenes have no corresponding DNG file).
To see how the benefit of augmentation depends on the amount of training data, we also train on a fixed subset of 10 of the 101 training scenes. This 10 scene subset is chosen such that each camera occurs in proportion to the number of training scenes of that camera.
Both training sets use the same validation and test sets.
We train on all non-overlapping $96\times96$ patches of the training images, 281,344 patches for 101 scenes and 27,948 for 10 scenes. For validation, we use 896 patches of $256\times256$ pixels from the 14 validation scenes, and for testing, the 768 patches that SIDD-CC provides for the 24 test scenes.

We train NAFNet~\cite{nafnet} (width 32, \nafnetparams{} parameters) and Restormer~\cite{restormer} (\restormerparams{} parameters) using Adam~\cite{adam} with a constant learning rate of $10^{-4}$, gradient-norm clipping at 0.01, a squared-error loss, and batches of 32 crops. For all settings, we train until the validation score converges.
With 101 scenes, we train NAFNet for 60 epochs (527,520 steps) and Restormer for 35 epochs (307,720 steps) and validate after every epoch.
With 10 scenes, we train NAFNet for 150 epochs (131,100 steps) and Restormer for 60 epochs (52,440 steps) and validate after every 10 epochs.
We report PSNR and SSIM between the denoised and the clean sRGB test crops, computed as in \cref{sec:supp-display-referred-loss-setup}.

\noindent\textbf{sRGB white-balance correction.}
\label{sec:supp-data-aug-srgb-whitebalance}
White-balance correction takes an sRGB image rendered with an incorrect white point and predicts the image rendered with the correct white point~\cite{afifi2020deep}. NUS~\cite{nus} contains raw images from nine cameras, and every scene includes a color chart that gives the ground-truth illuminant.

Following DeepWB~\cite{afifi2020deep}, the input of a pair is the image rendered with a sampled white point, and the target is the same image rendered with the ground-truth illuminant as the white point and the same exposure.
We mask out the color chart in every input and target.
Since every input needs an incorrect white point, the no-augmentation strategy renders each training input once, with one sampled white point that stays fixed throughout training.
Each validation image is rendered with two fixed sampled white points and each test image with five, which gives 372 validation and 1,850 test inputs.

We train DeepWB~\cite{afifi2020deep} (automatic white-balance network, 4.4M parameters) for all nine cameras.
We follow the published training code. Each epoch uses four random $128\times128$ crops per image, taken from the image downsampled by a factor of five, with random rotation and flipping. Training uses an L1 loss, Adam~\cite{adam} optimizer with a learning rate of $10^{-4}$ and a weight decay of $10^{-5}$, and batches of 32 crops. %

We train for 16,000 epochs consisting of 163 iterations each, validate after every 100 epochs, and select the checkpoint with the lowest validation $\Delta E_{2000}$.
We evaluate with the same protocol as DeepWB.
We report the mean angular error (MAE) between the colors of the corrected image and the target and $\Delta E_{2000}$~\cite{deltae2000}.
To test generalization, we also evaluate on rendered Cube+~\cite{rendered_cube}. Rendered Cube+ contains 10,242 sRGB images of 1,707 scenes, each rendered with six white-balance settings, from a camera that is not in NUS and by a different ISP.
We use rendered Cube+ only for testing to see how well each model generalizes to an unseen camera and ISP.

\subsection{Results}
\label{sec:supp-data-aug-srgb-denosing-results}
\label{sec:supp-data-aug-srgb-whitebalance-results}

\begin{figure*}[t]
\centering
\includegraphics[width=\textwidth]{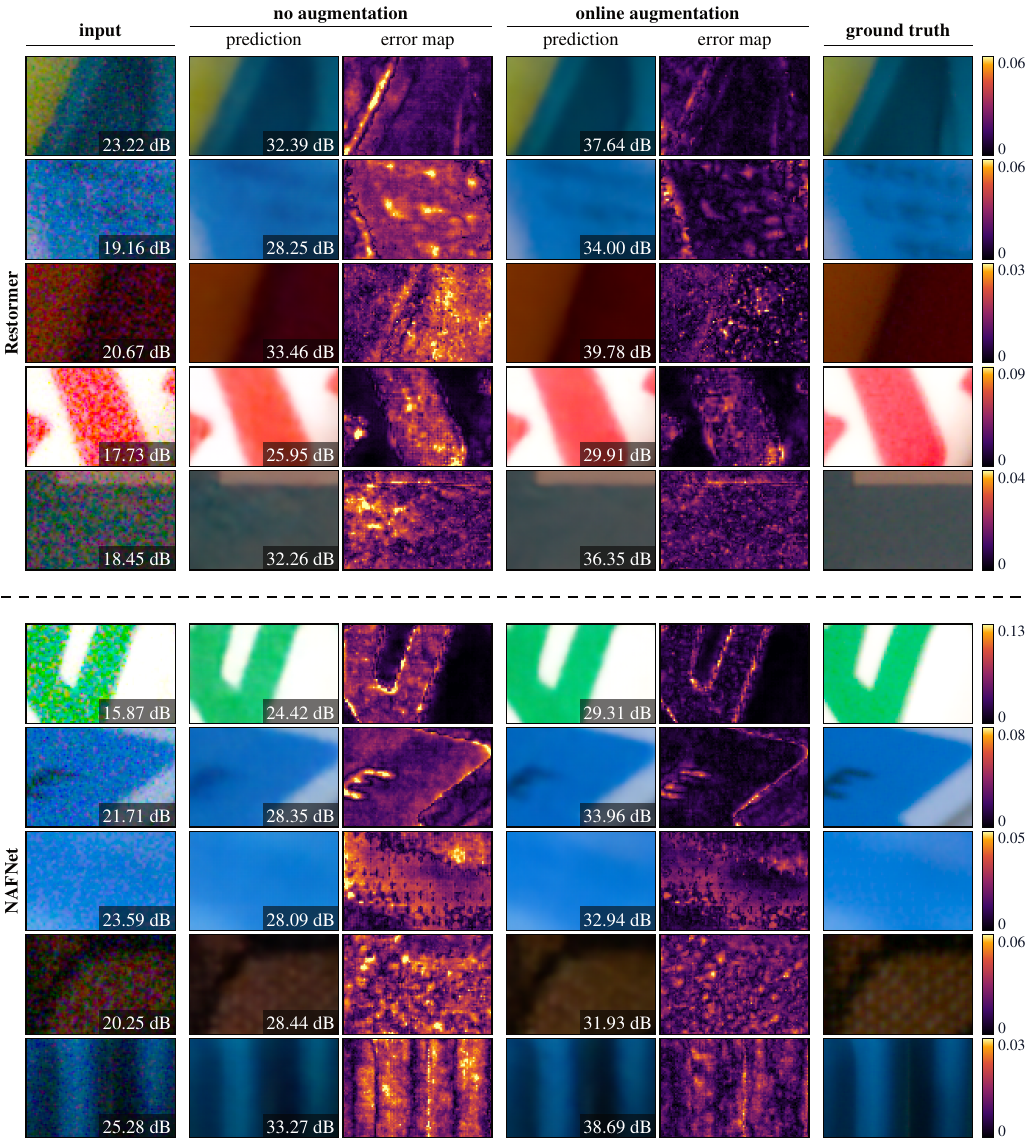}
\caption{We visualize additional results on SIDD-CC~\cite{sidd-cc} for Restormer~\cite{restormer} (rows 1--5) and NAFNet~\cite{nafnet} (rows 6--10). From left to right, we show the noisy input, the prediction and error map without augmentation, the prediction and error map with online \methodname{} augmentation, and the clean ground truth. Each error map plots the mean absolute RGB difference against the ground truth, using the inferno color map, with sRGB PSNR shown for the input and predictions.}
\label{fig:supp-aug-denoising}
\end{figure*}

\noindent\textbf{sRGB denoising.}
\cref{tab:supp-aug-sidd} reports the results for each augmentation strategy on the SIDD-CC test set, and \cref{fig:supp-aug-denoising} shows example crops.
Online augmentation gives the highest PSNR in all four settings.
With 10 training scenes, every augmentation strategy improves PSNR over no augmentation, by 0.76 to 1.02\,dB. Online augmentation also improves over offline augmentation with two copies, by 0.21\,dB for NAFNet and 0.25\,dB for Restormer.
With 101 training scenes, online augmentation improves over no augmentation and offline augmentation with two copies. Online augmentation also avoids testing how many augmented copies are needed to achieve best performance as the network sees a new rendering for each training iteration.

To test how many pre-rendered copies offline augmentation needs to approach online augmentation, \cref{tab:supp-aug-copies} varies the number of offline copies from one to nine for NAFNet on the 10-scene subset of the denoising task.
One augmented copy already gains 0.70\,dB over no augmentation, and additional copies yield further but diminishing gains. Offline augmentation approaches the performance of online augmentation only with several copies, each of which requires storing an additional rendering of every training image. More importantly, the number of copies needed to match online augmentation cannot be known in advance and must be found empirically. Online augmentation avoids this choice entirely: it requires no arbitrary decision about dataset size or the number of precomputed augmentations.

\begin{figure*}[t]
\centering
\includegraphics[width=\textwidth]{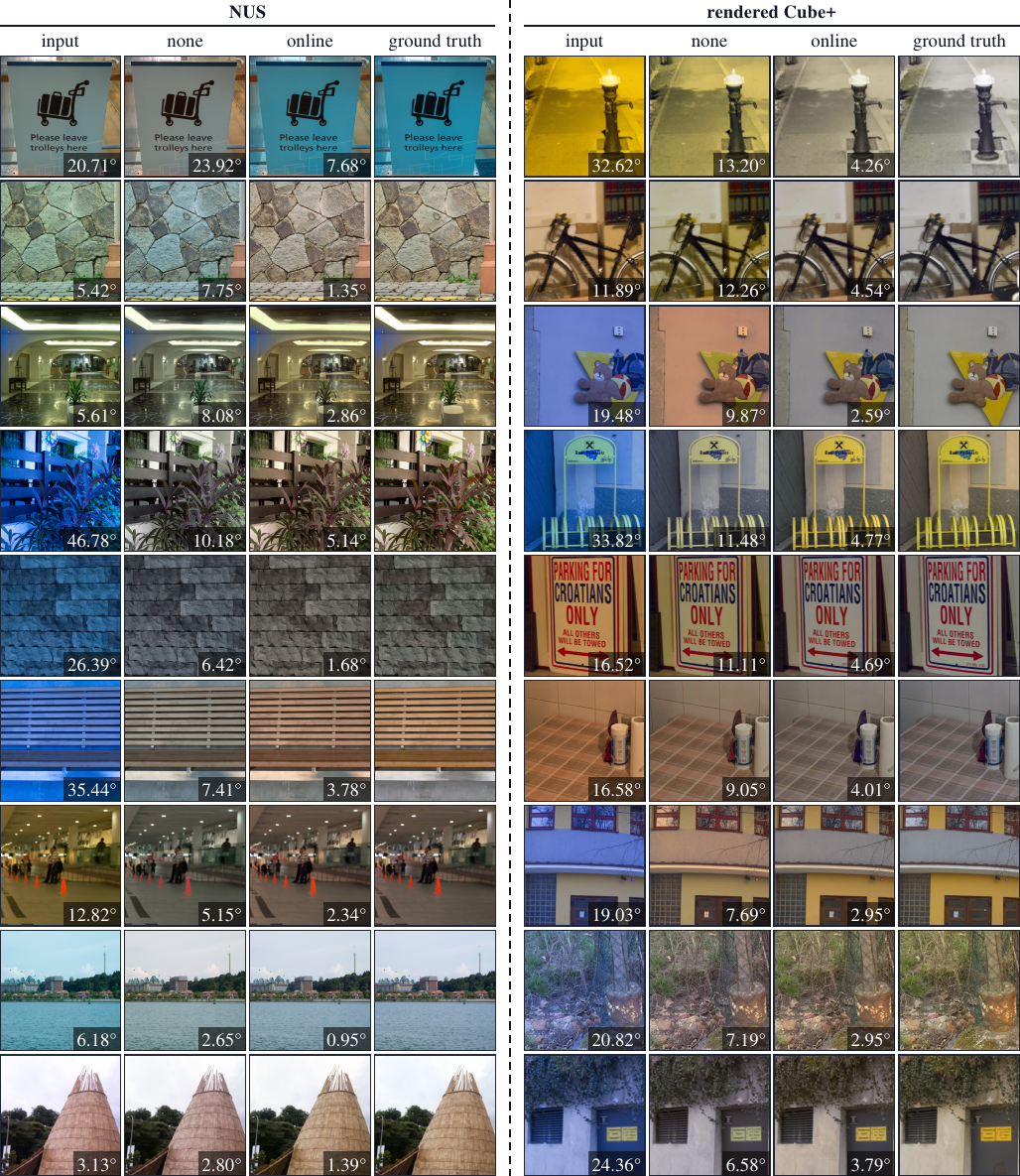}
\caption{We visualize additional results of sRGB white-balance correction with DeepWB~\cite{afifi2020deep} trained on NUS~\cite{nus} without augmentation (none) and with online \methodname{} augmentation (online). We show test images from NUS (left) and from rendered Cube+~\cite{rendered_cube} (right), which contains a camera and an ISP not seen during training. For each image, we show the input rendered with an incorrect white point, the output of each model, and the ground truth rendered with the correct white point. The angular error in degrees with respect to the ground truth is reported on each image. Online augmentation reduces the remaining color casts on both datasets.}
\label{fig:supp-aug-whitebalance}
\end{figure*}

\noindent\textbf{sRGB white-balance correction.}
\cref{tab:supp-aug-wb} reports the results for each augmentation strategy on the NUS and rendered Cube+ test sets, and \cref{fig:supp-aug-whitebalance} shows example images for no augmentation and online augmentation.
On NUS, every additional rendering lowers $\Delta E_{2000}$, from 4.04 without augmentation to 3.31 with two copies, 3.07 with four copies, and 2.97 with online augmentation.
On rendered Cube+, every augmented strategy improves $\Delta E_{2000}$ over no augmentation by 0.46 to 0.55. Similarly to the denoising task, online augmentation performs the best or near best on both datasets.

\begin{figure*}[t]
\centering
\includegraphics[width=0.96\linewidth]{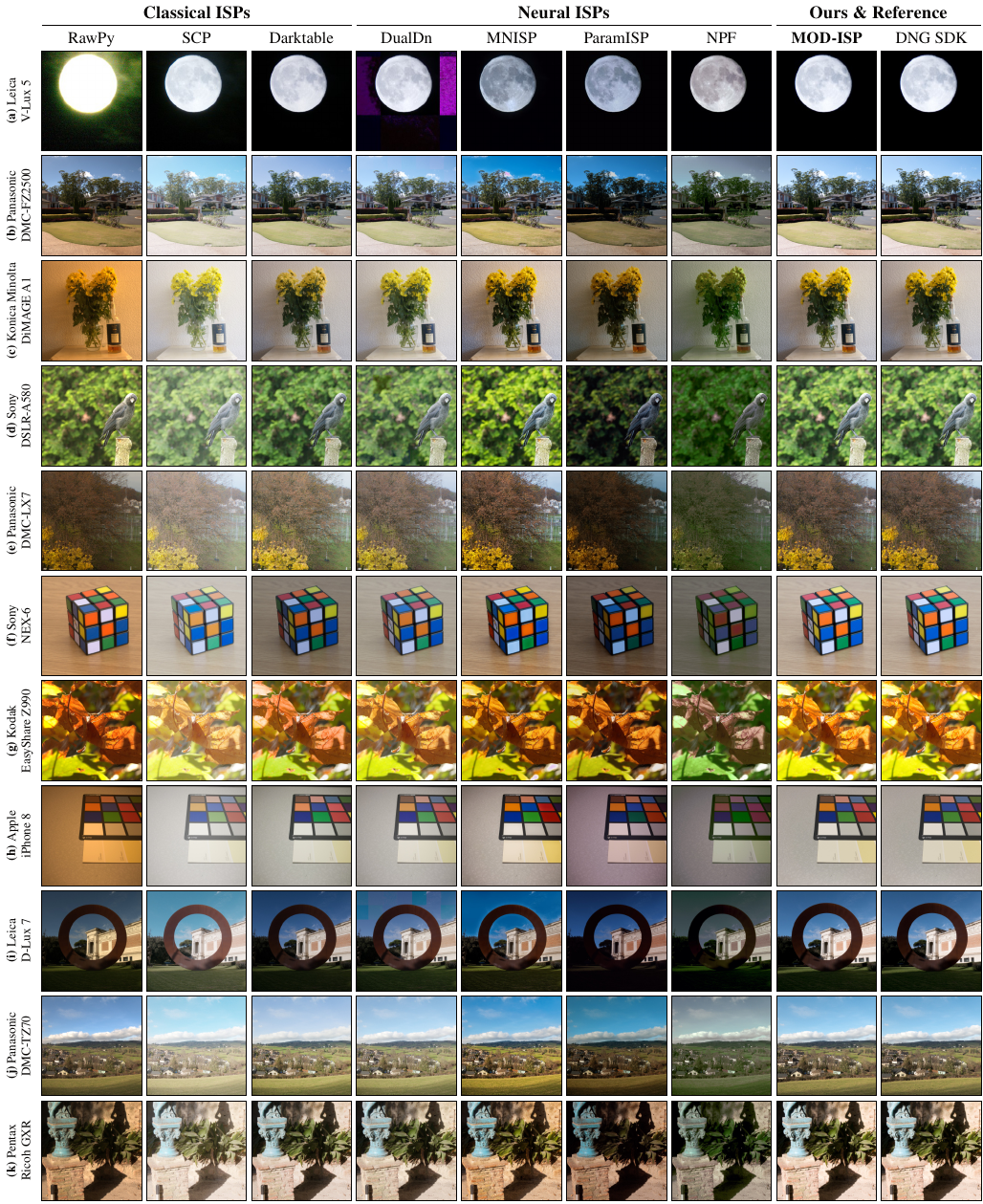}
\caption{Additional qualitative comparisons of raw DNG renderings across diverse camera models (1 of 3). We compare \methodname{} and baseline ISPs against the Adobe DNG SDK reference. Classical ISPs (RawPy~\cite{rawpy}, SCP~\cite{scp}, Darktable~\cite{darktable}) and neural ISPs (DualDn~\cite{dualdn}, MNISP~\cite{afifi2025modularneuralimagesignal}, ParamISP~\cite{paramisp}, NPF~\cite{neural_photo_finishing}) exhibit noticeable color casts, clipped highlights, and uncorrected lens shading artifacts due to non-compliance with the DNG specification. In contrast, \methodname{} produces renderings that match the DNG SDK reference across all tested camera sensors.}
\label{fig:supp-additional-renderings}
\end{figure*}

\begin{figure*}[p]
\centering
\includegraphics[width=0.96\linewidth]{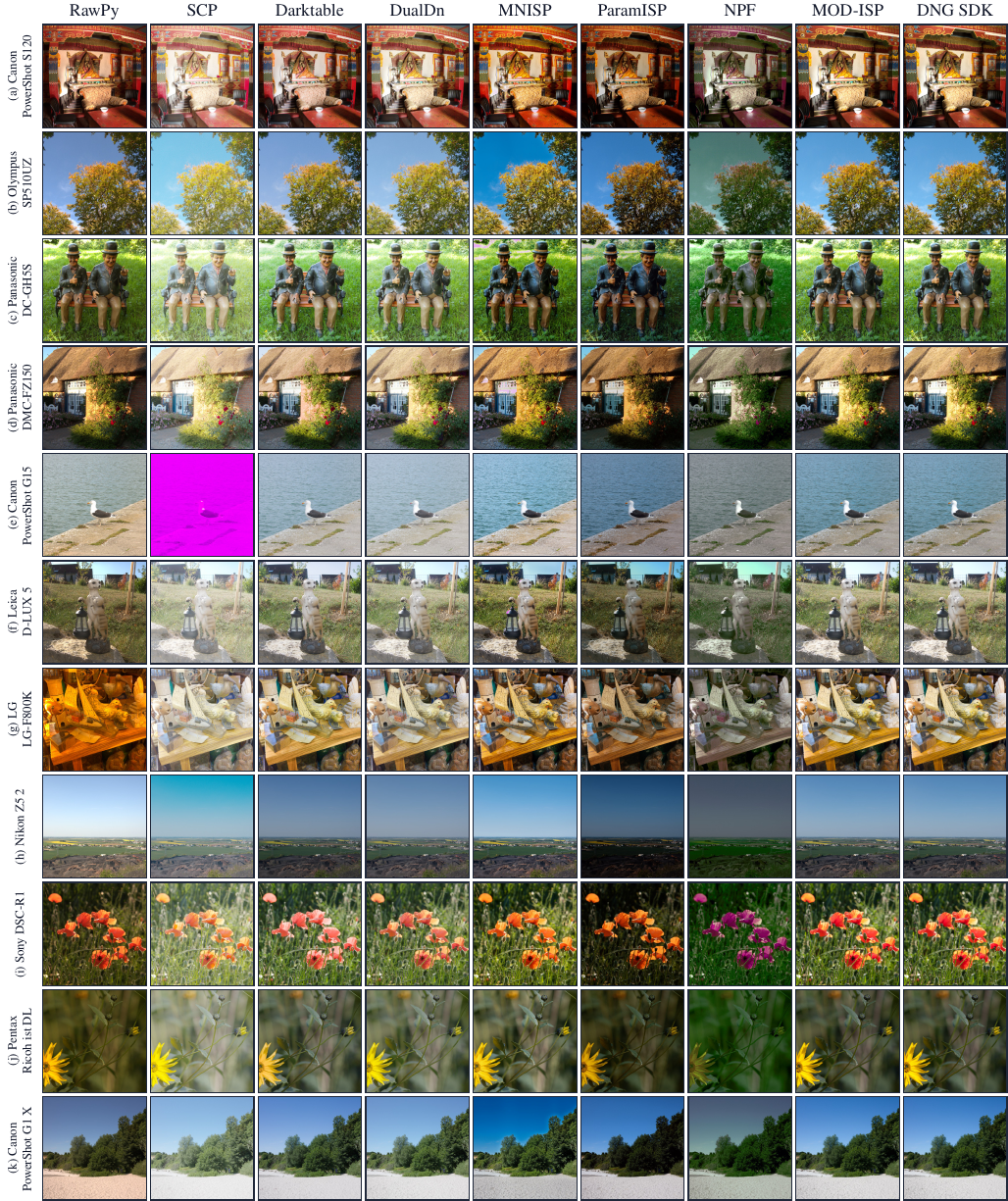}
\caption{Additional qualitative comparisons of raw DNG renderings across diverse camera models (2 of 3). We compare \methodname{} and baseline ISPs against the Adobe DNG SDK reference. Classical ISPs (RawPy~\cite{rawpy}, SCP~\cite{scp}, Darktable~\cite{darktable}) and neural ISPs (DualDn~\cite{dualdn}, MNISP~\cite{afifi2025modularneuralimagesignal}, ParamISP~\cite{paramisp}, NPF~\cite{neural_photo_finishing}) exhibit noticeable color casts, clipped highlights, and uncorrected lens shading artifacts due to non-compliance with the DNG specification. In contrast, \methodname{} produces renderings that match the DNG SDK reference across all tested camera sensors.}
\label{fig:supp-additional-renderings-2}
\end{figure*}
\begin{figure*}[p]
\centering
\includegraphics[width=0.96\linewidth]{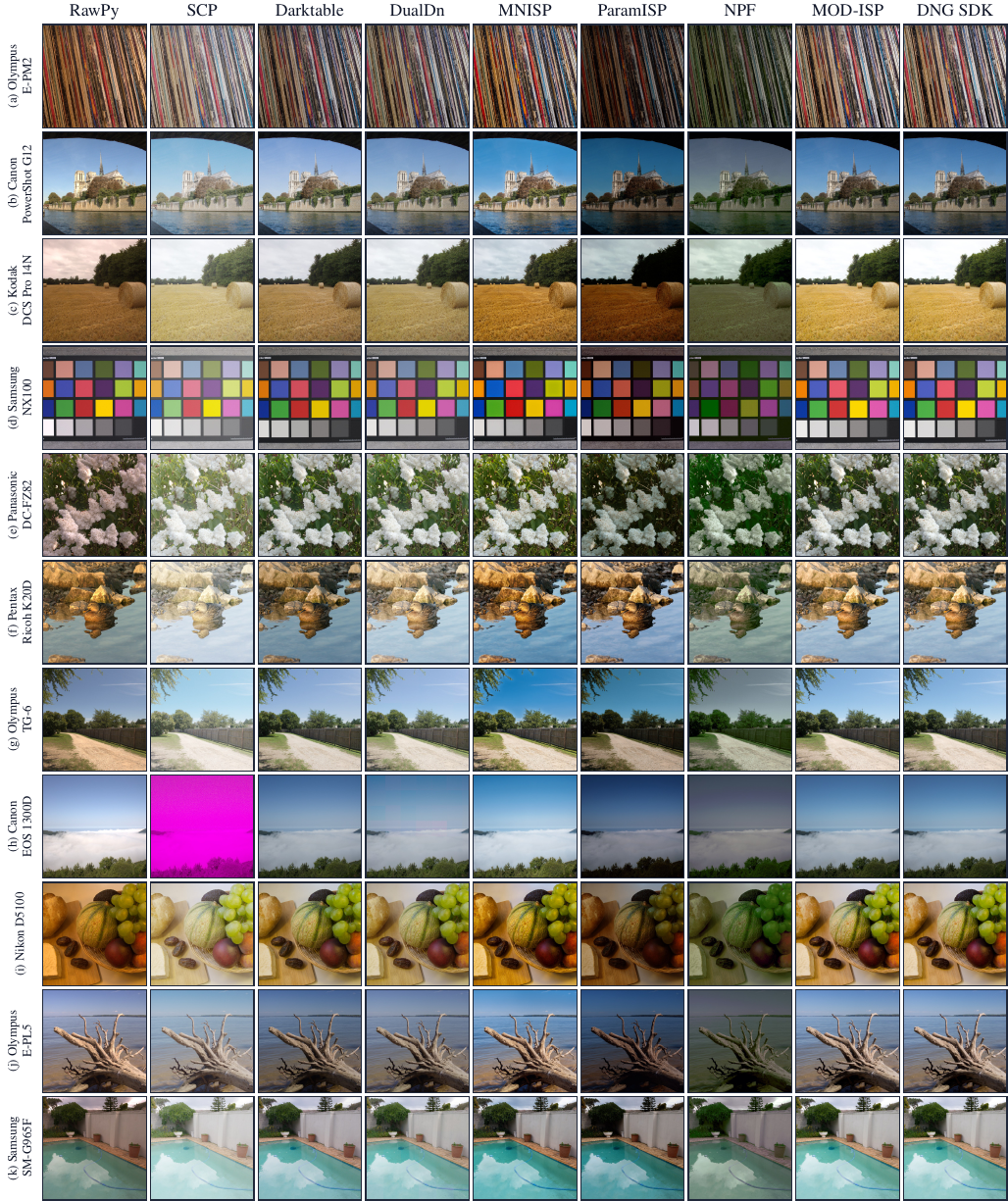}
\caption{Additional qualitative comparisons of raw DNG renderings across diverse camera models (3 of 3). We compare \methodname{} and baseline ISPs against the Adobe DNG SDK reference. Classical ISPs (RawPy~\cite{rawpy}, SCP~\cite{scp}, Darktable~\cite{darktable}) and neural ISPs (DualDn~\cite{dualdn}, MNISP~\cite{afifi2025modularneuralimagesignal}, ParamISP~\cite{paramisp}, NPF~\cite{neural_photo_finishing}) exhibit noticeable color casts, clipped highlights, and uncorrected lens shading artifacts due to non-compliance with the DNG specification. In contrast, \methodname{} produces renderings that match the DNG SDK reference across all tested camera sensors.}
\label{fig:supp-additional-renderings-3}
\end{figure*}

\end{document}